\pdfoutput=1
\documentclass[twoside]{article}

\usepackage{preprint2col}

\usepackage[round]{natbib}

\usepackage{xcolor}
\usepackage{graphicx}
\usepackage{booktabs}
\usepackage{enumitem}
\usepackage{amsmath,amssymb,amsthm}
\usepackage[ruled,vlined]{algorithm2e}
\usepackage[colorlinks=true,linkcolor=blue,citecolor=blue,urlcolor=blue,hyperfootnotes=false,
            pdftitle={Attention to Quantiles: Statistical Theory for Regularized SGD},
            pdfauthor={Junyu Chen, Weining Wang, Ziyang Wei, Wei Biao Wu}]{hyperref}

\newtheorem{theorem}{Theorem}
\newtheorem{proposition}{Proposition}

\newtheorem{lemma}{Lemma}
\newtheorem{assumption}{Assumption}
\newtheorem{remark}{Remark}

\DeclareMathOperator*{\argmin}{arg\,min}

\begin{document}

\twocolumn[

\papertitle{Attention to Quantiles: Statistical Theory for Regularized SGD}

\paperauthor{Junyu Chen$^{*}$ \And Weining Wang \And  Ziyang Wei \And Wei Biao Wu}

\paperaddress{Department of EEF\\ University of Groningen\\ \small\texttt{junyu.chen@rug.nl}
\And School of Economics\\ University of Bristol\\ \small\texttt{weining.wang@bristol.ac.uk}
\And Department of Statistics\\ University of Chicago\\ \small\texttt{ziyangw@uchicago.edu}
\And Department of Statistics\\ University of Chicago\\ \small\texttt{wbwu@uchicago.edu}} ]

{\renewcommand\thefootnote{}\footnotetext{$^{*}$Corresponding author.}}

\begin{abstract}
Transformers are commonly trained using stochastic gradient descent (SGD)-based algorithms, yet the statistical properties of the resulting estimators remain poorly understood. We study projected SGD for conditional quantile estimation with a nonlinear softmax-attention model, where each prompt contains in-context covariate-response pairs and a query token with a masked response. Despite the nonsmooth loss function and nonconvex attention architecture, sufficiently strong $\ell_2$ ridge penalties make the density-smoothed population objective strongly convex on a bounded region. We establish finite-sample $L^p$ error bounds, consistency, and asymptotic normality of the last iterate. For step sizes $\gamma_t = \gamma_0 t^{-a}$, the last iterate has squared $L^p$ error $O(\gamma_t)$ around the regularized target for $a \in (0,1)$ and, for $a \in (1/2,1)$, is asymptotically normal at scale $\sqrt{\gamma_t}$ with covariance given by a continuous Lyapunov equation. The theory guides the choice of learning-rate schedule and regularization strength and provides a theoretical basis for uncertainty quantification in attention-based quantile predictions.
\end{abstract}

\section{Introduction}
\label{sec:introduction}

Artificial intelligence is increasingly used to make predictions from large and heterogeneous information sets. Large language models and other Transformer-based systems achieve this by using the attention mechanism to determine which parts of the available context are most relevant to a query \citep{VaswaniEtAl2017, BrownEtAl2020}. These models are typically trained using SGD-based algorithms, and their predictions are commonly interpreted as point forecasts. In many applications, however, a point forecast alone is insufficient: decision makers also need to understand uncertainty, heterogeneity, and tail risk.

Conditional quantiles provide a natural way to address this need. Lower and upper quantiles describe downside and upside risks, while multiple quantiles can summarize dispersion, skewness, and prediction uncertainty. Quantile prediction is therefore important in financial risk management, demand forecasting, health-care decisions, and other settings in which the costs of under-prediction and over-prediction are asymmetric. A conditional-mean attention model cannot separate contexts that share a conditional mean but differ in the tails.

Combining quantile regression with the attention mechanism is therefore a natural step. Attention can identify which tokens in a prompt are most relevant to a query, while quantile regression can determine how those tokens inform different parts of the conditional outcome distribution. Together, they provide a flexible framework for context-dependent distributional prediction and uncertainty assessment. Recent applications already demonstrate the potential of this combination. For example, \citet{chen2026transformer} use a Transformer-based quantile framework to incorporate textual information into systemic risk analysis.

Despite this potential, the statistical theory of attention-based quantile learning remains limited, and the relevant literatures have developed separately. First, classical and flexible quantile regression primarily studies fitted functions, prediction, and excess risk \citep{KoenkerBassett1978, Koenker2005, Pollard1991, Knight1998, TakeuchiEtAl2006, Meinshausen2006, PadillaTanseyChen2022}. Second, work on stochastic approximation under the quantile loss proceeds either by averaging the path or by smoothing the score \citep{ChenKeilbarWu2023, ChenKeilbarWu2025}, or by analyzing the unsmoothed recursion directly \citep{ShenXiaZhou2025, ZhangHuoChenXie2025, WeiLiChenWu2026}; in each case the underlying model is quantile estimation or linear quantile regression rather than a nonlinear attention predictor. Third, attention theory is concerned mainly with what attention can represent, how expressive it is, and what algorithms it implements internally \citep{GargEtAl2022, AkyurekEtAl2023, VonOswaldEtAl2023, TarzanaghEtAl2023, SheenEtAl2024, DuranthonEtAl2026}. Little is known about the behavior of the parameters obtained when a nonlinear attention model is trained directly by SGD under a nonsmooth quantile loss.

This paper fills that gap by studying a canonical attention-based quantile regression estimator. Each observation is a prompt containing $n$ in-context covariate--response pairs and one query token whose response is masked. A softmax attention layer assigns context-dependent weights to the tokens and forms the corresponding weighted average of their learned scalar values to produce a quantile prediction. The attention parameters are estimated sequentially using projected SGD.

We ask two questions about the last SGD iterate. First, how quickly does it approach its population target? Second, what is its limiting distribution under a diminishing learning rate? The answers characterize the finite-sample accuracy and asymptotic uncertainty of the resulting estimator.

Neither question follows directly from standard theory for smooth, strongly convex SGD. The first obstacle is nonsmoothness: the sample subgradient of the quantile loss contains an indicator and is therefore discontinuous in the model parameters. Rather than smoothing the sample loss, we use the conditional response density to smooth the population objective after integrating over the response \citep{Pollard1991, Knight1998}. The second obstacle is nonconvexity: although the quantile loss is convex in the scalar prediction, composing it with softmax attention generally yields a nonconvex objective in the model parameters, so the population target may be nonunique and the SGD recursion may lack the contraction that standard theory relies on.

We address these obstacles using projected SGD with $\ell_2$ ridge penalties on the attention parameters. These penalties offer three benefits. First, under an explicit sufficient condition, they add deterministic positive curvature that dominates the negative curvature from nonlinear attention. This yields a unique regularized population target and, with suitable step sizes, convergence from any initialization in the parameter ball, without requiring a positive lower bound on the conditional response density. Second, they smoothly shrink the attention-score and value parameters within the projection region. Third, they are computationally cheap: their gradients add only linear terms to the stochastic updates, and training retains input-dependent attention and the original quantile loss, with no smoothing bandwidth in the updates. The cost is regularization bias: the penalized target generally differs from its unpenalized counterpart.

Although using regularization to improve optimization geometry is well established in optimal transport \citep{Cuturi2013, DesseinPapadakisRouas2018, LorenzMannsMeyer2021}, our contribution is to connect this geometry to finite-sample and distributional guarantees for nonlinear attention trained under a nonsmooth quantile loss. Specifically, our contributions are threefold: we \textbf{(i)} establish the population smoothness and curvature needed to analyze attention-based quantile SGD; \textbf{(ii)} derive finite-sample $L^p$ bounds that separate initialization and gradient-noise effects and establish convergence to the penalized target; and \textbf{(iii)} prove a last-iterate CLT at scale $\sqrt{\gamma_t}$ whose covariance solves a continuous Lyapunov equation. This covariance differs from those for empirical risk minimization and averaged SGD, and supports uncertainty quantification for parameters and predictions.

The remainder of the paper is organized as follows. Section~\ref{sec:prblm} introduces the model, the regularized population objective, the projected SGD algorithm, and the maintained assumptions. Section~\ref{sec:geometry} studies the local geometry of the regularized population objective and establishes the smoothness and curvature conditions. Section~\ref{sec:convergence} presents the finite-sample \(L^p\) theory, and Section~\ref{sec:CLT} the last-iterate central limit theorem (CLT). Section \ref{sec:experiment} shows experiments and Section~\ref{sec:conclusion} concludes.

\section{Methodology} \label{sec:prblm}

\paragraph{Notation.}
For $a=(a_1,\ldots,a_d)^{\top} \in \mathbb{R}^d$ and $q\ge1$, write $|a|_q = (\sum_i|a_i|^q)^{1/q}$. For a matrix $A$, $|A|_F$ and $|A|_2$ denote its Frobenius and spectral norms. The same notation $|T|_2$ denotes the operator norm of a multi-linear form. For a random vector $W$, $W\in\mathcal L^s$ means $\|W\|_s=(\mathbb{E}[|W|_2^s])^{1/s}<\infty$; for a random matrix, $|\cdot|_F$ is used inside the expectation. We abbreviate $\|\cdot\|:=\|\cdot\|_2$. For symmetric $S$, let $\nu_{\max}(S)$ and $\nu_{\min}(S)$ be its extreme eigenvalues, and write $S\succ0$ when $S$ is positive definite. $\mathbf I_m$ denotes the $m\times m$ identity matrix. $\operatorname{diag}\{\cdot\}$ maps a vector to the diagonal matrix with that diagonal; applied to square matrices, it assembles the corresponding block-diagonal matrix. The vectorization operator $\operatorname{vec}(\cdot)$ stacks columns. Unless stated otherwise, gradients and Hessians of $f_\theta$, $g$, and $G$ defined below are taken with respect to the parameter $\theta$. We define the softmax function on a vector $a \in \mathbb{R}^m$ as $\sigma_s(a) = (\sigma_s(a)_1,\ldots,\sigma_s(a)_m)^{\top}$, where
\begin{equation} \label{eq:softmax}
    \sigma_s(a)_i=\frac{e^{a_i}}{\sum_{k=1}^m e^{a_k}}, \quad 1\leq i \leq m,
\end{equation}
and $\sigma_s$ acts column-wise on a matrix. Finally, $a_t=O(b_t)$ means $\limsup_t|a_t/b_t|<\infty$, $A_t=o_{\mathbb P}(b_t)$ means $A_t/b_t\to0$ in probability, and $\xrightarrow{d}$ denotes convergence in distribution.

\subsection{Prompt-level softmax-attention model}

We formulate the prediction problem at the prompt level using a single softmax-attention mechanism. Each prompt consists of a collection of observed examples and a query whose response is to be predicted. The examples provide the context, while the attention mechanism determines how strongly each token contributes to the query prediction.

Let $\widetilde{x}_{i,t} \in \mathbb R^d$ be a covariate vector and $y_{i,t} \in \mathbb R$ its response. For observation $t$, construct the $n$ observed context tokens
\begin{equation}
    x_{i,t} :=
    \begin{pmatrix}
        \widetilde{x}_{i,t}\\
        y_{i,t}
    \end{pmatrix}
    \in\mathbb{R}^{d+1}, \qquad i=1,\ldots,n,
\end{equation}
and the masked query token
\begin{equation}
    x_{n+1,t} :=
    \begin{pmatrix}
        \widetilde{x}_{n+1,t}\\
        0
    \end{pmatrix}
    \in \mathbb{R}^{d+1},
\end{equation}
where the zero in the final coordinate masks the query response while retaining the query covariates used to construct its attention scores. The complete prompt is the matrix
\begin{equation}
\label{eq:prompt_matrix}
    X_t :=
    \begin{pmatrix}
        x_{1,t} & \cdots & x_{n,t} & x_{n+1,t}
    \end{pmatrix}
    \in \mathbb{R}^{(d+1) \times (n+1)},
\end{equation}
and the target response is the scalar $Y_t:=y_{n+1,t}\in\mathbb{R}$ associated with the masked query token. Each observation used by the stochastic gradient algorithm is thus the prompt--response pair $\xi_t:=(X_t,Y_t)$, and we write $\mathcal F_t = \sigma(\xi_1,\ldots,\xi_t)$ for $t\ge1$, with $\mathcal F_0$ the trivial $\sigma$-field.

We assume that $\{\xi_t\}_{t\ge 1}$ are i.i.d.\ copies of $\xi=(X,Y)$, where $X\in\mathbb R^{(d+1)\times(n+1)}$, $Y\in\mathbb{R}$, and $n$ is fixed. No independence is required among the tokens $x_1,\ldots,x_{n+1}$ within the same prompt. For a realization $x\in\mathbb{R}^{(d+1)\times(n+1)}$ of $X$, we are interested in the conditional quantile function of $Y$ given $X=x$.

We next derive the reduced parameterization used throughout the analysis. In the usual attention parameterization, the key and query matrices $W_K$ and $W_Q$ enter the attention scores only through their matrix product. We therefore work directly with the composite attention parameter $\bar{U} = W_K^\top W_Q \in \mathbb{R}^{(d+1) \times (d+1)}$; the usual attention-score scaling is absorbed into $\bar U$, and the value and output maps are absorbed into the value vector $v \in \mathbb{R}^{d+1}$ introduced below. Because the predictor targets the query token, only the column of the softmax attention corresponding to that token is needed:
\begin{equation}
    \sigma_s(X^\top \bar{U} X)\, e_{n+1} = \sigma_s(X^\top \bar{U} x_{n+1}),
\end{equation}
where $e_{n+1}$ is the $(n+1)$-th standard basis vector of $\mathbb{R}^{n+1}$ and the matrix $X^\top \bar{U} X$ collects the attention scores. Moreover, the final coordinate of $x_{n+1}$ is zero. Consequently, only the first $d$ columns of $\bar{U}$ affect the query prediction. Denote these columns by $U \in \mathbb{R}^{(d+1) \times d}$ with $u=\operatorname{vec}(U)$, and set
\begin{equation}
    \theta=(u^\top,v^\top)^\top \in \mathbb{R}^{\widetilde{d}}, \qquad \widetilde{d} = (d+1)^2.
\end{equation}
The reduction is therefore exact for the query prediction. The resulting query-token predictor is
\begin{equation} \label{eq:softmax_model}
    \begin{aligned}
        f_\theta(X) &= v^\top X\,\sigma_s(X^\top U \widetilde{x}_{n+1})\\
        &= \sum_{i=1}^{n+1} \sigma_s(X^\top U \widetilde{x}_{n+1})_i\, v^\top x_i.
    \end{aligned}
\end{equation}
The softmax weights are nonnegative and sum to one. Hence, the predictor forms a query-adaptive weighted average of the learned scalar token values. The matrix $U$ parameterizes how the prompt and query covariate determine these adaptive weights, while the value vector $v$ determines the scalar value assigned to each token.

To separate the covariate and response contributions, partition $v$ conformably with the token structure $x_i=(\widetilde x_i^\top, y_i)^\top$ as
\begin{equation}
    v = (v_{1}^\top, v_{2})^\top, \qquad v_{1} \in \mathbb{R}^d, \quad v_{2} \in \mathbb{R}.
\end{equation}
Then
\begin{equation} \label{eq:softmax_model_final}
    \begin{aligned}
        f_\theta(X) &= v_{1}^\top \sum_{i=1}^{n+1} \sigma_s(X^\top U \widetilde{x}_{n+1})_i\, \widetilde{x}_i \\
        &\quad + v_{2}\sum_{i=1}^{n} \sigma_s(X^\top U \widetilde{x}_{n+1})_i\, y_i.
    \end{aligned}
\end{equation}
The first term aggregates covariate information from the prompt, including the query covariate itself. The second term aggregates the observed in-context responses; because its response is masked, the query contributes nothing to this term.

In the subsequent SGD analysis, we require explicit control of the sensitivity of the predictor to its parameters. Let
\begin{equation}
    \begin{aligned}
        D_\sigma
        =\; & \operatorname{diag}\{\sigma_s(X^\top U\widetilde{x}_{n+1})\}\\
        &\quad-\sigma_s(X^\top U\widetilde{x}_{n+1})\sigma_s(X^\top U\widetilde{x}_{n+1})^\top.
    \end{aligned}
\end{equation}
This is the Jacobian of the softmax attention evaluated at the query token. A direct calculation gives
\begin{equation} \label{eq:softmax_gradient}
    \nabla f_\theta(X) =
    \begin{pmatrix}
        \operatorname{vec}\left(X D_\sigma X^\top v\widetilde{x}_{n+1}^\top \right)\\
        X \sigma_s(X^\top U \widetilde{x}_{n+1})
    \end{pmatrix}.
\end{equation}
For $|\theta|_2\leq R$, the softmax derivative identities yield the uniform bounds
\begin{equation} \label{eq:derivative_bounds}
    \begin{aligned}
        |\nabla f_\theta(X)|_2 &\leq |X|_F+R|X|_F^3,\\
        |\nabla^2f_\theta(X)|_2 &\leq |X|_F^3+2R|X|_F^5,\\
        |\nabla^3f_\theta(X)|_2 &\leq 6|X|_F^5+7R|X|_F^7.
    \end{aligned}
\end{equation}
These bounds connect the moment assumptions on the prompt distribution to the smoothness and curvature of the population objective.

The structure of the bounds follows from the distinct roles of $U$ and $v$. The matrix $U$ enters only through the attention score $X^\top U \widetilde{x}_{n+1}$, whereas $v$ enters linearly after the softmax weights have been formed. Each differentiation with respect to $u$ therefore introduces factors involving $X$ and the query covariate, while differentiation with respect to $v$ introduces no additional softmax derivative. Uniform bounds on the Jacobian and higher derivatives of $\sigma_s$, together with $|\widetilde{x}_{n+1}|_2\leq|X|_F$ and $|(u^\top,v^\top)^\top|_2\leq R$, give \eqref{eq:derivative_bounds} (Lemma~\ref{lemma:softmax_derivatives}). Thus, the prompt length enters through $|X|_F$ rather than as a separate asymptotic dimension; throughout the paper, $n$ and $d$ are fixed.

\subsection{Regularized projected quantile SGD}

We now define the sample objective, its population counterpart, and the stochastic algorithm used to estimate the target. Let $\rho_\tau(r) = r \{\tau-\mathbf 1(r<0)\}$ be the quantile loss, where $\tau\in(0,1)$ is a fixed quantile level and $\mathbf 1(\cdot)$ denotes the indicator function. For $\lambda_1, \lambda_2 > 0$ and an observation $\xi=(X,Y)$, define the penalized sample objective
\begin{equation} \label{eq:sample_objective}
    \begin{split}
        g(\theta;\xi,\lambda_1,\lambda_2)
        = \rho_\tau \{Y & - f_\theta(X)\}-\rho_\tau (Y)  \\
        &+ \lambda_1|U|_F^2 + \lambda_2|v|_2^2,
    \end{split}
\end{equation}
and the regularized population objective
\begin{equation} \label{eq:penalized_objective}
        G(\theta;\lambda_1,\lambda_2)
        = \mathbb{E}\left[ g(\theta;\xi,\lambda_1,\lambda_2) \right].
\end{equation}
The first term in \eqref{eq:sample_objective} evaluates the prompt-level quantile prediction, and the two ridge terms regularize the attention parameters separately.

The penalties play two roles. They control the magnitude of the parameters and, more importantly for the theory, add positive curvature that can dominate the negative curvature generated by softmax attention. Since the softmax component can make the objective nonconvex in $u$, we localize the analysis on a fixed parameter ball. Fix $R>0$ and define
\begin{equation}
    \mathcal B_R=\{\theta:|\theta|_2\leq R\}.
\end{equation}
The regularized population target is
\begin{equation} \label{eq:theta_star}
    \theta^*(\lambda_1,\lambda_2) \in \operatorname*{arg\,min}_{\theta\in\mathcal B_R} G(\theta;\lambda_1,\lambda_2).
\end{equation}
We write $\theta^*$ when no confusion arises. Compactness of $\mathcal{B}_R$ ensures existence under the maintained integrability conditions. The curvature conditions introduced below ensure uniqueness and place the minimizer in the interior of the ball.

A measurable stochastic subgradient of the penalized sample objective \eqref{eq:sample_objective} is
\begin{equation} \label{eq:sgd_oracle}
    \begin{aligned}
        &\nabla g(\theta;\xi_t,\lambda_1,\lambda_2) \\
        =\; & - \left[ \tau - \mathbf 1\{Y_t - f_\theta(X_t)<0\} \right] \nabla f_\theta(X_t) \\
        & + 2
        \begin{pmatrix}
            \lambda_1u \\ \lambda_2v
        \end{pmatrix}.
    \end{aligned}
\end{equation}
Under the conditional-density and integrability conditions imposed below, independence across prompts gives
\begin{equation}
    \begin{split}
        \mathbb{E} \big[ \nabla g(\theta_{t-1}; \xi_t, \lambda_1, \lambda_2) &\,|\, \mathcal{F}_{t-1} \big] \\
        &= \nabla G(\theta_{t-1};\lambda_1,\lambda_2).
    \end{split}
\end{equation}

We estimate $\theta^*$ using the projected recursion
\begin{equation} \label{eq:penalized_SGD_proj}
    \theta_t = \Pi_{\mathcal B_R} \left[ \theta_{t-1} - \gamma_t \nabla g(\theta_{t-1};\xi_t,\lambda_1,\lambda_2) \right],
\end{equation}
where $\Pi_{\mathcal B_R}(x) = \argmin_{z\in\mathcal B_R}|z-x|_2$ denotes the Euclidean projection onto $\mathcal B_R$ and $\{\gamma_t\}$ is a positive learning-rate sequence. The projection keeps the iterates in the region where the derivative and curvature bounds are valid. It is primarily a stabilization device. We later show that the population target lies in the interior of the ball and that the projection eventually becomes inactive under the conditions used for asymptotic normality.

\begin{algorithm}[t]
    \small
    \caption{Regularized projected quantile SGD}
    \label{alg:penalized_projected_sgd}
    \KwIn{
    $\{(X_t,Y_t)\}_{t=1}^T$, $\{\gamma_t\}$, $\lambda_1,\lambda_2$, $\tau$, $R$, and $\theta_0\in\mathcal B_R$.
    }
    \For{$t=1,\ldots,T$}{
    Set
    $\nabla g_t = \nabla g(\theta_{t-1};\xi_t,\lambda_1,\lambda_2)$.\;
    Set
    $\widetilde\theta_t = \theta_{t-1}-\gamma_t\nabla g_t$.\;
    Set
    $\theta_t = \Pi_{\mathcal B_R}(\widetilde\theta_t)$.\;
    }
    \KwOut{$\theta_T$.}
\end{algorithm}
The algorithm returns the last iterate rather than an average of the preceding iterates. This distinction is deliberate: the theory below establishes both a finite-sample $L^p$ rate and a last-iterate central limit theorem at the scale determined by the current learning rate.

\subsection{Assumptions}
\label{sec:assumptions}

We collect here the conditions on the prompt--response distribution used in the theory.

\begin{assumption}[Bounded continuous conditional density] \label{asmp:density}
    The conditional law of $Y$ given $X=x$ has a density $p_{Y\mid X}(y\mid x)$ that is continuous in $y$ and satisfies $p_{Y\mid X}(y\mid x)\le C$ for all $x,y$. Moreover, $\mathbb{E}[|X|_F^6]<\infty$.
\end{assumption}

\begin{assumption}[Lipschitz conditional density]
    \label{asmp:density_lipschitz}
    There is $\widetilde C < \infty$ such that
    \begin{equation}
        |p_{Y\mid X}(\alpha\mid x) - p_{Y\mid X}(\beta\mid x)| \le \widetilde C|\alpha-\beta|
    \end{equation}
    for all $x,\alpha, \beta$.
\end{assumption}

We have three remarks on the assumptions. First, no moment condition on $Y$ is needed. Since $\rho_\tau$ is Lipschitz with constant $\max(\tau,1-\tau)\le1$, the centered loss satisfies $|\rho_\tau\{Y-f_\theta(X)\}-\rho_\tau(Y)|\le|f_\theta(X)|$, which is integrable on $\mathcal B_R$ under the moment condition on $X$ alone. This centering is standard in quantile regression \citep{Pollard1991, Knight1998, Koenker2005}.

Second, the bounded density in Assumption~\ref{asmp:density} controls how often the residual $Y-f_\theta(X)$ falls near zero and is the standard smoothing device for the quantile loss \citep{Koenker2005}; the moment condition $\mathbb{E}[|X|_F^6]<\infty$ matches the derivative bounds \eqref{eq:derivative_bounds} and makes the population objective twice differentiable on $\mathcal B_R$. Individual results strengthen it to $X\in\mathcal L^{s}$ for a stated $s>6$ to control higher-order expansion terms.

Third, Assumption~\ref{asmp:density_lipschitz} is used only for the asymptotic distribution theory, where it controls how the density-weighted curvature changes as $\theta$ moves away from $\theta^*$.

\section{Population Geometry} \label{sec:geometry}

We aim to identify conditions under which the population target is well-defined and unique.

Under Assumption~\ref{asmp:density}, the expected quantile loss has a Hessian on $\mathcal{B}_R$. For $\theta=(u^\top, v^\top)^\top$, this Hessian is
\begin{equation} \label{eq:hessian_G}
    \begin{aligned}
    &\nabla^2G(\theta; \lambda_1, \lambda_2)  \\
    =\;& \mathbb{E}\left[ p_{Y\mid X}\{f_\theta(X)\mid X\} \nabla f_\theta(X)\nabla f_\theta(X)^\top \right]\\
    &\quad - \mathbb{E}\left[ \{\tau-\mathbf 1(Y-f_\theta(X)<0)\} \nabla^2 f_\theta(X) \right]\\
    &\quad + 2\operatorname{diag}\big\{\lambda_1 \mathbf I_{(d+1)d},\, \lambda_2 \mathbf I_{d+1}\big\}.
    \end{aligned}
\end{equation}
The three terms have different roles. The first is the positive curvature created by conditional-density smoothing of the quantile loss. The second is the curvature of the attention predictor itself and can have either sign. The third is the deterministic ridge curvature.

\begin{proposition}[Local smoothness and strong convexity] \label{prop:strong_convex}
    Under Assumption~\ref{asmp:density}, $\nabla G$ is $L_R$-Lipschitz on $\mathcal B_R$, where
    \begin{equation*}
        \begin{aligned}
            L_R &= \mathbb{E}[|X|_F^3] + 2R\,\mathbb{E}[|X|_F^5] + C\,\mathbb{E}[(|X|_F+R|X|_F^3)^2]\\
            &\quad + 2\max(\lambda_1,\lambda_2).
        \end{aligned}
    \end{equation*}
    If
    \begin{equation} \label{eq:penalty_condition}
        2\min(\lambda_1,\lambda_2) > \mathbb{E}[|X|_F^3]+2R\,\mathbb{E}[|X|_F^5],
    \end{equation}
    then $G$ is strongly convex on $\mathcal B_R$ with modulus
    \begin{equation*}
        \mu = 2\min(\lambda_1,\lambda_2) - \mathbb{E}[|X|_F^3] - 2R\,\mathbb{E}[|X|_F^5] > 0.
    \end{equation*}
\end{proposition}
This proposition gives the basic geometry needed for the SGD analysis. The Lipschitz constant controls deterministic Taylor remainders, while the lower bound $\mu$ gives contraction toward the population target. The condition is simple: it lets the ridge curvature dominate a uniform envelope for the indefinite attention-curvature term and does not rely on the positive density-curvature term.

\begin{proposition}[Interiority of $\theta^*$] \label{prop:interior}
    Suppose \eqref{eq:penalty_condition} holds, $\mathbb{E}[|X|_F^5]>0$, and
    \begin{equation} \label{eq:radius_condition}
        R^2 > \frac{\mathbb{E}[|X|_F]}{2\,\mathbb{E}[|X|_F^5]}.
    \end{equation}
    Then $\theta^*$ is unique and lies in the interior of $\mathcal B_R$, so $\nabla G(\theta^*)=0$, and
    \begin{equation*}
        |\theta^*|_2 \le \frac{\mathbb{E}[|X|_F]}{2\min(\lambda_1,\lambda_2)-\mathbb{E}[|X|_F^3]} \le \frac{\mathbb{E}[|X|_F]}{2R\,\mathbb{E}[|X|_F^5]} < R.
    \end{equation*}
\end{proposition}

Interiority is important because it separates the population target from the projection constraint. Once $\theta^*$ is strictly inside $\mathcal B_R$, the first-order condition is the ordinary equation $\nabla G(\theta^*)=0$, and the projection used by the algorithm can be treated as a stabilization device rather than as part of the defining population equation. The radius condition is sufficient rather than sharp. It reflects the same conservative choice of discarding the positive density-curvature term.

Together, Propositions~\ref{prop:strong_convex} and \ref{prop:interior} provide the local geometry used throughout the rest of the paper. Equation~\eqref{eq:hessian_G} separates density curvature, attention curvature, and ridge curvature. Condition~\eqref{eq:penalty_condition} ensures that the ridge contribution controls the only term with unrestricted sign, while \eqref{eq:radius_condition} keeps the resulting target away from the boundary of the parameter ball.

\section{Moment Convergence} \label{sec:convergence}

The first result is finite-sample and non-asymptotic: it shows how initialization and stochastic-gradient noise enter the parameter error separately.

For $p\ge2$, define
\begin{equation}
    \kappa_p = \left\{\mathbb{E}[(|X|_F+|X|_F^3)^p]\right\}^{1/p}.
\end{equation}
This quantity summarizes the moment size of the stochastic gradients on $\mathcal{B}_R$. It appears in the step-size restriction and in the noise term of the finite-sample bound.

\begin{theorem}[$L^p$ convergence] \label{thm:consistency}
    Let Assumption~\ref{asmp:density} hold together with \eqref{eq:penalty_condition}, $\mathbb{E}[|X|_F^5]>0$, and \eqref{eq:radius_condition}. Fix $p\ge2$, assume $X\in\mathcal L^{3p}$, and let $\theta_0\in\mathcal B_R$ be deterministic. Suppose
    \begin{equation} \label{eq:step_bound}
        0 < \gamma_t\le\overline\gamma < \frac{2\mu}{L_R^2+8(p-1)\kappa_p^2}.
    \end{equation}
    Choose $\alpha_R>0$ such that
    \begin{equation}
        \alpha_R \le \min \left\{ \overline\gamma^{-1}, 2\mu-\overline\gamma[L_R^2+8(p-1)\kappa_p^2] \right\}.
    \end{equation}
    Then, for every $T\ge1$,
    \begin{equation} \label{eq:Lp_bound}
        \begin{aligned}
        \|\theta_T-\theta^*\|_p^2 &\le e^{-\alpha_R\sum_{t=1}^T\gamma_t} |\theta_0-\theta^*|_2^2\\
        &\quad + b_p \sum_{t=1}^T \gamma_t^2 e^{-\alpha_R\sum_{k=t+1}^T\gamma_k},
        \end{aligned}
    \end{equation}
    where $b_p=8(p-1)\kappa_p^2(1+|\theta^*|_2)^2$. If $\gamma_t=\gamma_0t^{-a}$ with $a\in(0,1)$ and \eqref{eq:step_bound} holds, then
    \begin{equation} \label{eq:polynomial_rate}
        \|\theta_T-\theta^*\|_p^2=O(\gamma_T)=O(T^{-a}).
    \end{equation}
\end{theorem}

The theorem makes the role of the learning-rate sequence explicit. In \eqref{eq:Lp_bound}, the initialization error decays as $e^{-\alpha_R\sum_{t\le T}\gamma_t}$, exponentially in $T^{1-a}$ for polynomial steps. Later contraction discounts past gradient noise, leaving an effective window of order $1/\gamma_T$ and squared error $O(\gamma_T)$ without requiring $a>1/2$. This $L^p$ bound concerns parameter error around the regularized prompt-level target and later controls nonlinear and indicator-driven remainders in the distributional expansion.

\section{Asymptotic Normality} \label{sec:CLT}

The proof of the distribution of the last iterate has three ingredients: local smoothness of the population Hessian, stochastic continuity of the sample subgradient, and an approximation of the nonlinear recursion by a linear stochastic recursion near $\theta^*$. Assumption~\ref{asmp:density_lipschitz} supplies the additional density smoothness used in this section.

\begin{lemma}[Local smoothness of the Hessian]
    \label{lemma:hessian_smoothness}
    Suppose Assumptions~\ref{asmp:density} and \ref{asmp:density_lipschitz} hold and $X\in\mathcal L^9$. For $|\theta-\theta^*|_2\le R$,
    \begin{equation*}
        |\nabla^2G(\theta)-\nabla^2G(\theta^*)|_2 \le L_R^{(\mathrm H)}|\theta-\theta^*|_2,
    \end{equation*}
    where
    \begin{equation*}
        \begin{aligned}
            L_R^{(\mathrm H)} &= \widetilde C\,\mathbb{E}[(|X|_F+2R|X|_F^3)^3]\\
            &\quad + 3C\,\mathbb{E}[(|X|_F+2R|X|_F^3)(|X|_F^3+4R|X|_F^5)]\\
            &\quad + 6\,\mathbb{E}[|X|_F^5] + 14R\,\mathbb{E}[|X|_F^7].
        \end{aligned}
    \end{equation*}
\end{lemma}
This lemma justifies a second-order Taylor expansion of the population gradient around $\theta^*$. In the central limit theory proof, it makes the deterministic linearization error smaller than the current stochastic scale $\sqrt{\gamma_t}$.

\begin{lemma}[Stochastic H\"older continuity] \label{lemma:holder_continuity}
    Under Assumption~\ref{asmp:density}, if $X\in\mathcal L^{5p}$ for $p\ge2$, then for $\theta,\theta'\in\mathcal B_R$,
    \begin{equation} \label{eq:holder}
        \begin{split}
            \|\nabla g(\theta;\xi,\lambda_1,\lambda_2) - \nabla g(\theta'; \xi, &\lambda_1, \lambda_2)\|_p \\
            &\le H_{p,R}|\theta-\theta'|_2^{1/p}.
        \end{split}
    \end{equation}
    Here
    \begin{equation*}
        \begin{aligned}
            H_{p,R} &= (2R)^{1-1/p} \left\{\mathbb{E}[(|X|_F^3+2R|X|_F^5)^p]\right\}^{1/p}\\
            & \quad + 2(2R)^{1-1/p}\max(\lambda_1,\lambda_2)\\
            &\quad + \left\{C\,\mathbb{E}[(|X|_F+R|X|_F^3)^{p+1}]\right\}^{1/p}.
        \end{aligned}
    \end{equation*}
\end{lemma}
The sample subgradient is not Lipschitz because the indicator in the quantile score can jump. The bounded conditional density compensates for this jump: two indicators differ only when $Y$ lies between two nearby fitted values, an event whose probability is proportional to the distance between those fitted values. This yields the weaker H\"older continuity in \eqref{eq:holder}, which is still sufficient after contraction localizes the recursion near the current time.

For the remainder of this section, take $\gamma_t=\gamma_0t^{-a}$ with $a\in(1/2,1)$ and $\gamma_0\in(0,\overline\gamma]$. This schedule satisfies $\sum_t \gamma_t = \infty$ and $\sum_t \gamma_t^2 < \infty$. It also implies that contraction weights concentrate sums near their endpoint. Specifically, for any constant $c > 0$, $c \gamma_0 \le 1/2$ and
\begin{equation} \label{eq:w_notation}
    w_{k+1:t}(c) = \prod_{j=k+1}^t(1-c\gamma_j),
\end{equation}
the weighted sums used below satisfy $\sum_{k=1}^t\gamma_k^{1+s}w_{k+1:t}(c)=O(\gamma_t^s)$ for $s>0$.

Before treating the projection term, upgrade the pointwise moment bound to a tail-trajectory bound. Let
\begin{equation}
    K_R^2 = \mathbb{E}[(|X|_F+R|X|_F^3+2\max(\lambda_1,\lambda_2)R)^2].
\end{equation}
Then, for every $m\ge0$ and $z>0$ (Lemma~\ref{lemma:long_run_escape}),
\begin{equation} \label{eq:escape_bound}
    \begin{aligned}
        &\mathbb P\left(\sup_{t\ge m}|\theta_t-\theta^*|_2>z\right) \\
        \le \; & z^{-2} \left\{ \mathbb{E}[|\theta_m-\theta^*|_2^2] + K_R^2\sum_{k=m+1}^{\infty}\gamma_k^2 \right\}.
    \end{aligned}
\end{equation}
For polynomial steps, the right-hand side is $O(z^{-2}m^{1-2a})$.

\begin{proposition}[Asymptotic inactivity of projection] \label{prop:projection_inactive}
    Let the conditions of Theorem~\ref{thm:consistency} hold with $p=2$ and $a\in(1/2,1)$. Define
    \begin{equation*}
        \widetilde\theta_t = \theta_{t-1} - \gamma_t \nabla g(\theta_{t-1};\xi_t,\lambda_1,\lambda_2)
    \end{equation*}
    and $\mathcal E_m=\{\theta_t\ne\widetilde\theta_t\text{ for some }t\ge m\}$. Then
    \begin{equation*}
        \mathbb P(\mathcal E_m)=O(m^{1-2a}) \longrightarrow 0,
    \end{equation*}
    and projection is activated only finitely many times almost surely.
\end{proposition}
This result formalizes the role of projection in the present setting.
Projection keeps the recursion in the region where the derivative and
curvature bounds are valid, but it does not affect the first-order
asymptotic distribution. The interior margin around $\theta^*$, together
with consistency and square summability of the learning rates, ensures that
projection is activated only finitely many times almost surely.

Define
\begin{equation} \label{eq:clt_objects}
    \begin{aligned}
        A & =\nabla^2G(\theta^*;\lambda_1,\lambda_2),\\
        \zeta_t&=\nabla g(\theta^*;\xi_t,\lambda_1,\lambda_2),\\
        S & =\mathbb{E}[\zeta_t\zeta_t^\top].
    \end{aligned}
\end{equation}
Interiority gives $\mathbb{E}[\zeta_t]=0$. Write $\nu^*=\nu_{\max}(A)$, $\nu_*=\nu_{\min}(A)$, and set $\nu=\min(\nu_*,\alpha_R)$, where $\alpha_R$ is the constant chosen in Theorem~\ref{thm:consistency} with $p=2$.

The passage to the limit distribution rests on a standard local linearization of the recursion around $\theta^*$. The initialization transient, deterministic Taylor remainder, and state-dependent martingale remainder are of order $o_{\mathbb P}(\sqrt{\gamma_t})$, while Proposition~\ref{prop:projection_inactive} ensures that the projection correction is asymptotically negligible. The leading linearized noise term is asymptotically Gaussian, and its normalized covariance converges to the unique solution $\Sigma$ of the continuous Lyapunov equation \eqref{eq:lyap} \citep{Fabian1968, BenvenisteEtAl1990, KushnerYin2003}. The equation expresses a balance between local contraction and new gradient noise: $A$ determines how quickly perturbations are damped in each local direction, while $S$ determines how strongly the stochastic oracle excites those directions. This balance is specific to the last iterate at its current learning-rate scale.

\begin{theorem}[Central limit theorem for the last iterate]
    \label{thm:qclt}
    Suppose Assumptions~\ref{asmp:density} and \ref{asmp:density_lipschitz} hold together with \eqref{eq:penalty_condition}, $\mathbb{E}[|X|_F^5]>0$, \eqref{eq:radius_condition}, and the step-size condition \eqref{eq:step_bound} with $p=2$. Assume $X\in\mathcal L^{10}$, $S\succ0$, $\gamma_t=\gamma_0t^{-a}$ with $a\in(1/2,1)$, $\gamma_0\nu^*\le1$, and $\nu\gamma_0\le1/2$. Then, for every deterministic $\theta_0\in\mathcal B_R$,
    \begin{equation} \label{eq:qclt}
        \frac{\theta_t-\theta^*}{\sqrt{\gamma_t}} \xrightarrow{d} \mathcal N(0,\Sigma),
    \end{equation}
    where $\Sigma$ is the unique solution of
    \begin{equation} \label{eq:lyap}
        A\Sigma+\Sigma A=S, \qquad \Sigma=\int_0^\infty e^{-Ar}Se^{-Ar}\,\mathrm dr.
    \end{equation}
\end{theorem}

Since $\gamma_t$ decreases, the bounds imposed at $\gamma_1=\gamma_0$ hold for every $t$; $X\in\mathcal L^{10}$ supplies the weaker moments used above. The moment rate in \eqref{eq:polynomial_rate} holds for all $a\in(0,1)$, whereas the CLT requires $a>1/2$ for square summability and eventual projection inactivity. The bound $a<1$ keeps steps nearly constant over the effective window of order $1/\gamma_t$, yielding the $\sqrt{\gamma_t}$ last-iterate scale and Lyapunov covariance.

Under suitable conditions, Polyak--Ruppert averaging \citep{Ruppert1988, PolyakJuditsky1992} instead has a $\sqrt t$ limit with covariance $A^{-1}SA^{-1}$: averaging changes the weights on past gradients, not just the normalization.

\paragraph{Local version.} Conditions \eqref{eq:penalty_condition}, \eqref{eq:radius_condition} and \eqref{eq:step_bound} guarantee convergence to a unique target from every initialization. Proposition~\ref{prop:local_clt} in Appendix drops them: for fixed $\lambda_1,\lambda_2>0$ and any $\gamma_0>0$, if $\theta_t\to\theta^\dagger$ almost surely for an interior $\theta^\dagger$ with $\nabla G(\theta^\dagger)=0$, $\nabla^2G(\theta^\dagger)\succ0$ and positive definite noise covariance, then \eqref{eq:qclt} holds around $\theta^\dagger$ with $A$ and $S$ evaluated at $\theta^\dagger$. This is the result relevant to the simulations.

\section{Experiment}
\label{sec:experiment}

\begin{figure*}[!t]
    \centering
    \includegraphics[width=0.85\textwidth]{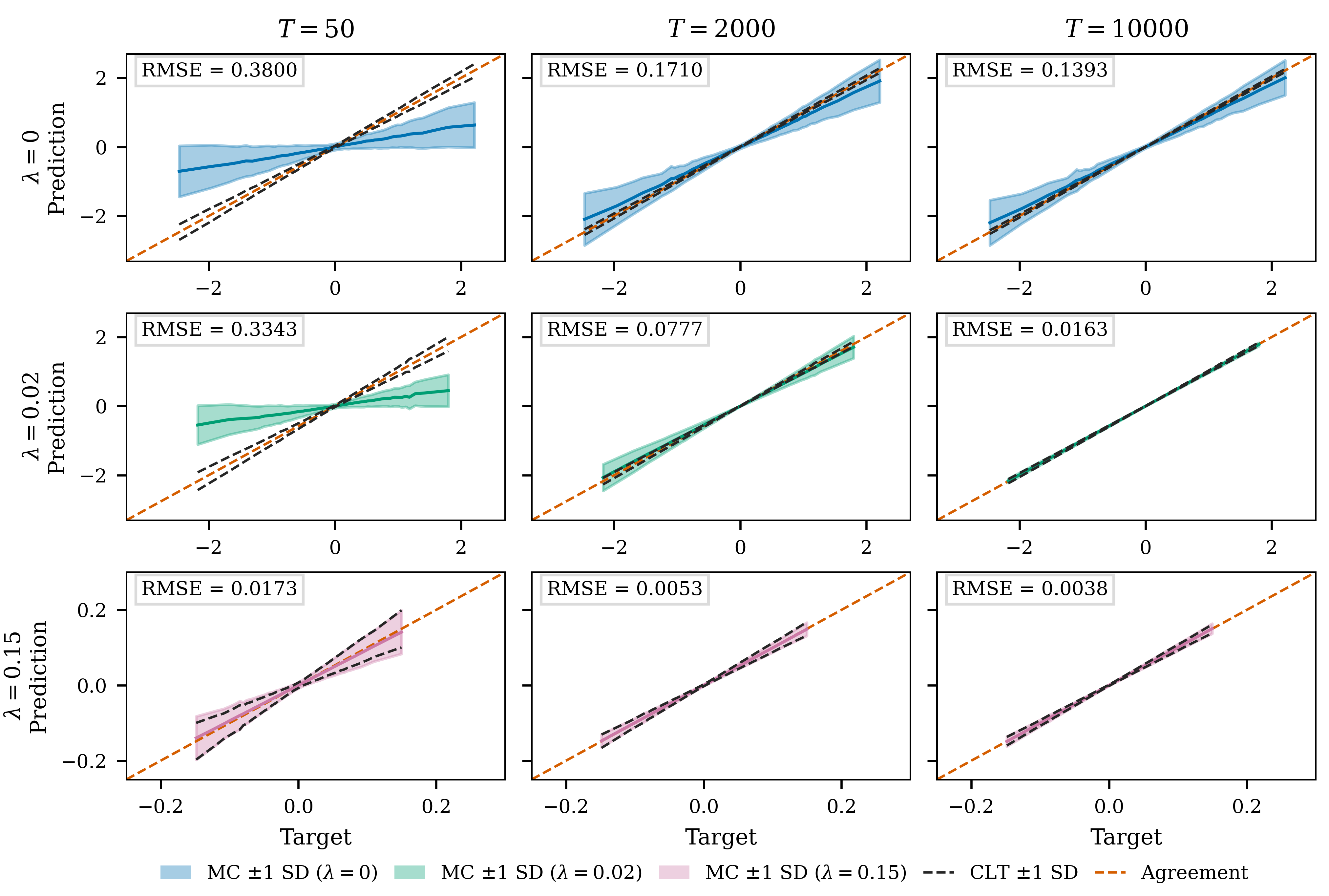}
    \caption{Convergence over 200 replications. Solid curves show binned means; shading and black dashed curves show Monte Carlo and CLT $\pm1$ SD bands.}
    \label{fig:experiment_convergence}
\end{figure*}

We examine convergence to the penalized target, the accuracy of the Gaussian approximation, and prediction of the true conditional median, which equals the conditional mean in this design. Each independent prompt has $d=2$ covariates and $n=10$ context examples. We draw $\widetilde x_{i,t}\sim\operatorname{Unif}[-1,1]^2$, $\beta_t\sim\mathcal N(0,\mathbf I_2)$, and $\varepsilon_{i,t}\sim\mathcal N(0,0.15^2)$ independently. Set $y_{i,t}=\beta_t^\top\widetilde x_{i,t}+\varepsilon_{i,t}$ and $Y_t=f_{\theta^{\mathrm{true}}}(X_t)+\varepsilon_{n+1,t}$, where
\begin{equation*}
    U^{\mathrm{true}}=\begin{pmatrix}0.8&0\\0&0.8\\0.5&0.5\end{pmatrix},
    \qquad v^{\mathrm{true}}=(0.3,0.3,1)^\top.
\end{equation*}
We estimate the median using Algorithm~\ref{alg:penalized_projected_sgd} with $R=3$, $\gamma_t=t^{-0.55}$, and equal penalties $\lambda_1=\lambda_2=\lambda$, over 200 replications and for horizons $T$ from $50$ to $10000$. The test set contains 5000 prompts.

\begin{figure}[!ht]
    \centering
    \includegraphics[width=0.9\columnwidth]{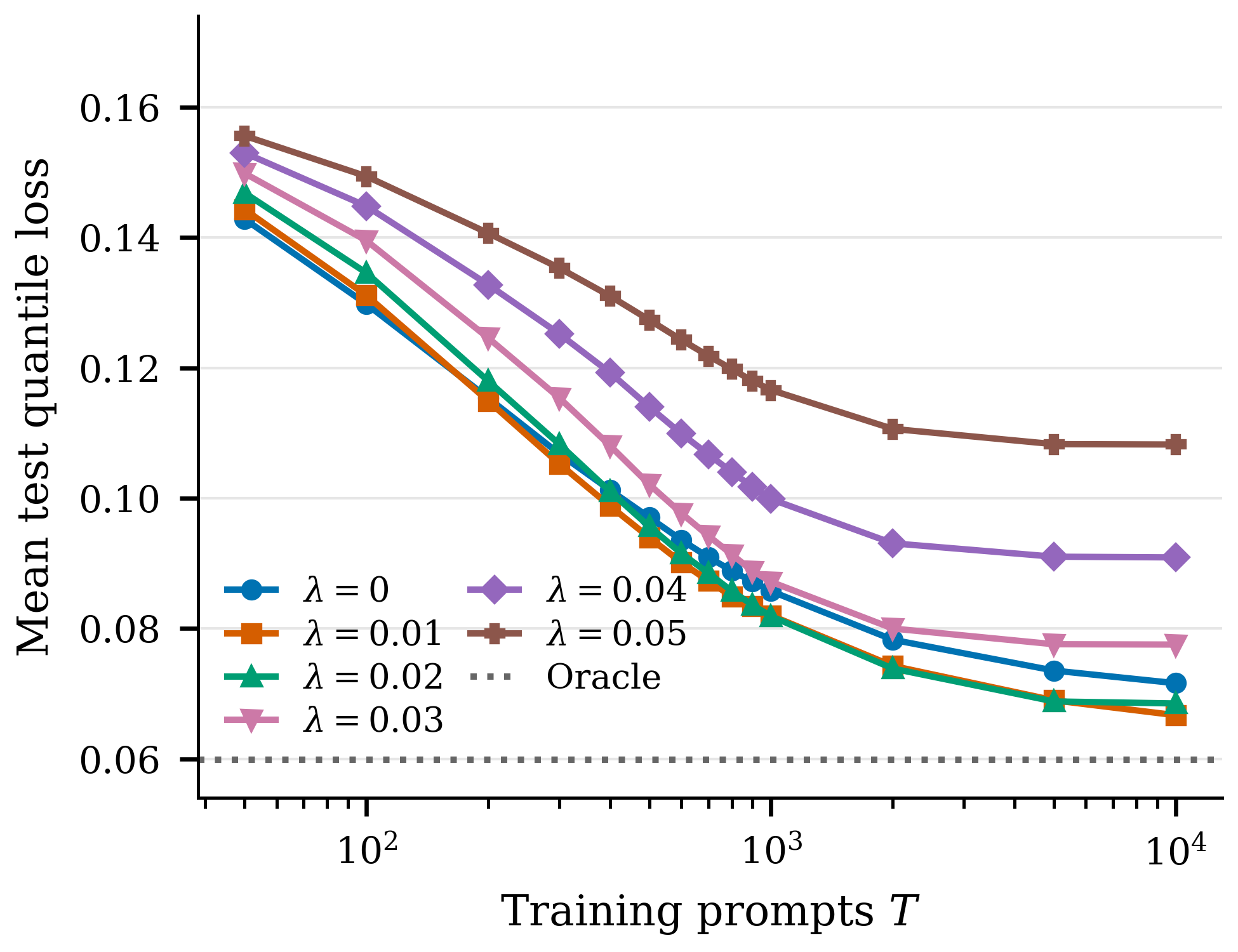}
    \caption{Test quantile loss over 200 Replications.}
    \label{fig:experiment_test_loss}
\end{figure}
At $T=10000$, the RMSE of the test-set predictions relative to the corresponding population (penalized) target is $0.1393$, $0.0163$, and $0.0038$ for $\lambda=0$, $0.02$, and $0.15$, respectively (Figure~\ref{fig:experiment_convergence}). The $\lambda=0.15$ target is shrunk toward zero (predictions within about $\pm0.15$), so its RMSE is on a smaller scale. Even weak regularization narrows the Monte Carlo bands, which closely align with the CLT bands for $\lambda=0.15$. Table~\ref{tab:experiment_coverage} reports the coverage of pointwise 95\% intervals for the target predictions: penalties $\lambda\ge0.02$ reach $0.936$--$0.942$ by $T=5000$, whereas $\lambda=0$ gives $0.899$ at $T=10000$. Figure~\ref{fig:experiment_test_loss} shows predictive performance under the true response distribution. Modest penalties reduce test loss, whereas larger penalties increase it despite faster convergence to their own targets. This illustrates the bias--variance trade-off in estimating the true conditional median: regularization stabilizes estimation but shifts the population target away from that median.

In Appendix~\ref{appendix:additional_experiments}, we also report small prediction losses relative to the penalized target with up to $10201$ parameters and coverage is evaluated for $d\le20$. In addition, we find similar patterns at $\tau\in\{0.05,0.25,0.45,0.95\}$, with stronger regularization needed for accurate coverage in the tails.

\begin{table}[!htbp]
    \caption{Penalized Target Coverage: 95\% Intervals}
    \label{tab:experiment_coverage}
    \begin{center}
        \setlength{\tabcolsep}{3pt}
        \begin{tabular}{@{}rcccccc@{}}
            \hline
            $T$ & $\lambda=0$ & $0.01$ & $0.02$ & $0.03$ & $0.04$ & $0.05$ \\
            \hline
            $50$ & 0.259 & 0.267 & 0.282 & 0.309 & 0.356 & \textbf{0.442} \\
            $400$ & 0.326 & 0.425 & 0.497 & 0.522 & 0.532 & \textbf{0.582} \\
            $800$ & 0.391 & 0.572 & 0.681 & 0.723 & 0.718 & \textbf{0.745} \\
            $2000$ & 0.526 & 0.765 & 0.895 & 0.905 & 0.910 & \textbf{0.919} \\
            $5000$ & 0.689 & 0.922 & 0.940 & \textbf{0.942} & 0.936 & \textbf{0.942} \\
            $10000$ & 0.899 & \textbf{0.942} & \textbf{0.942} & 0.938 & 0.935 & 0.936 \\
            \hline
        \end{tabular}
    \end{center}
\end{table}

\section{Conclusion}
\label{sec:conclusion}

We establish finite-sample $L^p$ bounds and a last-iterate CLT for softmax-attention quantile learning via regularized projected SGD, characterizing convergence and uncertainty around a fixed-penalty target. Population smoothness, ridge regularization, and eventual projection inactivity yield asymptotic normality at scale $\sqrt{\gamma_t}$, with Lyapunov covariance. Simulations illustrate convergence and CLT accuracy. Debiased inference for the unregularized target, feasible estimation of the Lyapunov covariance, and sharper local curvature conditions remain future work.

\bibliography{reference}

\clearpage
\appendix
\onecolumn
\papertitle{Attention to Quantiles: Appendix}

\section{Derivation of Multi-Token Softmax Attention} \label{appendix:softmax}

We suppress the index $t$ and write $X = (x_1, \ldots, x_{n+1})$ as in \eqref{eq:prompt_matrix}, with query token $x_{n+1} = (\widetilde{x}_{n+1}^{\top}, 0)^{\top}$. Let $e_{n+1}\in\mathbb{R}^{n+1}$ denote the last standard basis vector, so that $Xe_{n+1}=x_{n+1}$. We begin from the full self-attention operation with a square score matrix $\bar U\in\mathbb{R}^{(d+1)\times(d+1)}$ and a square value matrix $V\in\mathbb{R}^{(d+1)\times(d+1)}$; any conventional score-scaling factor is absorbed into $\bar U$. Since $\sigma_s$ acts column-wise, the full attention-weight matrix and the corresponding output (including the residual) are
\begin{equation} \label{eq:full_attention}
    \sigma_s\left(X^{\top}\bar U X\right),
    \qquad
    X + VX\sigma_s\left(X^{\top}\bar U X\right).
\end{equation}
The prediction for the query uses only the last column of this output. By column-wise application of the softmax and $Xe_{n+1}=x_{n+1}$,
\begin{equation} \label{eq:query_attention_column}
    \sigma_s\left(X^{\top}\bar U X\right)e_{n+1}
    = \sigma_s\left(X^{\top}\bar U Xe_{n+1}\right)
    = \sigma_s\left(X^{\top}\bar U x_{n+1}\right),
\end{equation}
and hence the query column of the full output is
\begin{equation} \label{eq:query_attention_output}
    x_{n+1} + VX\sigma_s\left(X^{\top}\bar U x_{n+1}\right).
\end{equation}
This explains why a single query vector, rather than the full matrix $X$, appears inside the softmax in the scalar estimator: it is the last column of the full self-attention operation.

We now reduce the parameterization using the masked form of the query token. Partition
\begin{equation}
    \bar{U} = \begin{pmatrix} U_{11} & u_{12} \\ u_{21}^{\top} & u_{22} \end{pmatrix},
    \qquad
    V = \begin{pmatrix} V_{11} & v_{12} \\ v_{21}^{\top} & v_{22} \end{pmatrix},
\end{equation}
with $U_{11}, V_{11} \in \mathbb{R}^{d \times d}$, $u_{12}, u_{21}, v_{12}, v_{21} \in \mathbb{R}^{d}$, and $u_{22}, v_{22} \in \mathbb{R}$. The score transformation of the query reads
\begin{equation} \label{eq:Uz}
    \bar{U} x_{n+1} =
    \begin{pmatrix} U_{11} & u_{12} \\ u_{21}^{\top} & u_{22} \end{pmatrix}
    \begin{pmatrix} \widetilde{x}_{n+1} \\ 0 \end{pmatrix}
    =
    \begin{pmatrix} U_{11} \widetilde{x}_{n+1} \\ u_{21}^{\top} \widetilde{x}_{n+1} \end{pmatrix}
    \;=\; U\, \widetilde{x}_{n+1} \quad \in \mathbb{R}^{d+1},
\end{equation}
with $U := \begin{pmatrix} U_{11} \\ u_{21}^{\top} \end{pmatrix} \in \mathbb{R}^{(d+1)\times d}$, which consists of the first $d$ columns of $\bar U$. The zero in the masked query token eliminates the last column $(u_{12}^{\top},u_{22})^{\top}$ of $\bar U$ from $\bar Ux_{n+1}$. Consequently, the query-attention weights depend on $\bar U$ only through $U$, and \eqref{eq:query_attention_column} becomes
\begin{equation} \label{eq:query_attention_reduced}
    \sigma_s\!\left(X^{\top}\bar U X\right)e_{n+1}
    = \sigma_s\!\left(X^{\top}U\widetilde{x}_{n+1}\right).
\end{equation}
We may therefore parameterize the query-token estimator directly by $U \in \mathbb{R}^{(d+1)\times d}$ without loss of information relevant to the query prediction.

The attention scores against all $n+1$ tokens are therefore
\begin{equation} \label{eq:scores}
    X^{\top} U \widetilde{x}_{n+1} =
    \begin{pmatrix}
        \widetilde{x}_1^{\top} & y_1 \\
        \vdots & \vdots \\
        \widetilde{x}_n^{\top} & y_n \\
        \widetilde{x}_{n+1}^{\top} & 0
    \end{pmatrix}
    \begin{pmatrix} U_{11} \widetilde{x}_{n+1} \\ u_{21}^{\top} \widetilde{x}_{n+1} \end{pmatrix}
    =
    \begin{pmatrix}
        \widetilde{x}_1^{\top} U_{11} \widetilde{x}_{n+1} + y_1\, u_{21}^{\top} \widetilde{x}_{n+1} \\
        \vdots \\
        \widetilde{x}_n^{\top} U_{11} \widetilde{x}_{n+1} + y_n\, u_{21}^{\top} \widetilde{x}_{n+1} \\
        \widetilde{x}_{n+1}^{\top} U_{11} \widetilde{x}_{n+1}
    \end{pmatrix} \quad \in \mathbb{R}^{n+1}.
\end{equation}
To lighten notation, write $\sigma_i := \sigma_s\!\left(X^{\top} U \widetilde{x}_{n+1}\right)_i$, so that $\sigma_i > 0$ and $\sum_{i=1}^{n+1} \sigma_i = 1$. Aggregating the tokens with these weights gives
\begin{equation} \label{eq:Xsigma}
    X\, \sigma_s\!\left(X^{\top} U \widetilde{x}_{n+1}\right)
    =
    \begin{pmatrix}
        \widetilde{x}_1 & \ldots & \widetilde{x}_n & \widetilde{x}_{n+1} \\
        y_1 & \ldots & y_n & 0
    \end{pmatrix}
    \begin{pmatrix} \sigma_1 \\ \vdots \\ \sigma_{n+1} \end{pmatrix}
    =
    \begin{pmatrix} \sum_{i=1}^{n+1} \sigma_i\, \widetilde{x}_i \\[4pt] \sum_{i=1}^{n} \sigma_i\, y_i \end{pmatrix},
\end{equation}
where the second block stops at $n$ because the last column of $X$ has a zero in that row. Substituting the reduced weights from \eqref{eq:query_attention_reduced} into the query output \eqref{eq:query_attention_output} gives
\begin{subequations}
    \begin{align}
        x_{n+1} + VX \sigma_s (X^{\top} U \widetilde{x}_{n+1})
        &= \begin{pmatrix} \widetilde{x}_{n+1} \\ 0 \end{pmatrix}
        + \begin{pmatrix} V_{11} & v_{12} \\ v_{21}^{\top} & v_{22} \end{pmatrix}
        \begin{pmatrix} \sum_{i=1}^{n+1} \sigma_i\, \widetilde{x}_i \\[4pt] \sum_{i=1}^{n} \sigma_i\, y_i \end{pmatrix} \\
        \label{eq:softattn2}
        &= \begin{pmatrix}
            \widetilde{x}_{n+1} + V_{11} \sum_{i=1}^{n+1} \sigma_i\, \widetilde{x}_i + v_{12} \sum_{i=1}^{n} \sigma_i\, y_i \\
            v_{21}^{\top} \sum_{i=1}^{n+1} \sigma_i\, \widetilde{x}_i + v_{22} \sum_{i=1}^{n} \sigma_i\, y_i
        \end{pmatrix}.
    \end{align}
\end{subequations}
To predict the scalar $y_{n+1}$ we only need the last entry of \eqref{eq:softattn2}; the residual drops out there because the query response is masked to zero. Discarding all unnecessary parameters gives
\begin{equation}
    \widehat{y}_{n+1} = v_{21}^{\top} \sum_{i=1}^{n+1} \sigma_i\, \widetilde{x}_i + v_{22} \sum_{i=1}^{n} \sigma_i\, y_i
    = v^{\top} X\, \sigma_s\!\left(X^{\top} U \widetilde{x}_{n+1}\right),
\end{equation}
with $v = (v_{21}^{\top}, v_{22})^{\top}$, which gives \eqref{eq:softmax_model_final} and \eqref{eq:softmax_model}.

\section{Auxiliary Lemmas}

\begin{lemma}[Gradient of the attention predictor]
\label{lemma:gradient_formula}
Let $f_\theta$ be as in \eqref{eq:softmax_model} with
$\theta=(u^\top,v^\top)^\top$, $u=\operatorname{vec}(U)$. Then
$f_\theta(X)$ is infinitely differentiable in $\theta$ and
\eqref{eq:softmax_gradient} holds, where
$D_\sigma=\operatorname{diag}\{\sigma_s(s)\}-\sigma_s(s)\sigma_s(s)^\top$
and $s=X^\top U\widetilde x_{n+1}$.
\end{lemma}

\begin{proof}
Write $s=s(U)=X^\top U\widetilde x_{n+1}\in\mathbb R^{n+1}$ and
$p=\sigma_s(s)$, so that $f_\theta(X)=v^\top Xp$. Since $\sigma_s$ is
smooth and $s$ is linear in $U$, $f_\theta$ is smooth in $\theta$.

\emph{Softmax Jacobian.} Differentiating
$p_i=e^{s_i}/\sum_{k}e^{s_k}$ gives
$\partial p_i/\partial s_j=p_i(\delta_{ij}-p_j)$, that is
$\partial p/\partial s=\operatorname{diag}(p)-pp^\top=D_\sigma$, which is
symmetric and satisfies $D_\sigma\mathbf 1_{n+1}=0$.

\emph{Value block.} The weights $p$ do not depend on $v$ and
$f_\theta(X)$ is linear in $v$, so
$\nabla_vf_\theta(X)=Xp=X\sigma_s(X^\top U\widetilde x_{n+1})$.

\emph{Attention block.} Since $f_\theta(X)=v^\top Xp$ we have
$\partial f_\theta(X)/\partial p=X^\top v$, hence by the chain rule
\[
    a:=\frac{\partial f_\theta(X)}{\partial s}
    =D_\sigma^\top X^\top v=D_\sigma X^\top v .
\]
For a perturbation $\mathrm dU$ we have
$\mathrm ds=X^\top(\mathrm dU)\widetilde x_{n+1}$, so
\[
    \mathrm df
    =a^\top X^\top(\mathrm dU)\widetilde x_{n+1}
    =\operatorname{tr}\!\big(\widetilde x_{n+1}a^\top X^\top\,\mathrm dU\big).
\]
Comparing with $\mathrm df=\operatorname{tr}\{(\nabla_Uf_\theta)^\top\mathrm dU\}$
and using $D_\sigma^\top=D_\sigma$ yields
\[
    \nabla_Uf_\theta(X)
    =Xa\,\widetilde x_{n+1}^\top
    =XD_\sigma X^\top v\,\widetilde x_{n+1}^\top
    \in\mathbb R^{(d+1)\times d}.
\]
Stacking $\operatorname{vec}(\nabla_Uf_\theta)$ with $\nabla_vf_\theta$
gives \eqref{eq:softmax_gradient}.
\end{proof}

\begin{remark}
Only the first $d$ columns of the composite attention matrix are
differentiated, because the masked query token has zero last coordinate
and $\sigma_s(X^\top\bar Ux_{n+1})=\sigma_s(X^\top U\widetilde x_{n+1})$;
this is why $\widetilde x_{n+1}$ rather than $x_{n+1}$ appears in the
outer product. Equivalently,
$\nabla_uf_\theta(X)=(\widetilde x_{n+1}\otimes I_{d+1})XD_\sigma X^\top v$,
which is the convenient form for computing $\nabla_\theta^2f_\theta(X)$
in \eqref{eq:derivative_bounds}.
\end{remark}

\begin{lemma}[Non-expansiveness of Euclidean projection] \label{lemma:non-expansive}
    Let $C \subset \mathbb{R}^d$ be a nonempty, closed, convex set, and let $\Pi_C$ denote the Euclidean projection onto $C$. Then for any $x,y \in \mathbb{R}^d$,
    \begin{equation}
        |\Pi_C(x)-\Pi_C(y)|_2 \le |x-y|_2.
    \end{equation}
\end{lemma}
\begin{proof}
Let $x,y \in \mathbb{R}^d$, and denote by $\langle \cdot, \cdot \rangle$ the standard Euclidean inner product on $\mathbb{R}^d$, so that $|a|_2^2 = \langle a, a \rangle$. By the variational characterization of projections onto closed convex sets,
\begin{equation}
    \langle x-\Pi_C(x), u-\Pi_C(x) \rangle \le 0 \quad \forall u \in C, \qquad \langle y - \Pi_C(y), u-\Pi_C(y) \rangle \le 0 \quad \forall u \in C.
\end{equation}
Taking $u=\Pi_C(y)$ in the first inequality and $u=\Pi_C(x)$ in the second yields
\begin{equation}
    \langle x - \Pi_C(x), \Pi_C(y)-\Pi_C(x) \rangle \le 0, \qquad \langle y-\Pi_C(y), \Pi_C(x)-\Pi_C(y) \rangle \le 0.
\end{equation}
Adding the two inequalities gives
\begin{equation}
    \langle x-y, \Pi_C(x)-\Pi_C(y) \rangle \ge |\Pi_C(x)-\Pi_C(y)|_2^2.
\end{equation}
Applying Cauchy--Schwarz,
\begin{equation}
    |\Pi_C(x)-\Pi_C(y)|_2^2 \le |x-y|_2 \, |\Pi_C(x)-\Pi_C(y)|_2,
\end{equation}
which implies $|\Pi_C(x)-\Pi_C(y)|_2 \le |x-y|_2$.
\end{proof}

\subsection{Derivative bounds for the softmax attention map} \label{appendix:softmax_derivatives}
Throughout, fix a prompt matrix $X \in \mathbb{R}^{(d+1) \times (n+1)}$ with last column $x_{n+1} = (\widetilde{x}_{n+1}^{\top},0)^{\top}$, recall $\theta = (u^{\top}, v^{\top})^{\top}$ with $u = \mathrm{vec}(U)$ and $U \in \mathbb{R}^{(d+1)\times d}$, recall $D_\sigma$ from \eqref{eq:softmax_gradient}, and recall $\delta_{ij} = \mathbf{1}\{i = j\}$ for the Kronecker delta and $e_i$ for the $i$-th standard basis vector. We use repeatedly that $|X|_2 \leq |X|_F$ and $|\widetilde{x}_{n+1}|_2 = |x_{n+1}|_2 \leq |X|_F$.

\begin{lemma}[Derivative bounds] \label{lemma:softmax_derivatives}
    The map $\theta \mapsto f_\theta(X)$ is infinitely differentiable, and the following hold.
    \begin{enumerate}
        \item[(i)] $D_\sigma$ is symmetric positive semi-definite and $|D_\sigma|_2 \leq \max_i \sigma_s\!\left(X^{\top} U \widetilde{x}_{n+1}\right)_i \leq 1$.
        \item[(ii)] For any $m \geq 1$ and any $c, z \in \mathbb{R}^{m}$, $\;\big|\nabla_z^2 \big(c^{\top} \sigma_s(z)\big)\big|_2 \leq 2 |c|_\infty$.
        \item[(iii)] \emph{(Gradient envelope)} $\big|\nabla_\theta f_\theta(X)\big|_2 \leq |X|_F + |X|_F^3\, |v|_2$.
        \item[(iv)] \emph{(Hessian envelope)} $\big|\nabla_\theta^2 f_\theta(X)\big|_2 \leq |X|_F^3 + 2 |X|_F^5\, |v|_2$.
        \item[(v)] \emph{(Local Lipschitz continuity of $f$)} For all $\theta, \theta' \in \mathcal{B}_R$,
        \begin{equation*}
            \big|f_\theta(X) - f_{\theta'}(X)\big| \leq \big(|X|_F + R\,|X|_F^3\big)\,\big|\theta - \theta'\big|_2 .
        \end{equation*}
        \item[(vi)] \emph{(Local Lipschitz continuity of $\nabla_\theta f$)} For all $\theta, \theta' \in \mathcal{B}_R$,
        \begin{equation*}
            \big|\nabla_\theta f_\theta(X) - \nabla_\theta f_{\theta'}(X)\big|_2 \leq \big(|X|_F^3 + 2R\,|X|_F^5\big)\,\big|\theta - \theta'\big|_2 .
        \end{equation*}
        \item[(vii)] \emph{(Third-derivative envelope and local Lipschitz continuity of $\nabla_\theta^2 f$)} For all $\theta$,
        \begin{equation*}
            \big|\nabla_\theta^3 f_\theta(X)\big|_2 \leq 6|X|_F^5 + 7|X|_F^7\,|v|_2 ,
        \end{equation*}
        and consequently, for all $\theta, \theta' \in \mathcal{B}_R$,
        \begin{equation*}
            \big|\nabla_\theta^2 f_\theta(X) - \nabla_\theta^2 f_{\theta'}(X)\big|_2 \leq \big(6|X|_F^5 + 7R\,|X|_F^7\big)\,\big|\theta - \theta'\big|_2 .
        \end{equation*}
    \end{enumerate}
\end{lemma}

\begin{proof}
Smoothness is immediate: $X^{\top} U \widetilde{x}_{n+1}$ is linear in $u$, $\sigma_s$ is real-analytic, and $f_\theta(X)$ is bilinear in $v$ and $\sigma_s(X^{\top} U \widetilde{x}_{n+1})$.

\textbf{(i)} Differentiating $\sigma_s(z)_i = e^{z_i}/\sum_k e^{z_k}$ gives $\partial \sigma_s(z)_i/\partial z_j = \sigma_s(z)_i\big(\delta_{ij} - \sigma_s(z)_j\big)$, so the Jacobian at $z$ is $\operatorname{diag}(\sigma_s(z)) - \sigma_s(z)\sigma_s(z)^{\top}$, which at $z = X^{\top} U \widetilde{x}_{n+1}$ is $D_\sigma$. For any $y \in \mathbb{R}^{m}$, writing $\sigma_i := \sigma_s(z)_i$,
\begin{equation*}
    y^{\top}\big(\operatorname{diag}(\sigma_s(z)) - \sigma_s(z)\sigma_s(z)^{\top}\big) y = \sum_i \sigma_i y_i^2 - \Big(\sum_i \sigma_i y_i\Big)^2 \geq 0
\end{equation*}
by Jensen's inequality, and the left-hand side is at most $\sum_i \sigma_i y_i^2 \leq (\max_i \sigma_i)|y|_2^2 \leq |y|_2^2$.

\textbf{(ii)} Differentiating once more,
\begin{equation*}
    \frac{\partial^2 \sigma_s(z)_i}{\partial z_j \partial z_k} = \sigma_i(\delta_{ij} - \sigma_j)(\delta_{ik} - \sigma_k) - \sigma_i \sigma_j (\delta_{jk} - \sigma_k),
\end{equation*}
so that, contracting with $c$,
\begin{equation*}
    \nabla_z^2 \big(c^{\top}\sigma_s(z)\big) = \sum_{i=1}^{m} c_i \sigma_i (e_i - \sigma_s(z))(e_i - \sigma_s(z))^{\top} - \Big(\sum_{i=1}^{m} c_i \sigma_i\Big)\big(\operatorname{diag}(\sigma_s(z)) - \sigma_s(z)\sigma_s(z)^{\top}\big).
\end{equation*}
A direct computation gives the identity $\sum_i \sigma_i (e_i - \sigma_s(z))(e_i - \sigma_s(z))^{\top} = \operatorname{diag}(\sigma_s(z)) - \sigma_s(z)\sigma_s(z)^{\top}$. Since each summand $(e_i - \sigma_s(z))(e_i - \sigma_s(z))^{\top}$ is positive semi-definite, for any unit vector $y$,
\begin{equation*}
    \Big| y^{\top}\Big(\sum_i c_i \sigma_i (e_i - \sigma_s(z))(e_i - \sigma_s(z))^{\top}\Big) y \Big|
    \leq |c|_\infty \sum_i \sigma_i \big(y^{\top}(e_i - \sigma_s(z))\big)^2 \leq |c|_\infty ,
\end{equation*}
where the last step uses the identity and (i). The second term is bounded by $|c|_\infty$ in the same way, and the matrix is symmetric, so its spectral norm is at most $2|c|_\infty$.

\textbf{(iii)} By \eqref{eq:softmax_gradient}, the $v$-block is $X\,\sigma_s(X^{\top} U \widetilde{x}_{n+1})$ and the $u$-block is $\mathrm{vec}\big(X D_\sigma X^{\top} v\, \widetilde{x}_{n+1}^{\top}\big)$. Since the entries of $\sigma_s(\cdot)$ are positive and sum to one, $|\sigma_s(X^{\top} U \widetilde{x}_{n+1})|_2 \leq |\sigma_s(X^{\top} U \widetilde{x}_{n+1})|_1 = 1$, hence
\begin{equation*}
    \big|X \sigma_s(X^{\top} U \widetilde{x}_{n+1})\big|_2 \leq |X|_2 \leq |X|_F ,
\end{equation*}
and, using $|ab^{\top}|_F = |a|_2|b|_2$ together with (i),
\begin{equation*}
    \big|\mathrm{vec}\big(X D_\sigma X^{\top} v\, \widetilde{x}_{n+1}^{\top}\big)\big|_2 = \big|X D_\sigma X^{\top} v\big|_2\, |\widetilde{x}_{n+1}|_2 \leq |X|_2^2 |v|_2 |\widetilde{x}_{n+1}|_2 \leq |X|_F^3 |v|_2 .
\end{equation*}
The claim follows from $\sqrt{a^2 + b^2} \leq a + b$ for $a, b \geq 0$.

\textbf{(iv)} Since $f_\theta(X)$ is linear in $v$, the $v$-block of the Hessian vanishes. Note first that for any $\delta U \in \mathbb{R}^{(d+1)\times d}$,
\begin{equation} \label{eq:dir_bound}
    \big|X^{\top} \delta U\, \widetilde{x}_{n+1}\big|_2 \leq |X|_2\, |\delta U|_2\, |\widetilde{x}_{n+1}|_2 \leq |X|_F^2\, |\delta U|_F .
\end{equation}
Differentiating the $v$-block $X \sigma_s(X^{\top} U \widetilde{x}_{n+1})$ in the direction $\delta U$ gives $X D_\sigma X^{\top} \delta U\, \widetilde{x}_{n+1}$, so by (i) and \eqref{eq:dir_bound} the cross block has spectral norm at most $|X|_2 \cdot |X|_F^2 \leq |X|_F^3$. For the $u$-block, $f_\theta(X) = c^{\top}\sigma_s(z)$ with $c = X^{\top} v$ and $z = X^{\top} U \widetilde{x}_{n+1}$ linear in $U$, so the second directional derivative in the direction $\delta U$ with $|\delta U|_F = 1$ equals
\begin{equation*}
    \big(X^{\top} \delta U\, \widetilde{x}_{n+1}\big)^{\top} \Big[\nabla_z^2 \big(c^{\top}\sigma_s(z)\big)\Big] \big(X^{\top} \delta U\, \widetilde{x}_{n+1}\big),
\end{equation*}
which by (ii), \eqref{eq:dir_bound} and $|c|_\infty \leq |c|_2 \leq |X|_2 |v|_2$ is bounded in absolute value by $2|X|_F |v|_2 \cdot |X|_F^4 = 2|X|_F^5 |v|_2$. As the Hessian has a zero $v$-block, its spectral norm is at most the sum of the norms of the $u$-block and the cross block, which is the stated bound.

\textbf{(v)--(vi)} The ball $\mathcal{B}_R$ is convex, so for $\theta, \theta' \in \mathcal{B}_R$ the segment $\theta_r := \theta' + r(\theta - \theta')$, $r \in [0,1]$, lies in $\mathcal{B}_R$, and its $v$-block satisfies $|v_r|_2 \leq |\theta_r|_2 \leq R$. The fundamental theorem of calculus gives
\begin{equation*}
    f_\theta(X) - f_{\theta'}(X) = \int_0^1 \big\langle \nabla_\theta f_{\theta_r}(X),\, \theta - \theta' \big\rangle \, \mathrm{d}r,
    \qquad
    \nabla_\theta f_\theta(X) - \nabla_\theta f_{\theta'}(X) = \int_0^1 \nabla_\theta^2 f_{\theta_r}(X)\, (\theta - \theta')\, \mathrm{d}r ,
\end{equation*}
and applying (iii) and (iv) under the integral with $|v_r|_2 \leq R$ yields the two claims.

\textbf{(vii)} \emph{Step 1: a cumulant representation of the derivatives of $z \mapsto c^{\top}\sigma_s(z)$.} Fix $z \in \mathbb{R}^{m}$ and let $I$ be a random index on $\{1,\ldots,m\}$ with $\mathbb{P}(I = k) = \sigma_s(z)_k$. For $c, y_1, y_2, y_3 \in \mathbb{R}^{m}$ set $Y_\ell := (y_\ell)_I$ and $\mathcal{C} := c_I$, and define, for $(t_0,t_1,t_2,t_3) \in \mathbb{R}^4$,
\begin{equation*}
    \Psi(t_0,t_1,t_2,t_3) :=  \log \mathbb{E}\Big[\exp\Big(\textstyle\sum_{\ell=1}^{3} t_\ell Y_\ell + t_0\,\mathcal{C}\Big)\Big] ,
\end{equation*}
so that $\Psi$ is the joint cumulant generating function of $(Y_1,Y_2,Y_3,\mathcal{C})$. Define $\Theta(z) = \log (\sum_{k=1}^m \exp(z_k) )$. The cumulant generating function can be further simplified as
\begin{equation}\label{cgf}
\Psi(t_0,t_1,t_2,t_3) = \Theta(z+t_0c+t_1y_1+t_2y_2+t_3y_3)-\Theta(z)
\end{equation}
by plugging in the probability $\mathbb{P}(I = k) = \sigma_s(z)_k$. The derivative of the cumulant generating function evaluated at $0$ gives
\begin{equation*}
\partial_{t_2}\partial_{t_1}\partial_{t_0} \Psi\big|_{0} = \mathrm{cum}(Y_1,Y_2,\mathcal{C}) ,
    \qquad
\partial_{t_3}\partial_{t_2}\partial_{t_1}\partial_{t_0} \Psi\big|_{0} = \mathrm{cum}(Y_1,Y_2,Y_3,\mathcal{C}) .
\end{equation*}
By \eqref{cgf}, taking the derivative of $\Theta$, we obtain
\begin{equation*}
\partial_{t_2}\partial_{t_1}\partial_{t_0} \Psi\big|_{0} = \nabla^3 \Theta (z)[c,y_1,y_2],\qquad\partial_{t_3}\partial_{t_2}\partial_{t_1}\partial_{t_0} \Psi\big|_{0} =\nabla^4 \Theta (z)[c,y_1,y_2,y_3].
\end{equation*}
Notice that $\nabla \Theta(z) = \sigma_s(z)$, we have
\begin{align*}
    &\mathrm{cum}(Y_1,Y_2,\mathcal{C}) =\nabla^2(\sigma_s(z))[c,y_1,y_2]= \nabla_z^2\big(c^{\top}\sigma_s(z)\big)[y_1,y_2],\\
    &\mathrm{cum}(Y_1,Y_2,Y_3,\mathcal{C}) = \nabla^3(\sigma_s(z))[c,y_1,y_2,y_3] = \nabla_z^3\big(c^{\top}\sigma_s(z)\big)[y_1,y_2,y_3].
\end{align*}
Write $\widetilde{W} := W - \mathbb{E}[W]$ for a centered variable. Since $|Y_\ell| \le \max_k |(y_\ell)_k| \le |y_\ell|_2$ we have $|\widetilde{Y}_\ell| \le 2|y_\ell|_2$ and $\mathrm{Var}(Y_\ell) \le \mathbb{E}[Y_\ell^2] \le |y_\ell|_2^2$; likewise $|\widetilde{\mathcal{C}}| \le 2|c|_\infty$ and $\mathrm{Var}(\mathcal{C}) \le |c|_\infty^2$. The third-order joint cumulant is the third central moment, so $|\mathrm{cum}(Y_1,Y_2,\mathcal{C})| = |\mathbb{E}[\widetilde{Y}_1\widetilde{Y}_2\widetilde{\mathcal{C}}]| \le 2|c|_\infty|y_1|_2|y_2|_2$ by Cauchy--Schwarz, which recovers (ii). For the fourth-order joint cumulant of centered variables,
\begin{equation*}
    \mathrm{cum}(Y_1,Y_2,Y_3,\mathcal{C}) = \mathbb{E}\big[\widetilde{Y}_1\widetilde{Y}_2\widetilde{Y}_3\widetilde{\mathcal{C}}\big]
    - \mathbb{E}\big[\widetilde{Y}_1\widetilde{Y}_2\big]\mathbb{E}\big[\widetilde{Y}_3\widetilde{\mathcal{C}}\big]
    - \mathbb{E}\big[\widetilde{Y}_1\widetilde{Y}_3\big]\mathbb{E}\big[\widetilde{Y}_2\widetilde{\mathcal{C}}\big]
    - \mathbb{E}\big[\widetilde{Y}_1\widetilde{\mathcal{C}}\big]\mathbb{E}\big[\widetilde{Y}_2\widetilde{Y}_3\big] .
\end{equation*}
Bounding $|\widetilde{\mathcal{C}}| \le 2|c|_\infty$ and then $|\widetilde{Y}_1| \le 2|y_1|_2$, followed by Cauchy--Schwarz, the first term is at most $4|c|_\infty |y_1|_2|y_2|_2|y_3|_2$; each of the three products is at most $|y_i|_2|y_j|_2 \cdot |y_k|_2 |c|_\infty$. Therefore
\begin{equation} \label{eq:third_softmax}
    \big|\nabla_z^3\big(c^{\top}\sigma_s(z)\big)[y_1,y_2,y_3]\big| \;\le\; 7\,|c|_\infty\,|y_1|_2|y_2|_2|y_3|_2 .
\end{equation}

\emph{Step 2: chain rule.} Write $f_\theta(X) = c^{\top}\sigma_s(z)$ with $c = X^{\top}v$ and $z = X^{\top}U\widetilde{x}_{n+1}$; the map $\theta \mapsto (c,z)$ is linear, with $c$ depending only on $v$ and $z$ only on $u$, and $f$ is linear in $c$. For directions $\{\eta_\ell = (\delta u_\ell, \delta v_\ell)\}_{\ell = 1,2,3}$ with $|\eta_\ell|_2 \le 1$, put $\delta c_\ell := X^{\top}\delta v_\ell$ and $\delta z_\ell := X^{\top}\delta U_\ell \widetilde{x}_{n+1}$, so that by \eqref{eq:dir_bound}
\begin{equation*}
    |\delta c_\ell|_\infty \le |\delta c_\ell|_2 \le |X|_F , \qquad |\delta z_\ell|_2 \le |X|_F^2 , \qquad |c|_\infty \leq (\max_i|x_i|_2)|v|_2 \le |X|_F|v|_2.
\end{equation*}
By the definition of the higher-order directional derivative, we can evaluate the third-order tensor derivative of $f_{\theta}(X)$ as the mixed partial derivative with respect to auxiliary parameters $\{t_{\ell}\}_{\ell = 1,2,3}$. Specifically,
$$\nabla_\theta^3 f_\theta(X)[\eta_1, \eta_2, \eta_3] = \left. \frac{\partial^3}{\partial t_1 \partial t_2 \partial t_3} \right\vert{}_{t_1=t_2=t_3=0} \Big[\Big(c + \sum_{\ell=1}^3 t_\ell \delta c_\ell\Big)^{\top}\sigma_s\Big(z + \sum_{\ell=1}^3 t_\ell \delta z_\ell\Big)\Big].$$
Expanding the left-hand side gives the exact identity
\begin{equation*}
\nabla_\theta^3 f_\theta(X)[\eta_1,\eta_2,\eta_3]
= \nabla_z^3\big(c^{\top}\sigma_s(z)\big)[\delta z_1,\delta z_2,\delta z_3]
+ \sum_{\ell=1}^{3} \nabla_z^2\big(\delta c_\ell^{\top}\sigma_s(z)\big)[\delta z_{j_\ell},\delta z_{k_\ell}], \quad \{j_\ell, k_\ell\} = \{1,2,3\}\setminus\{\ell\}.
\end{equation*}
By \eqref{eq:third_softmax}, the first term is at most $7|X|_F|v|_2 \cdot |X|_F^6 = 7|X|_F^7|v|_2$, and by (ii) each of the three remaining terms is at most $2|X|_F \cdot |X|_F^4 = 2|X|_F^5$. Taking the supremum over $|\eta_\ell|_2 \le 1$ gives the envelope.

For the Lipschitz statement, let $\theta,\theta' \in \mathcal{B}_R$ and let $\theta_r$ be the segment as in (v)--(vi), so $|v_r|_2 \le R$. For unit vectors $\eta_1,\eta_2$,
\begin{equation*}
    \eta_1^{\top}\big(\nabla_\theta^2 f_\theta(X) - \nabla_\theta^2 f_{\theta'}(X)\big)\eta_2
    = \int_0^1 \nabla_\theta^3 f_{\theta_r}(X)\big[\eta_1,\eta_2,\theta-\theta'\big]\,\mathrm{d}r ,
\end{equation*}
whose absolute value is at most $\big(6|X|_F^5 + 7R|X|_F^7\big)|\theta-\theta'|_2$ by the envelope just established. Here the factor $R$ comes from $|v_r|_2 \leq R$. Taking the supremum over $\eta_1,\eta_2$ completes the proof.
\end{proof}

\section{Proofs for Local Population Geometry and Moment Convergence}

\subsection{Proof of local smoothness in Proposition~\ref{prop:strong_convex}} \label{appendix:proof_smooth}
Throughout the proof we suppress $\lambda_1, \lambda_2$ in $G$. Let $\psi_\tau(r) := \tau - \mathbf{1}\{r < 0\}$ be the subgradient of $\rho_\tau$, and note $|\psi_\tau(r)| \leq 1$. Write the residual $e_\theta := Y - f_\theta(X)$ and define the penalty matrix $\Lambda := \operatorname{diag}\left(\lambda_1 I_{(d+1)d},\, \lambda_2 I_{d+1}\right) \in \mathbb{R}^{\widetilde{d}\times\widetilde{d}}$. The gradient of $G$ is
\begin{equation} \label{eq:gradient_G}
    \nabla G(\theta) = -\mathbb{E} \Big[\psi_{\tau}\big(e_{\theta}\big)\, \nabla_\theta f_{\theta}(X)\Big] + 2 \Lambda \theta,
\end{equation}
the interchange of differentiation and expectation being justified in Appendix~\ref{appendix:proof_convex}. For any $\theta, \theta' \in \mathcal{B}_R$, write
\begin{equation} \label{eq:gradient_G_diff}
    \begin{split}
        \nabla G(\theta) - \nabla G(\theta') =\;& -\mathbb{E} \Big[ \psi_\tau(e_{\theta}) \bigl(\nabla_\theta f_{\theta}(X) - \nabla_\theta f_{\theta'}(X)\bigr) \Big] \\
        &- \mathbb{E} \Big[ \bigl( \psi_\tau(e_{\theta}) - \psi_\tau(e_{\theta'})\bigr) \nabla_\theta f_{\theta'}(X) \Big]\\
        &+ 2\Lambda(\theta - \theta').
    \end{split}
\end{equation}
The last term is directly bounded by $2\max(\lambda_1,\lambda_2)\,|\theta - \theta'|_2$.

We bound the first term in~\eqref{eq:gradient_G_diff}. By Lemma~\ref{lemma:softmax_derivatives}\,(vi), for $\theta, \theta' \in \mathcal{B}_R$,
\begin{equation}
    \big|\nabla_\theta f_\theta(X) - \nabla_\theta f_{\theta'}(X)\big|_2 \leq \big(|X|_F^3 + 2R|X|_F^5\big) \big|\theta - \theta'\big|_2 .
\end{equation}
Using $|\psi_\tau| \leq 1$ and Jensen's inequality,
\begin{equation}
    \Bigg| \mathbb{E} \Big[ \psi_\tau(e_{\theta}) \bigl(\nabla_\theta f_{\theta}(X) - \nabla_\theta f_{\theta'}(X)\bigr) \Big] \Bigg|_2 \leq \Big(\mathbb{E}\big[ |X|_F^3 \big] + 2R\, \mathbb{E}\big[ |X|_F^5 \big]\Big) \cdot \big| \theta - \theta' \big|_2.
\end{equation}
We now bound the second term in~\eqref{eq:gradient_G_diff}. By the tower property and the assumption $p_{Y|X} \leq C$,
\begin{equation}
    \Big|\mathbb{E}\left[\psi_\tau(e_\theta) - \psi_\tau(e_{\theta'}) \mid X\right]\Big| \leq C\,\bigl|f_\theta(X) - f_{\theta'}(X)\bigr|.
\end{equation}
Since $\mathcal{B}_R$ is convex, the mean value theorem together with the gradient envelope of Lemma~\ref{lemma:softmax_derivatives}\,(iii) gives, on $\mathcal{B}_R$,
\begin{equation}
    |f_\theta(X) - f_{\theta'}(X)| \leq \big(|X|_F + R|X|_F^3\big)\,|\theta-\theta'|_2 ,
\end{equation}
and combining with the same envelope $|\nabla_\theta f_{\theta'}(X)|_2 \leq |X|_F + R|X|_F^3$,
\begin{equation}
    \Big| \mathbb{E} \Big[ \bigl( \psi_\tau(e_{\theta}) - \psi_\tau(e_{\theta'})\bigr) \nabla_\theta f_{\theta'}(X) \Big] \Big|_2 \leq C \; \mathbb{E}\Big[ \big(|X|_F + R|X|_F^3\big)^2 \Big] \cdot \big|\theta - \theta'\big|_2.
\end{equation}
All moments above are finite under $\mathbb{E}[|X|_F^6] < \infty$ (by Lyapunov's inequality for the lower-order terms). Combining all three terms completes the proof.

\subsection{Proof of strong convexity (Proposition~\ref{prop:strong_convex})} \label{appendix:proof_convex}
We proceed in two steps: (1) compute the Hessian of $G(\theta;\lambda_1,\lambda_2)$; (2) show that the ridge penalty dominates the curvature of the attention map on $\mathcal{B}_R$.

\paragraph{Step 1: Hessian.} We first justify the first-order interchange used in \eqref{eq:gradient_G}. Fix $\theta\in\mathcal{B}_R$ and a direction $h$. For all sufficiently small $t$, the segment joining $\theta$ and $\theta+th$ lies in $\mathcal{B}_{R+1}$. Since $\rho_\tau$ is $1$-Lipschitz, the mean value theorem and Lemma~\ref{lemma:softmax_derivatives}\,(iii) give
\begin{equation}
    \left|\frac{\rho_\tau\big(Y-f_{\theta+th}(X)\big)-\rho_\tau\big(Y-f_\theta(X)\big)}{t}\right|
    \leq \big(|X|_F+(R+1)|X|_F^3\big)|h|_2 .
\end{equation}
The right-hand side is integrable under $\mathbb{E}[|X|_F^6]<\infty$. The conditional law admits a density, so the event $Y=f_\theta(X)$ has probability zero. The quotient therefore converges almost surely to $-\psi_\tau(e_\theta)\langle\nabla_\theta f_\theta(X),h\rangle$, and dominated convergence yields \eqref{eq:gradient_G} in every direction $h$.

By the tower property,
\begin{equation}
    \mathbb{E}\left[\psi_\tau\left(Y - f_\theta(X)\right) \nabla_\theta f_\theta(X)\right] = \mathbb{E}\left[\nabla_\theta f_\theta(X)\left(\tau - F_{Y \mid X}\left(f_\theta(X) \mid X\right)\right)\right],
\end{equation}
where $F_{Y \mid X}$ is the conditional CDF of $Y$ given $X$. By the assumed continuity of the chosen version of $p_{Y\mid X}$, $F_{Y\mid X}$ is differentiable in its first argument with derivative $p_{Y \mid X} \leq C$. Differentiating under the expectation is justified by dominated convergence: by Lemma~\ref{lemma:softmax_derivatives}, on $\mathcal{B}_R$ the integrand and its derivative are bounded in absolute value by $\big(|X|_F + R|X|_F^3\big)\big(1 + C\big(|X|_F + R|X|_F^3\big)\big) + |X|_F^3 + 2R|X|_F^5$, which is integrable under $\mathbb{E}\left[|X|_F^6\right] < \infty$. Differentiating \eqref{eq:gradient_G} therefore gives
\begin{equation} \label{eq:hessian_G_supp}
    \begin{split}
        \nabla^2 G(\theta;\lambda_1,\lambda_2) =\; &\mathbb{E}\left[p_{Y \mid X}\left(f_\theta(X) \mid X\right) \nabla_\theta f_\theta(X) \nabla_\theta f_\theta(X)^{\top}\right] \\
        & - \mathbb{E}\left[\psi_\tau\left(Y - f_\theta(X)\right) \nabla_\theta^2 f_\theta(X)\right] + 2\Lambda.
    \end{split}
\end{equation}
Because $\nabla_\theta^2 f_\theta(X)$ depends on $\theta$ through the softmax weights, the middle term has no definite sign; Step~2 controls it through the ridge penalty.

\paragraph{Step 2: Penalty dominance on $\mathcal{B}_R$.}
The first term in \eqref{eq:hessian_G_supp} is positive semi-definite since $p_{Y \mid X} \geq 0$. For the middle term, $|\psi_\tau| \leq 1$ and Jensen's inequality give, for every $\theta \in \mathcal{B}_R$,
\begin{equation}
    \Big|\mathbb{E}\left[\psi_\tau\left(Y - f_\theta(X)\right) \nabla_\theta^2 f_\theta(X)\right]\Big|_2 \;\leq\; \mathbb{E}\Big[\big|\nabla_\theta^2 f_\theta(X)\big|_2\Big] \;\leq\; \mathbb{E}\left[|X|_F^3\right] + 2R\,\mathbb{E}\left[|X|_F^5\right],
\end{equation}
where the last inequality is the Hessian envelope of Lemma~\ref{lemma:softmax_derivatives}\,(iv) with $|v|_2 \leq |\theta|_2 \leq R$. Since $2\Lambda \succeq 2\min(\lambda_1, \lambda_2)\, I_{\widetilde{d}}$, it follows that for all $\theta \in \mathcal{B}_R$,
\begin{equation}
    \nabla^2 G(\theta;\lambda_1,\lambda_2) \;\succeq\; \Big(2\min(\lambda_1, \lambda_2) - \mathbb{E}\left[|X|_F^3\right] - 2R\,\mathbb{E}\left[|X|_F^5\right]\Big)\, I_{\widetilde{d}} \;=:\; \mu\, I_{\widetilde{d}},
\end{equation}
and $\mu > 0$ under the assumed condition. Because $\mathcal{B}_R$ is convex, $\nabla^2 G \succeq \mu I_{\widetilde{d}}$ on $\mathcal{B}_R$ implies that $G(\theta;\lambda_1,\lambda_2)$ is $\mu$-strongly convex there; in particular, for all $\theta, \theta' \in \mathcal{B}_R$,
\begin{equation} \label{eq:strong_convexity_ineq}
    \big\langle \theta - \theta',\; \nabla G(\theta) - \nabla G(\theta') \big\rangle \;\geq\; \mu\, \big|\theta - \theta'\big|_2^2 .
\end{equation}
The moments above are finite under $\mathbb{E}[|X|_F^6] < \infty$ by Lyapunov's inequality.

\subsection{Proof of interiority (Proposition~\ref{prop:interior})} \label{appendix:proof_interior}
By Proposition~\ref{prop:strong_convex}, $G$ is $\mu$-strongly convex on the convex set $\mathcal{B}_R$, so its minimizer $\theta^*$ over $\mathcal{B}_R$ is unique. We show first that no boundary point of $\mathcal{B}_R$ can minimize $G$, and then bound $|\theta^*|_2$.

\paragraph{Step 1: the gradient points strictly outward on the boundary.}
Let $|\theta|_2 = R$. By \eqref{eq:gradient_G}, $|\psi_\tau| \leq 1$, Cauchy--Schwarz and the gradient envelope of Lemma~\ref{lemma:softmax_derivatives}\,(iii) with $|v|_2 \leq |\theta|_2 = R$,
\begin{equation}
    \Big|\mathbb{E}\big[\psi_\tau(e_\theta)\,\big\langle \nabla_\theta f_\theta(X),\, \theta\big\rangle\big]\Big|
    \;\leq\; R\,\mathbb{E}\Big[\big|\nabla_\theta f_\theta(X)\big|_2\Big]
    \;\leq\; R\Big(\mathbb{E}\big[|X|_F\big] + R\,\mathbb{E}\big[|X|_F^3\big]\Big) ,
\end{equation}
while $2\theta^{\top}\Lambda\theta \geq 2\min(\lambda_1,\lambda_2)\,R^2$. Hence
\begin{equation} \label{eq:radial_derivative}
    \big\langle \nabla G(\theta),\, \theta \big\rangle
    \;\geq\; 2\min(\lambda_1,\lambda_2)\,R^2 - R\,\mathbb{E}\big[|X|_F\big] - R^2\,\mathbb{E}\big[|X|_F^3\big] ,
\end{equation}
which is strictly positive as soon as
\begin{equation} \label{eq:radial_condition}
    2\min(\lambda_1,\lambda_2) \;>\; \mathbb{E}\big[|X|_F^3\big] + \frac{\mathbb{E}\big[|X|_F\big]}{R} .
\end{equation}
The condition of Proposition~\ref{prop:strong_convex} gives $2\min(\lambda_1,\lambda_2) > \mathbb{E}[|X|_F^3] + 2R\,\mathbb{E}[|X|_F^5]$, and the assumed lower bound on the radius, $R^2 > \mathbb{E}[|X|_F]/\big(2\,\mathbb{E}[|X|_F^5]\big)$, is exactly $2R\,\mathbb{E}[|X|_F^5] > \mathbb{E}[|X|_F]/R$; so \eqref{eq:radial_condition} holds.

Now suppose $\theta$ with $|\theta|_2 = R$ were a minimizer of $G$ over $\mathcal{B}_R$. The inward radial path $\theta_s := (1-s)\theta$, $s \in [0,1]$, stays in $\mathcal{B}_R$, and $G$ is differentiable, so
\begin{equation}
    \frac{\mathrm{d}}{\mathrm{d}s} G(\theta_s)\Big|_{s = 0^+} = -\big\langle \nabla G(\theta),\, \theta \big\rangle \;<\; 0 ,
\end{equation}
i.e.\ $G(\theta_s) < G(\theta)$ for all small $s > 0$, contradicting minimality. Hence $\theta^*$ satisfies $|\theta^*|_2 < R$ and, being an unconstrained local minimizer there, $\nabla G(\theta^*) = 0$.

\paragraph{Step 2: bounding $|\theta^*|_2$.}
From $\nabla G(\theta^*) = 0$ and \eqref{eq:gradient_G}, $2\Lambda\theta^* = \mathbb{E}\big[\psi_\tau(e_{\theta^*})\,\nabla_\theta f_{\theta^*}(X)\big]$. Taking norms, using $|2\Lambda\theta^*|_2 \geq 2\min(\lambda_1,\lambda_2)|\theta^*|_2$ on the left and $|\psi_\tau| \leq 1$ with Lemma~\ref{lemma:softmax_derivatives}\,(iii) on the right,
\begin{equation}
    2\min(\lambda_1,\lambda_2)\,\big|\theta^*\big|_2
    \;\leq\; \mathbb{E}\big[|X|_F\big] + \big|\theta^*\big|_2\,\mathbb{E}\big[|X|_F^3\big] .
\end{equation}
Since $2\min(\lambda_1,\lambda_2) - \mathbb{E}[|X|_F^3] > 2R\,\mathbb{E}[|X|_F^5] > 0$, rearranging gives the first two inequalities in the bound stated in Proposition~\ref{prop:interior}, and the third is the assumed lower bound on $R$. All moments are finite under $\mathbb{E}[|X|_F^6] < \infty$ by Lyapunov's inequality. \qed

\subsection{Proof of consistency (Theorem~\ref{thm:consistency})} \label{appendix:consistency}
Since $\Pi_{\mathcal{B}_R}$ maps $\mathbb{R}^{\widetilde{d}}$ into $\mathcal{B}_R$, the projection in \eqref{eq:penalized_SGD_proj} keeps $|\theta_t|_2 \leq R$ almost surely for all $t \geq 0$; in particular $\|\theta_t\|_p \leq R < \infty$, so all $L^p$-moments below are well defined. All iterates $\theta_t$ and the minimizer $\theta^*$ lie in $\mathcal{B}_R$, on which Proposition~\ref{prop:strong_convex} applies. We suppress $\lambda_1, \lambda_2$ in $G(\cdot)$ and $g(\cdot)$, and let $\mathcal{F}_t := \sigma(\xi_1, \ldots, \xi_t)$, so that $\theta_{t-1}$ is $\mathcal{F}_{t-1}$-measurable and $\xi_t$ is independent of $\mathcal{F}_{t-1}$.

Write $\widetilde{\theta}_t := \theta_{t-1} - \gamma_t \nabla g(\theta_{t-1}; \xi_t)$ for the unprojected iterate, so that $\theta_t = \Pi_{\mathcal{B}_R}(\widetilde{\theta}_t)$. Since $\theta^* \in \mathcal{B}_R$ and projection onto a closed convex set is non-expansive (Lemma~\ref{lemma:non-expansive}),
\begin{equation}
    \big|\theta_t - \theta^*\big|_2
    = \big|\Pi_{\mathcal{B}_R}(\widetilde{\theta}_t) - \Pi_{\mathcal{B}_R}(\theta^*)\big|_2
    \leq \big|\widetilde{\theta}_t - \theta^*\big|_2 ,
\end{equation}
so the projection never enlarges the error and does not affect the rate; it suffices to bound $\|\widetilde{\theta}_t - \theta^*\|_p$. Decompose
\begin{equation}
    \widetilde{\theta}_t - \theta^* = \underbrace{\theta_{t-1} - \theta^* - \gamma_t \nabla G(\theta_{t-1})}_{\mathcal{F}_{t-1}\text{-measurable}} - \gamma_t \underbrace{\big(\nabla g(\theta_{t-1}; \xi_t) - \nabla G(\theta_{t-1})\big)}_{\text{martingale difference}} .
\end{equation}
Applying Rio's inequality \citep{Rio2009}, in the form of Lemma B.1 of \cite{GoldreichEtAl2025},
\begin{equation}
    \begin{split}
        \Big\|\theta_t - \theta^*\Big\|_p^2 \;\leq\; \Big\|\widetilde{\theta}_t - \theta^*\Big\|_p^2 &\leq \underbrace{\Big\|\theta_{t-1} - \theta^* - \gamma_t \nabla G\left(\theta_{t-1}\right)\Big\|_p^2}_{=:\, \mathbb{I}_1} \\
        &\quad + \underbrace{(p-1) \gamma_t^2 \Big\| \nabla g(\theta_{t-1}; \xi_t) - \nabla G(\theta_{t-1}) \Big\|_p^2}_{=:\, \mathbb{I}_2}.
    \end{split}
\end{equation}
We bound $\mathbb{I}_1$ and $\mathbb{I}_2$ separately.

\paragraph{Bounding $\mathbb{I}_1$.} Since $\theta^*$ is an interior minimizer of $G$ over $\mathcal{B}_R$, we have $\nabla G(\theta^*) = 0$. We bound $\mathbb{I}_1$ pointwise in the underlying randomness, then take $L^{p/2}$ norms of the resulting nonnegative deterministic inequality. Expanding,
\begin{equation}
    \begin{split}
        &\Big|\theta_{t-1} - \theta^* - \gamma_t \left(\nabla G(\theta_{t-1}) - \nabla G(\theta^*)\right)\Big|_2^2 \\
        =\;& \big|\theta_{t-1} - \theta^*\big|_2^2 - 2 \gamma_t \big\langle \theta_{t-1} - \theta^*, \nabla G(\theta_{t-1}) - \nabla G(\theta^*)\big\rangle + \gamma_t^2 \big|\nabla G(\theta_{t-1}) - \nabla G(\theta^*)\big|_2^2.
    \end{split}
\end{equation}
By \eqref{eq:strong_convexity_ineq}, and since both $\theta_{t-1}$ and $\theta^*$ lie in $\mathcal{B}_R$, the inner product is at least $\mu\,|\theta_{t-1} - \theta^*|_2^2$; by Proposition~\ref{prop:strong_convex}, $\left|\nabla G(\theta_{t-1}) - \nabla G(\theta^*)\right|_2 \leq L_R\,\left|\theta_{t-1} - \theta^*\right|_2$. Thus
\begin{equation} \label{eq:I_one}
        \Big|\theta_{t-1} - \theta^* - \gamma_t \left(\nabla G(\theta_{t-1}) - \nabla G(\theta^*)\right)\Big|_2^2
        \leq \left(1 - 2 \gamma_t \mu + \gamma_t^2 L_R^2\right)\big|\theta_{t-1} - \theta^*\big|_2^2 .
\end{equation}
The factor $1 - 2 \gamma_t \mu + \gamma_t^2 L_R^2$ is an upward parabola in $\gamma_t$ with global minimum $1 - \mu^2 / L_R^2 \geq 0$, since the strong convexity modulus never exceeds the smoothness constant. Both sides of \eqref{eq:I_one} are therefore nonnegative, and taking $L^{p/2}$ norms gives
\begin{equation}
    \mathbb{I}_1 \leq \left(1 - 2\gamma_t \mu + \gamma_t^2 L_R^2\right)\Big\|\theta_{t-1} - \theta^*\Big\|_p^2 .
\end{equation}

\paragraph{Bounding $\mathbb{I}_2$.} Let $e_{\theta_{t-1}} := Y_t - f_{\theta_{t-1}}(X_t)$. Since the penalty terms are deterministic and cancel,
\begin{equation}
    \nabla g(\theta_{t-1}; \xi_t) - \nabla G(\theta_{t-1}) = -\psi_\tau(e_{\theta_{t-1}})\,\nabla_\theta f_{\theta_{t-1}}(X_t) + \mathbb{E}\big[\psi_\tau(e_{\theta_{t-1}})\,\nabla_\theta f_{\theta_{t-1}}(X_t) \,\big|\, \mathcal{F}_{t-1}\big].
\end{equation}
By the inequality $\|W - \mathbb{E}[W \mid \mathcal{F}_{t-1}]\|_p \leq 2\|W\|_p$ and $|\psi_\tau| \leq 1$,
\begin{equation}
    \Big\|\nabla g(\theta_{t-1}; \xi_t) - \nabla G(\theta_{t-1})\Big\|_p \leq 2\Big\|\psi_\tau(e_{\theta_{t-1}})\,\nabla_\theta f_{\theta_{t-1}}(X_t)\Big\|_p \leq 2\Big\|\nabla_\theta f_{\theta_{t-1}}(X_t)\Big\|_p.
\end{equation}
By Lemma~\ref{lemma:softmax_derivatives}\,(iii), $|\nabla_\theta f_\theta(X)|_2 \leq |X|_F + |X|_F^3\,|\theta|_2 \leq \big(|X|_F + |X|_F^3\big)\big(1 + |\theta|_2\big)$. Since $\xi_t = (X_t, Y_t)$ is independent of $\mathcal{F}_{t-1}$ and $\theta_{t-1}$ is $\mathcal{F}_{t-1}$-measurable,
\begin{equation}
    \Big\|\nabla_\theta f_{\theta_{t-1}}(X_t)\Big\|_p^p \leq \mathbb{E}\Big[\big(|X_t|_F + |X_t|_F^3\big)^p\big(1 + |\theta_{t-1}|_2\big)^p\Big] = \mathbb{E}\Big[\big(|X|_F + |X|_F^3\big)^p\Big] \cdot \mathbb{E}\Big[\big(1 + |\theta_{t-1}|_2\big)^p\Big].
\end{equation}
By the definition of $\kappa_p$ and the triangle inequality in $L^p$, we obtain $\|\nabla_\theta f_{\theta_{t-1}}(X_t)\|_p \le \kappa_p\,\big(1 + \|\theta_{t-1}\|_p\big)$. Using $1 + \|\theta_{t-1}\|_p \leq \|\theta_{t-1} - \theta^*\|_p + 1 + |\theta^*|_2$ and $(a + b)^2 \leq 2a^2 + 2b^2$,
\begin{equation}
    \mathbb{I}_2 \leq 8(p-1)\gamma_t^2\kappa_p^2\Big(\Big\|\theta_{t-1} - \theta^*\Big\|_p^2 + \big(1 + |\theta^*|_2\big)^2\Big).
\end{equation}

\paragraph{One-step recursion.} Adding the two bounds,
\begin{equation} \label{eq:one_step_recursion}
    \Big\|\theta_t - \theta^*\Big\|_p^2 \leq c_t\,\Big\|\theta_{t-1} - \theta^*\Big\|_p^2 + 8(p-1)\gamma_t^2\kappa_p^2\,\big(1 + |\theta^*|_2\big)^2,
    \qquad
    c_t := 1 - \gamma_t\big(2\mu - \gamma_t L_R^2 - 8(p-1)\gamma_t \kappa_p^2\big).
\end{equation}
For any $\alpha_R \leq 2\mu - \gamma_t\big(L_R^2 + 8(p-1)\kappa_p^2\big)$ we have $c_t \le 1 - \alpha_R\gamma_t$, and contraction requires $0 \le 1 - \alpha_R \gamma_t < 1$ for all $t$. Since $0<\gamma_t\le\overline\gamma$ and
\begin{equation}
    \overline\gamma < \frac{2\mu}{L_R^2+8(p-1)\kappa_p^2},
\end{equation}
the assumed choice
\begin{equation}
    0 < \alpha_R \leq \min\left\{\frac{1}{\overline\gamma},\;
    2\mu - \overline\gamma\big(L_R^2 + 8(p-1)\kappa_p^2\big)\right\}
\end{equation}
is strictly positive and works uniformly for every $t$. Thus \eqref{eq:one_step_recursion} becomes the nonnegative contraction
\begin{equation} \label{eq:one_step_recursion_clean}
    \Big\|\theta_t - \theta^*\Big\|_p^2
    \leq (1 - \alpha_R\gamma_t)\,\Big\|\theta_{t-1} - \theta^*\Big\|_p^2 + b_p\,\gamma_t^2 ,
    \qquad b_p := 8(p-1)\kappa_p^2\,\big(1 + |\theta^*|_2\big)^2 .
\end{equation}
Iterating \eqref{eq:one_step_recursion_clean} from $t = 1$ to $T$,
\begin{equation} \label{eq:recursion_clean}
    \Big\|\theta_T - \theta^*\Big\|_p^2 \leq \prod_{t=1}^T(1 - \alpha_R\gamma_t)\,\Big\|\theta_0 - \theta^*\Big\|_p^2 + b_p \sum_{t=1}^T \gamma_t^2 \prod_{k=t+1}^{T}(1 - \alpha_R \gamma_k),
\end{equation}
with the convention that the empty product ($t = T$) equals $1$. Applying $1 - x \le e^{-x}$ with $x = \alpha_R \gamma_t$ yields \eqref{eq:Lp_bound}.

\paragraph{Polynomial learning-rate schedule.}
It remains to verify the final claim in \eqref{eq:polynomial_rate}.  Let
\(\gamma_t=\gamma_0t^{-a}\) with \(a\in(0,1)\).  The initialization term
in \eqref{eq:Lp_bound} is \(O\{\exp(-cT^{1-a})\}\).  Moreover,
\(0\leq\alpha_R\gamma_j\leq1\) and \(e^{-x}\leq1-x/2\) on \([0,1]\), so
\[
 \exp\!\left(-\alpha_R\sum_{j=t+1}^{T}\gamma_j\right)
 \leq \prod_{j=t+1}^{T}\left(1-\frac{\alpha_R}{2}\gamma_j\right).
\]
Hence, by Lemma~\ref{lemma:stepsums}(i), with
\(\nu=\alpha_R/2\) and \(s=1\), (so that \(\nu\gamma_j\le1/2\))
\[
 \sum_{t=1}^{T}\gamma_t^2
 \exp\!\left(-\alpha_R\sum_{j=t+1}^{T}\gamma_j\right)
 \leq C\gamma_T .
\]
Substitution in \eqref{eq:Lp_bound} proves
\(\|\theta_T-\theta^*\|_p^2=O(\gamma_T)=O(T^{-a})\). \qed

\section{Proofs for Asymptotic Normality}
\subsection{Proof of local smoothness of the Hessian (Lemma~\ref{lemma:hessian_smoothness})} \label{appendix:proof_smooth_hessian}

Set $R' := 2R$; every $\theta$ with $|\theta-\theta^*|_2\le {R}$ then satisfies $|\theta|_2\le|\theta^*|_2 + R\le R'$, and the segment joining $\theta$ to $\theta^*$ lies in $\mathcal{B}_{R'}$. The Hessian formula \eqref{eq:hessian_G_supp} holds on $\mathcal{B}_{R'}$ by the argument of Appendix~\ref{appendix:proof_convex} with $R$ replaced by $R'$. We suppress $\lambda_1,\lambda_2$ in $G$ and abbreviate $f_\theta := f_\theta(X)$ and $p_\theta(X) := p_{Y\mid X}\big(f_\theta(X)\mid X\big)$.

\paragraph{Preliminaries.} By \eqref{eq:hessian_G},
\begin{equation} \label{eq:hessian_recall}
    \nabla^2 G(\theta) = \underbrace{\mathbb{E}\big[p_\theta(X)\,\nabla_\theta f_\theta\,\nabla_\theta f_\theta^{\top}\big]}_{=:\,H_{\mathrm{dens}}(\theta)}
    \;-\; \underbrace{\mathbb{E}\big[\psi_\tau(Y-f_\theta)\,\nabla_\theta^2 f_\theta\big]}_{=:\,H_{\mathrm{curv}}(\theta)} \;+\; 2\Lambda ,
\end{equation}
so the penalty cancels in the difference and
\begin{equation} \label{eq:hessian_triangle}
    \big|\nabla^2 G(\theta) - \nabla^2 G(\theta^*)\big|_2 \le \big|H_{\mathrm{dens}}(\theta)-H_{\mathrm{dens}}(\theta^*)\big|_2 + \big|H_{\mathrm{curv}}(\theta)-H_{\mathrm{curv}}(\theta^*)\big|_2 .
\end{equation}
Throughout we use Lemma~\ref{lemma:softmax_derivatives}, parts (iii)--(vii), on $\mathcal{B}_{R'}$:
\begin{equation} \label{eq:reused}
    \begin{gathered}
        |\nabla_\theta f_\theta|_2 \le |X|_F + R'|X|_F^3 , \qquad
        |\nabla_\theta^2 f_\theta|_2 \le |X|_F^3 + 2R'|X|_F^5 , \\
        |f_\theta - f_{\theta^*}| \le \big(|X|_F + R'|X|_F^3\big)|\theta-\theta^*|_2 , \qquad
        |\nabla_\theta f_\theta - \nabla_\theta f_{\theta^*}|_2 \le \big(|X|_F^3 + 2R'|X|_F^5\big)|\theta-\theta^*|_2 , \\
        |\nabla_\theta^2 f_\theta - \nabla_\theta^2 f_{\theta^*}|_2 \le \big(6|X|_F^5 + 7R'|X|_F^7\big)|\theta-\theta^*|_2 .
    \end{gathered}
\end{equation}
The last of these requires the third-derivative envelope of Lemma~\ref{lemma:softmax_derivatives}(vii), because $\nabla_\theta^2 f_\theta$ depends on $\theta$ through the softmax weights.

\paragraph{Bounding $|H_{\mathrm{curv}}(\theta)-H_{\mathrm{curv}}(\theta^*)|_2$.} Split
\begin{equation}
    H_{\mathrm{curv}}(\theta)-H_{\mathrm{curv}}(\theta^*) = \mathbb{E}\big[\psi_\tau(Y-f_\theta)\big(\nabla_\theta^2 f_\theta - \nabla_\theta^2 f_{\theta^*}\big)\big]
    + \mathbb{E}\big[\big(\psi_\tau(Y-f_\theta)-\psi_\tau(Y-f_{\theta^*})\big)\nabla_\theta^2 f_{\theta^*}\big] .
\end{equation}
For the first term, $|\psi_\tau|\le1$, Jensen's inequality and the last bound in \eqref{eq:reused} give
\begin{equation} \label{eq:B1_bound}
    \Big|\mathbb{E}\big[\psi_\tau(Y-f_\theta)\big(\nabla_\theta^2 f_\theta - \nabla_\theta^2 f_{\theta^*}\big)\big]\Big|_2
    \le \Big(6\,\mathbb{E}\big[|X|_F^5\big] + 7R'\,\mathbb{E}\big[|X|_F^7\big]\Big)\,|\theta-\theta^*|_2 .
\end{equation}
For the second term, conditioning on $X$ and using $\mathbb{E}[\psi_\tau(Y-f_\theta)\mid X] = \tau - F_{Y\mid X}(f_\theta\mid X)$ together with the $C$-Lipschitz continuity of $F_{Y\mid X}$ (its derivative is $p_{Y\mid X}\le C$),
\begin{equation} \label{eq:B2_bound}
    \Big|\mathbb{E}\big[\big(\psi_\tau(Y-f_\theta)-\psi_\tau(Y-f_{\theta^*})\big)\nabla_\theta^2 f_{\theta^*}\big]\Big|_2
    \le C\,\mathbb{E}\Big[\big(|X|_F+R'|X|_F^3\big)\big(|X|_F^3+2R'|X|_F^5\big)\Big]\,|\theta-\theta^*|_2 .
\end{equation}

\paragraph{Bounding $|H_{\mathrm{dens}}(\theta)-H_{\mathrm{dens}}(\theta^*)|_2$.} Split
\begin{equation} \label{eq:A_split}
    H_{\mathrm{dens}}(\theta)-H_{\mathrm{dens}}(\theta^*) = \underbrace{\mathbb{E}\big[\big(p_\theta(X)-p_{\theta^*}(X)\big)\nabla_\theta f_\theta\,\nabla_\theta f_\theta^{\top}\big]}_{=:\,A_1}
    + \underbrace{\mathbb{E}\big[p_{\theta^*}(X)\big(\nabla_\theta f_\theta\,\nabla_\theta f_\theta^{\top} - \nabla_\theta f_{\theta^*}\,\nabla_\theta f_{\theta^*}^{\top}\big)\big]}_{=:\,A_2} .
\end{equation}
By Assumption~\ref{asmp:density_lipschitz} and \eqref{eq:reused}, $|p_\theta(X)-p_{\theta^*}(X)| \le \widetilde{C}\big(|X|_F+R'|X|_F^3\big)|\theta-\theta^*|_2$, while $\big|\nabla_\theta f_\theta \nabla_\theta f_\theta^{\top}\big|_2 = |\nabla_\theta f_\theta|_2^2 \le \big(|X|_F+R'|X|_F^3\big)^2$, whence
\begin{equation} \label{eq:A1_bound}
    |A_1|_2 \le \widetilde{C}\,\mathbb{E}\Big[\big(|X|_F+R'|X|_F^3\big)^3\Big]\,|\theta-\theta^*|_2 .
\end{equation}
For $A_2$, the identity $ab^{\top}-cd^{\top} = a(b-d)^{\top}+(a-c)d^{\top}$ together with \eqref{eq:reused} gives
\begin{equation}
    \begin{split}
        \big|\nabla_\theta f_\theta\,\nabla_\theta f_\theta^{\top} - \nabla_\theta f_{\theta^*}\,\nabla_\theta f_{\theta^*}^{\top}\big|_2 &\le \big(|\nabla_\theta f_\theta|_2+|\nabla_\theta f_{\theta^*}|_2\big)\,\big|\nabla_\theta f_\theta-\nabla_\theta f_{\theta^*}\big|_2 \\
        &\le 2\big(|X|_F+R'|X|_F^3\big)\big(|X|_F^3+2R'|X|_F^5\big)|\theta-\theta^*|_2 ,
    \end{split}
\end{equation}
and with $p_{\theta^*}(X)\le C$,
\begin{equation} \label{eq:A2_bound}
    |A_2|_2 \le 2C\,\mathbb{E}\Big[\big(|X|_F+R'|X|_F^3\big)\big(|X|_F^3+2R'|X|_F^5\big)\Big]\,|\theta-\theta^*|_2 .
\end{equation}

\paragraph{Combining.} Substituting \eqref{eq:B1_bound}, \eqref{eq:B2_bound}, \eqref{eq:A1_bound} and \eqref{eq:A2_bound} into \eqref{eq:hessian_triangle}, and collecting the two terms carrying $C$ into $3C\,\mathbb{E}\big[(|X|_F+R'|X|_F^3)(|X|_F^3+2R'|X|_F^5)\big]$, yields $L_R^{(\mathrm H)}$ as stated with $R'=2R$. All moments are finite under $X\in\mathcal{L}^9$: the highest-order term is $\mathbb{E}\big[(|X|_F+R'|X|_F^3)^3\big]\lesssim\mathbb{E}\big[|X|_F^9\big]$, and the remaining moments $\mathbb{E}[|X|_F^5]$, $\mathbb{E}[|X|_F^7]$, $\mathbb{E}[|X|_F^8]$ follow by Lyapunov's inequality.

\subsection{Proof of stochastic Hölder continuity (Lemma~\ref{lemma:holder_continuity})} \label{appendix:proof_holder_continuity}
Write $\xi := (X,Y)$ for a single observation and recall from \eqref{eq:sgd_oracle} that $\nabla g(\theta;\xi) = -\psi_\tau(e_\theta)\,\nabla_\theta f_\theta(X) + 2\Lambda\theta$ with $e_\theta := Y-f_\theta(X)$. As in the proof of Proposition~\ref{prop:strong_convex}, decompose
\begin{equation}\label{eq:holder_decomp}
    \nabla g(\theta;\xi)-\nabla g(\theta';\xi)
    = \underbrace{-\psi_\tau(e_\theta)\big(\nabla_\theta f_\theta - \nabla_\theta f_{\theta'}\big)}_{T_1}
    \; \underbrace{-\big(\psi_\tau(e_\theta)-\psi_\tau(e_{\theta'})\big)\nabla_\theta f_{\theta'}}_{T_2}
    \;+\; \underbrace{2\Lambda(\theta-\theta')}_{T_3} .
\end{equation}

\paragraph{Terms $T_1$ and $T_3$.} By Lemma~\ref{lemma:softmax_derivatives}(vi) and $|\psi_\tau|\le1$, pointwise $|T_1|_2 \le \big(|X|_F^3+2R|X|_F^5\big)|\theta-\theta'|_2$, hence
\begin{equation}
    \|T_1\|_p \le \Big(\mathbb{E}\big[\big(|X|_F^3+2R|X|_F^5\big)^p\big]\Big)^{1/p}\,|\theta-\theta'|_2 ,
\end{equation}
which is finite under $X\in\mathcal{L}^{5p}$. The penalty term is deterministic with $|T_3|_2\le 2\max(\lambda_1,\lambda_2)|\theta-\theta'|_2$. Both are Lipschitz with exponent $1$.

\paragraph{Term $T_2$.} The indicator difference takes values in $\{-1,0,1\}$ and
\begin{equation}
    \big|\psi_\tau(e_\theta)-\psi_\tau(e_{\theta'})\big|
    = \big|\mathbf{1}\{Y<f_{\theta'}(X)\}-\mathbf{1}\{Y<f_\theta(X)\}\big|
    = \mathbf{1}\{Y\in I(X)\} \qquad \text{almost surely},
\end{equation}
where $I(X)$ is the half-open interval between $f_\theta(X)$ and $f_{\theta'}(X)$, of length $|f_\theta(X)-f_{\theta'}(X)|$; the choice of endpoints is immaterial under the conditional density assumption. Since a $\{0,1\}$-valued indicator equals its own $p$-th power,
\begin{equation}
    |T_2|_2^{\,p} = \mathbf{1}\{Y\in I(X)\}\,\big|\nabla_\theta f_{\theta'}(X)\big|_2^{\,p} .
\end{equation}
Taking expectations, conditioning on $X$, and using $p_{Y\mid X}\le C$,
\begin{equation}
    \mathbb{E}\big[|T_2|_2^{\,p}\big]
    = \mathbb{E}\Big[\big|\nabla_\theta f_{\theta'}(X)\big|_2^{\,p}\,\mathbb{P}\big(Y\in I(X)\mid X\big)\Big]
    \le C\,\mathbb{E}\Big[\big|\nabla_\theta f_{\theta'}(X)\big|_2^{\,p}\,\big|f_\theta(X)-f_{\theta'}(X)\big|\Big] .
\end{equation}
By Lemma~\ref{lemma:softmax_derivatives}(iii) and (v), on $\mathcal{B}_R$ we have $|\nabla_\theta f_{\theta'}(X)|_2 \le |X|_F+R|X|_F^3$ and $|f_\theta(X)-f_{\theta'}(X)|\le\big(|X|_F+R|X|_F^3\big)|\theta-\theta'|_2$, so
\begin{equation}
    \mathbb{E}\big[|T_2|_2^{\,p}\big] \le C\,\mathbb{E}\Big[\big(|X|_F+R|X|_F^3\big)^{p+1}\Big]\,\big|\theta-\theta'\big|_2 ,
\end{equation}
which is finite by $X\in\mathcal{L}^{3(p+1)}$. Taking the $p$-th root,
\begin{equation}
    \|T_2\|_p \le \Big(C\,\mathbb{E}\big[\big(|X|_F+R|X|_F^3\big)^{p+1}\big]\Big)^{1/p}\,\big|\theta-\theta'\big|_2^{\,1/p} .
\end{equation}

\paragraph{Combining.} By the triangle inequality in $\|\cdot\|_p$, and using that on $\mathcal{B}_R$ we have $|\theta-\theta'|_2\le 2R$, so that $|\theta-\theta'|_2 = |\theta-\theta'|_2^{1-1/p}|\theta-\theta'|_2^{1/p} \le (2R)^{1-1/p}|\theta-\theta'|_2^{1/p}$ for $p\ge1$, the two Lipschitz terms are converted to exponent $1/p$ and the stated $H_{p,R}$ follows.

\subsection{Step-size estimates} \label{appendix:stepsums}

The following technical lemma facilitates the calculation of step-size-related quantities. The mechanism is simple: the weights $w_{k+1:t}=\prod_{j=k+1}^{t}(1-\nu\gamma_j)$ decay as $k$ moves away from $t$, so a sum $\sum_k \gamma_k^{1+s}w_{k+1:t}$ is governed by its last few terms, where $\gamma_k\approx\gamma_t$.

From $w_{k:t}=(1-\nu\gamma_k)w_{k+1:t}$, i.e.\ $\nu\gamma_kw_{k+1:t}=w_{k+1:t}-w_{k:t}$, the sum telescopes:
\begin{equation} \label{eq:telescoping}
    \sum_{k=1}^{t}\gamma_kw_{k+1:t} = \frac{1}{\nu}\sum_{k=1}^{t}\big[w_{k+1:t}-w_{k:t}\big] = \frac{1-w_{1:t}}{\nu} \le \frac{1}{\nu} ,
\end{equation}
which is used repeatedly in the sequel.

\begin{lemma}[Current-step step-sum estimates] \label{lemma:stepsums}
    Let $\gamma_t = \gamma_0 t^{-a}$ with $a \in (1/2, 1)$, let $\nu > 0$ satisfy $\nu\gamma_t \le 1/2$ for all $t$, and recall $w_{k+1:t} := \prod_{j=k+1}^{t}(1 - \nu\gamma_j)$ from \eqref{eq:w_notation}, with $w_{t+1:t} := 1$. Then:
    \begin{enumerate}[label=\textnormal{(\roman*)}, leftmargin=2.4em]
        \item for every $s > 0$ there is a constant $C_s < \infty$, depending only on $(a, \gamma_0, \nu, s)$, such that
        \begin{equation*}
            \sum_{k=1}^{t}\gamma_k^{\,1+s}\, w_{k+1:t} \le \frac{C_s}{\nu}\,\gamma_t^{\,s} \qquad \text{for all } t \ge 1 ;
        \end{equation*}
        \item there is a constant $C' < \infty$, depending only on $(a, \gamma_0, \nu)$, with
        $\max_{1 \le k \le t} \gamma_k\, w_{k+1:t} \le C'\gamma_t$ for all $t \ge 1$;
        \item $\gamma_{t-1} - \gamma_t \le 2^{a+1}a\,\gamma_t/t$ for $t \ge 2$, and $t\,\gamma_t^2 = \gamma_0^2\,t^{1-2a} \to 0$;
        \item $\displaystyle\sum_{k=1}^{t}\frac{\gamma_k}{k}\,w_{k+1:t} = o(\gamma_t)$ as $t \to \infty$.
    \end{enumerate}
    Moreover $w_{1:t} \le \exp\big(-\nu\sum_{j=1}^{t}\gamma_j\big) \le c_1 \exp\big(-c_2 t^{1-a}\big)$ for constants $c_1, c_2 > 0$, so $w_{1:t}$ decays faster than any power of $t$.
\end{lemma}

\begin{proof}
\medskip\noindent\textbf{(i)} Let $T_t := \sum_{k=1}^{t}\gamma_k^{1+s}w_{k+1:t}$, which satisfies the one-step recursion $T_t = (1-\nu\gamma_t)T_{t-1}+\gamma_t^{1+s}$. We prove $T_t \le C_s\nu^{-1}\gamma_t^{s}$ by induction. Substituting the bound at $t-1$, the claim at $t$ is equivalent to
\begin{equation}
    \frac{C_s}{\nu}\big(\gamma_{t-1}^{s}-\gamma_t^{s}\big) \le \gamma_t\big(C_s\gamma_{t-1}^{s}-\gamma_t^{s}\big) .
\end{equation}
By the mean value theorem, $\gamma_{t-1}^{s}-\gamma_t^{s} = \gamma_0^{s}\big((t-1)^{-as}-t^{-as}\big)\le 2^{as+1}as\,\gamma_t^{s}/t$ for $t\ge2$, while $\gamma_{t-1}\ge\gamma_t$ gives $C_s\gamma_{t-1}^{s}-\gamma_t^{s}\ge(C_s-1)\gamma_t^{s}$ for $C_s>1$. It therefore suffices that $2^{as+1}as\,C_s\big/\big(\nu(C_s-1)\gamma_0\big) \le t^{1-a}$. First choose $t_0$ so that this holds for all $t\ge t_0$ when $C_s=2$. Next enlarge $C_s\ge2$, if necessary, so that $T_t\le C_s\nu^{-1}\gamma_t^s$ for the finitely many $t<t_0$. Since $C_s/(C_s-1)\le2$, the same sufficient inequality continues to hold for every $t\ge t_0$, and induction completes the proof. Intuitively, the weights $w_{k+1:t}$ concentrate the sum on its last terms, where $\gamma_k\approx\gamma_t$, which is the source of the $\gamma_t^{s}$ scaling.

\medskip\noindent\textbf{(ii)} Put $r_k := \gamma_k w_{k+1:t}$, so that $r_t=\gamma_t$ and
\begin{equation}
    \frac{r_{k-1}}{r_k} = \frac{\gamma_{k-1}}{\gamma_k}\big(1-\nu\gamma_k\big)
    = \Big(1+\frac{1}{k-1}\Big)^{a}\big(1-\nu\gamma_0 k^{-a}\big)
    \le \Big(1+\frac{a}{k-1}\Big)\big(1-\nu\gamma_0 k^{-a}\big) ,
\end{equation}
using $(1+x)^a\le 1+ax$ for $a\in[0,1]$. Since $a<1$, the factor $\nu\gamma_0k^{-a}$ eventually dominates $a/(k-1)$, so there is a $k_0$, independent of $t$, with $r_{k-1}\le r_k$ for all $k\ge k_0$. Assume first $t\ge k_0$; then $r_k$ is non-decreasing on $\{k_0,\ldots,t\}$ and $r_k\le r_t=\gamma_t$ there. For the finitely many $k<k_0$,
\begin{equation}
    r_k = \gamma_k\prod_{j=k+1}^{k_0}\big(1-\nu\gamma_j\big)\,w_{k_0+1:t} \le \gamma_1 w_{k_0+1:t} = \frac{\gamma_1}{\gamma_{k_0}}\,r_{k_0} \le \frac{\gamma_1}{\gamma_{k_0}}\,\gamma_t .
\end{equation}
If instead $t<k_0$, then $r_k\le\gamma_1$ and $\gamma_t\ge\gamma_{k_0}$, so $r_k\le(\gamma_1/\gamma_{k_0})\gamma_t$ as well. Taking $C' = \max\{1,\gamma_1/\gamma_{k_0}\}$ proves the claim.

\medskip\noindent\textbf{(iii)} By the mean value theorem, $\gamma_{t-1}-\gamma_t = \gamma_0\big((t-1)^{-a}-t^{-a}\big) \le a\gamma_0(t-1)^{-a-1} \le 2^{a+1}a\,\gamma_t/t$ for $t\ge2$. The second claim is immediate from $t\gamma_t^2 = \gamma_0^2t^{1-2a}$ and $a>1/2$.

\medskip\noindent\textbf{(iv)} Split the sum at $m=\lfloor t/2\rfloor$. For $k>m$ we have $k^{-1}\le2/t$, so by \eqref{eq:telescoping}
\begin{equation}
    \sum_{k>m}\frac{\gamma_k}{k}\,w_{k+1:t} \le \frac{2}{t}\sum_{k=1}^{t}\gamma_kw_{k+1:t} \le \frac{2}{\nu t} ,
\end{equation}
which is $o(\gamma_t)$ because $t^{-1}=o(t^{-a})$ for $a<1$. For $k\le m$ we have $w_{k+1:t}\le\exp\big(-\nu\sum_{j=m+1}^{t}\gamma_j\big)\le\exp\big(-\nu(t-m)\gamma_t\big)\le\exp\big(-\tfrac{\nu\gamma_0}{2}t^{1-a}\big)$, while $\sum_{k\le m}\gamma_k/k\le\gamma_0\sum_{k\ge1}k^{-1-a}<\infty$; hence that part is $O\big(e^{-ct^{1-a}}\big)=o(\gamma_t)$.

\medskip\noindent\textbf{Final claim.} Finally, $1-x\le e^{-x}$ gives $w_{1:t}\le\exp\big(-\nu\sum_{j=1}^{t}\gamma_j\big)$, and $\sum_{j=1}^{t}\gamma_j \ge \gamma_0\big(t^{1-a}-1\big)/(1-a)$, which yields the stated exponential bound.
\end{proof}

\subsection{The long-run escape bound (Lemma~\ref{lemma:long_run_escape})} \label{appendix:proof_long_run_escape}

The maximal inequality quoted in \eqref{eq:escape_bound} is the following.

\begin{lemma}[Long-run escape bound for projected SGD] \label{lemma:long_run_escape}
    Let the conditions of Theorem~\ref{thm:consistency} hold with $p = 2$, and suppose $\sum_{t=1}^{\infty}\gamma_t^2 < \infty$. Set
    \begin{equation}
        \lambda_{\max} := \max\{\lambda_1,\lambda_2\}, \qquad
        K_R^2 := \mathbb{E}\Big[\big(|X|_F + R|X|_F^3 + 2\lambda_{\max}R\big)^2\Big] < \infty .
    \end{equation}
    Then, for every $m\ge0$ and $z>0$,
    \begin{equation} \label{eq:projected_long_run_escape}
        \mathbb{P}\left( \sup_{t\ge m}|\theta_t-\theta^*|_2 > z \right)
        \le \frac{1}{z^2}\left\{ \mathbb{E}\big|\theta_m-\theta^*\big|_2^2 + K_R^2\sum_{k=m+1}^{\infty}\gamma_k^2 \right\}.
    \end{equation}
    In particular, if $\gamma_t = \gamma_0 t^{-a}$ with $a\in(1/2,1)$, then
    \begin{equation} \label{eq:projected_long_run_rate}
        \mathbb{P}\left( \sup_{t\ge m}|\theta_t-\theta^*|_2 > z \right) = O\big(z^{-2}m^{1-2a}\big).
    \end{equation}
\end{lemma}

\begin{proof}
Let $h_t := \nabla g(\theta_{t-1};\xi_t,\lambda_1,\lambda_2)$ and $d_t := |\theta_t-\theta^*|_2^2$. Because $|\theta^*|_2\le R$, so that $\theta^*=\Pi_{\mathcal{B}_R}(\theta^*)$, and Euclidean projection is non-expansive (Lemma~\ref{lemma:non-expansive}),
\begin{equation}
    \begin{split}
        d_t &= \big|\Pi_{\mathcal{B}_R}(\theta_{t-1}-\gamma_th_t)-\Pi_{\mathcal{B}_R}(\theta^*)\big|_2^2 \\
        &\le \big|\theta_{t-1}-\theta^*-\gamma_th_t\big|_2^2 \\
        &= d_{t-1} - 2\gamma_t\big\langle\theta_{t-1}-\theta^*,h_t\big\rangle + \gamma_t^2|h_t|_2^2 .
    \end{split}
\end{equation}
The stochastic gradient is conditionally unbiased. Moreover, strong convexity of $G$ (Proposition~\ref{prop:strong_convex}) and $\nabla G(\theta^*)=0$ give, for every $\theta\in\mathcal{B}_R$,
\begin{equation*}
    \langle\theta-\theta^*,\nabla G(\theta)\rangle\ge\mu|\theta-\theta^*|_2^2\ge0.
\end{equation*}
Since $|\theta_{t-1}|_2\le R$ by the projection, Lemma~\ref{lemma:softmax_derivatives}(iii) and $|\psi_\tau|\le1$ give the pathwise bound
\begin{equation}
    |h_t|_2 \le \big|\nabla_\theta f_{\theta_{t-1}}(X_t)\big|_2 + 2\lambda_{\max}|\theta_{t-1}|_2
    \le |X_t|_F + R|X_t|_F^3 + 2\lambda_{\max}R ,
\end{equation}
whence $\mathbb{E}\big[|h_t|_2^2\mid\mathcal{F}_{t-1}\big]\le K_R^2$, finite because $X\in\mathcal{L}^6$ under the conditions of Proposition~\ref{prop:strong_convex}. It follows that
\begin{equation} \label{eq:conditional_squared_recursion}
    \mathbb{E}\big[d_t\mid\mathcal{F}_{t-1}\big] \le (1-2\mu\gamma_t)\,d_{t-1}+K_R^2\gamma_t^2 \le d_{t-1}+K_R^2\gamma_t^2 .
\end{equation}
Define $Q_t := d_t+K_R^2\sum_{k=t+1}^{\infty}\gamma_k^2$. By \eqref{eq:conditional_squared_recursion}, $\mathbb{E}[Q_t\mid\mathcal{F}_{t-1}] \le d_{t-1}+K_R^2\sum_{k=t}^{\infty}\gamma_k^2 = Q_{t-1}$, so $\{Q_t\}_{t\ge0}$ is a nonnegative supermartingale. For any $n\ge m$, Doob's maximal inequality yields
\begin{equation}
    \mathbb{P}\Big(\max_{m\le t\le n}d_t>z^2\Big) \le \mathbb{P}\Big(\max_{m\le t\le n}Q_t>z^2\Big) \le \frac{\mathbb{E}\,Q_m}{z^2} ,
\end{equation}
and letting $n\to\infty$ proves \eqref{eq:projected_long_run_escape}. For $\gamma_t=\gamma_0t^{-a}$ with $a\in(1/2,1)$, Theorem~\ref{thm:consistency} gives $\mathbb{E}|\theta_m-\theta^*|_2^2 = O(m^{-a})$, while $\sum_{k=m+1}^{\infty}\gamma_k^2\le\gamma_0^2m^{1-2a}/(2a-1)$. Since $m^{-a}=o(m^{1-2a})$ for $a<1$, the rate \eqref{eq:projected_long_run_rate} follows.
\end{proof}

\subsection{Proof of asymptotic inactivity of the projection (Proposition~\ref{prop:projection_inactive})}
\label{appendix:proof_projection_inactive}
Let $\delta:=R-|\theta^*|_2>0$, which is positive by
Proposition~\ref{prop:interior}.  Set
$B_t := |X_t|_F + R|X_t|_F^3 + 2\lambda_{\max}R$, so that, as in the
previous proof,
$\big|\nabla g(\theta_{t-1};\xi_t,\lambda_1,\lambda_2)\big|_2 \le B_t$
on $\{|\theta_{t-1}|_2\le R\}$ and $\mathbb{E}[B_t^2] = K_R^2$. If
\begin{equation}
    |\theta_{t-1}-\theta^*|_2\le\frac{\delta}{2} \qquad\text{and}\qquad \gamma_tB_t\le\frac{\delta}{2} ,
\end{equation}
then $|\widetilde{\theta}_t|_2 \le |\theta^*|_2+|\theta_{t-1}-\theta^*|_2+\gamma_tB_t \le R$, so the projection is inactive at step $t$. Hence
\begin{equation} \label{eq:projection_event_inclusion}
    \mathcal{E}_m \subseteq \Big\{\sup_{s\ge m-1}|\theta_s-\theta^*|_2>\frac{\delta}{2}\Big\} \cup \Big\{\sup_{t\ge m}\gamma_tB_t>\frac{\delta}{2}\Big\} .
\end{equation}
Lemma~\ref{lemma:long_run_escape} with $z=\delta/2$ gives $\mathbb{P}\big(\sup_{s\ge m-1}|\theta_s-\theta^*|_2>\delta/2\big) = O(m^{1-2a})$. For the second event, the union bound and Markov's inequality with second moments give
\begin{equation}
    \mathbb{P}\Big(\sup_{t\ge m}\gamma_tB_t>\frac{\delta}{2}\Big)
    \le \sum_{t=m}^{\infty}\mathbb{P}\Big(B_t>\frac{\delta}{2\gamma_t}\Big)
    \le \frac{4}{\delta^2}\sum_{t=m}^{\infty}\gamma_t^2\,\mathbb{E}[B_t^2]
    = \frac{4K_R^2}{\delta^2}\sum_{t=m}^{\infty}\gamma_t^2 = O(m^{1-2a}) .
\end{equation}
Combining with \eqref{eq:projection_event_inclusion} proves $\mathbb{P}(\mathcal{E}_m)\to0$. Finally $\mathcal{E}_{m+1}\subseteq\mathcal{E}_m$, so by continuity from above,
\begin{equation}
    \mathbb{P}\big(\theta_t\neq\widetilde{\theta}_t \text{ infinitely often}\big)
    = \mathbb{P}\Big(\bigcap_{m\ge1}\mathcal{E}_m\Big) = \lim_{m\to\infty}\mathbb{P}(\mathcal{E}_m) = 0 .
\end{equation}

\subsection{Linearized recursion and projection correction}
\label{appendix:linearized_recursion}

We suppress the fixed penalty arguments in $g$ and $G$.
Recall $A$ and $\zeta_t$ from \eqref{eq:clt_objects}, and define
\[
\Delta_t:=\theta_t-\theta^*,
\qquad
\Phi_{s:t}:=\prod_{j=s}^t(\mathbf I-\gamma_jA),
\qquad
\Phi_{t+1:t}:=\mathbf I.
\]
Write $h_t:=\nabla g(\theta_{t-1};\xi_t)$ and set
\begin{align*}
R_t&:=A\Delta_{t-1}-\nabla G(\theta_{t-1}),\\
D_t&:=\nabla G(\theta_{t-1})-h_t+\zeta_t,\\
P_t&:=\theta_t-(\theta_{t-1}-\gamma_t h_t).
\end{align*}
Here $R_t$ is the negative Taylor remainder, $D_t$ is the
state-dependent martingale difference, and $P_t$ is the
projection correction. Since $\nabla G(\theta^*)=0$, the
projected update gives
\[
\Delta_t
=(\mathbf I-\gamma_tA)\Delta_{t-1}
-\gamma_t\zeta_t+\gamma_tR_t+\gamma_tD_t+P_t.
\]
Iterating yields the exact decomposition
\begin{equation}
\label{eq:projected_linear_decomposition}
\Delta_t=\Phi_{1:t}\Delta_0+L_t+I_{1,t}+I_{2,t}+J_t,
\end{equation}
where
\begin{subequations}
\label{eq:decomposition_terms}
\begin{align}
L_t&=-\sum_{k=1}^t\gamma_k\Phi_{k+1:t}\zeta_k,
\label{eq:linear_term}\\
I_{1,t}&=\sum_{k=1}^t\gamma_k\Phi_{k+1:t}R_k,\\
I_{2,t}&=\sum_{k=1}^t\gamma_k\Phi_{k+1:t}D_k,\\
J_t&=\sum_{k=1}^t\Phi_{k+1:t}P_k.
\end{align}
\end{subequations}

Under the step-size conditions of Theorem~\ref{thm:qclt},
$A$ is symmetric positive definite and $\gamma_j\nu^*\le1$.
Thus, with $\nu=\min\{\nu_*,\alpha_R\}$,
\begin{equation}
\label{eq:matrix_product_contraction}
|\Phi_{k+1:t}|_2
\le\prod_{j=k+1}^t(1-\nu_*\gamma_j)
\le w_{k+1:t}.
\end{equation}

Proposition~\ref{prop:projection_inactive} gives an almost
surely finite $T_0$ such that $P_k=0$ for all $k>T_0$.
Consequently, for $t>T_0$,
\[
|J_t|_2
\le w_{T_0+1:t}\sum_{k=1}^{T_0}|P_k|_2
\le C(\omega)e^{-ct^{1-a}},
\]
where $c>0$ is deterministic and $C(\omega)<\infty$ almost
surely. Since $\gamma_t^{-1/2}\asymp t^{a/2}$,
\begin{equation}
\label{eq:Jt_negligible}
\gamma_t^{-1/2}|J_t|_2\longrightarrow0
\qquad\text{almost surely}.
\end{equation}

\subsection{Linear approximation} \label{appendix:proof_linear_approximation}
The decomposition \eqref{eq:projected_linear_decomposition} isolates the projection in $J_t$, which is negligible by \eqref{eq:Jt_negligible}. The next proposition controls the transient and the two remainder terms at the scale of the current step size.

\begin{proposition}[Current-step linear approximation]
\label{prop:linear_approximation}
\label{lemma:linear_approximation}
Under the conditions of Theorem~\ref{thm:qclt}, with
\(C_0=\max\{L_R^{(\mathrm H)},2L_RR^{-1}\}\),
\begin{equation} \label{eq:linear_approx_poly}
\begin{split}
 \|\Delta_t-L_t-J_t\|_1
 \leq\;&
 \left(\|\Delta_0\|_1
 +2C_0\|\Delta_0\|_2^2\sum_{k=1}^t\gamma_k\right)w_{1:t}\\
 &+2^{5/4}H_{2,R}
 \sqrt{\frac{C_1\|\Delta_0\|_2}{\nu}}\,
 w_{1:t}^{1/4}\gamma_t^{1/2}
 +C_\star\gamma_t^{3/4},
\end{split}
\end{equation}
where \(C_1\) and \(C_{3/2}\) are the constants in
Lemma~\ref{lemma:stepsums}(i).  The finite constant \(C_\star\) depends
only on \(C_0\), \(H_{2,R}\), \(b_2\), \(\nu\), \(a\), \(\gamma_0\),
\(C_1\), and \(C_{3/2}\).  Consequently,
\begin{equation} \label{eq:current_step_approximation}
    \gamma_t^{-1/2}\|\Delta_t-L_t-J_t\|_1
    =O(\gamma_t^{1/4})\longrightarrow0,
\end{equation}
while \(\gamma_t^{-1/2}|J_t|_2\to0\) almost surely.  Hence
\[
    \frac{\theta_t-\theta^*-L_t}{\sqrt{\gamma_t}}
    \xrightarrow{\mathbb P}0.
\]
\end{proposition}

The approximation is centered at the current learning-rate scale.
Before normalization, the leading remainder has order
\(\gamma_t^{3/4}\), so it vanishes after division by
\(\sqrt{\gamma_t}\).  This relies on the contraction products in
\eqref{eq:linear_term}, which retain only a shrinking neighborhood of
the current time.

\begin{proof}
The step-size conditions of Theorem~\ref{thm:qclt} give $\nu\gamma_j\le\nu\gamma_0\le1/2$ for all $j$, so Lemma~\ref{lemma:stepsums} applies with $\nu=\min\{\nu_*,\alpha_R\}$ and $(1-\nu\gamma_j)^{-1}\le2$. We use throughout the spectral bound \eqref{eq:matrix_product_contraction}, the identity $w_{1:k-1}=w_{1:t}/\{(1-\nu\gamma_k)w_{k+1:t}\}\le2w_{1:t}/w_{k+1:t}$, the bounds $w_{k+1:t}^2\le w_{k+1:t}^{3/2}\le w_{k+1:t}$, and $\gamma_{k-1}\le2^{a}\gamma_k$ for $k\ge1$ (with the convention $\gamma_0=\gamma_1$ for the step sequence).

\paragraph{Current-step moment bound.} Iterating \eqref{eq:one_step_recursion_clean} with $p=2$ from $t=1$ to $k-1$ gives
\[
    \|\Delta_{k-1}\|_2^2\le\prod_{j=1}^{k-1}(1-\alpha_R\gamma_j)\,\|\Delta_0\|_2^2+b_2\sum_{j=1}^{k-1}\gamma_j^2\prod_{i=j+1}^{k-1}(1-\alpha_R\gamma_i).
\]
Since $0\le1-\alpha_R\gamma_i\le1-\nu\gamma_i$, the products are bounded by the weights $w$, and Lemma~\ref{lemma:stepsums}(i) with $s=1$ bounds the noise sum by $C_1\gamma_{k-1}/\nu$. Hence
\begin{equation} \label{eq:moment_refined}
    \big\|\Delta_{k-1}\big\|_2^2 \le w_{1:k-1}\,\|\Delta_0\|_2^2 + \frac{C_1b_2}{\nu}\,\gamma_{k-1},
    \qquad
    \big\|\Delta_{k-1}\big\|_2 \le w_{1:k-1}^{1/2}\|\Delta_0\|_2 + \Big(\frac{C_1b_2}{\nu}\Big)^{1/2}\gamma_{k-1}^{1/2}.
\end{equation}

\paragraph{Martingale remainder $I_{2,t}$.} The sequence $\{D_k\}$ is a martingale difference sequence with respect to $\{\mathcal{F}_k\}$ and the matrix factors are deterministic, so the cross terms vanish in $L^2$ and
\begin{equation} \label{eq:I2_orthogonality}
    \big\|I_{2,t}\big\|_2^2 \le \sum_{k=1}^{t}\gamma_k^2\big|\Phi_{k+1:t}\big|_2^2\,\big\|D_k\big\|_2^2
    \le \sum_{k=1}^{t}\gamma_k^2w_{k+1:t}^2\,\big\|D_k\big\|_2^2 .
\end{equation}
Since $\nabla G(\theta^*)=0$, we may write $D_k = \big(\nabla G(\theta_{k-1})-\nabla G(\theta^*)\big)-\big(\nabla g(\theta_{k-1};\xi_k)-\nabla g(\theta^*;\xi_k)\big)$. Applying Lemma~\ref{lemma:holder_continuity} with $p=2$ conditionally on $\mathcal{F}_{k-1}$ (as $\xi_k$ is independent of $\mathcal{F}_{k-1}$) to the second difference, and conditional Jensen's inequality applied to \eqref{eq:holder} to the first,
\begin{equation} \label{eq:Dk_bound}
    \big\|D_k\big\|_2^2 \le 4H_{2,R}^2\big\|\Delta_{k-1}\big\|_1 \le 4H_{2,R}^2\big\|\Delta_{k-1}\big\|_2 .
\end{equation}
Inserting \eqref{eq:moment_refined} and then applying Lemma~\ref{lemma:stepsums}(i) with $s=1$ to the transient part and with $s=3/2$ to the stationary part,
\begin{equation} \label{eq:Delta1_weighted}
\begin{split}
    \sum_{k=1}^{t}\gamma_k^2w_{k+1:t}^2\big\|\Delta_{k-1}\big\|_2
    &\le \sqrt2\,\|\Delta_0\|_2\,w_{1:t}^{1/2}\sum_{k=1}^{t}\gamma_k^2w_{k+1:t}^{3/2}
    + 2^{a/2}\Big(\frac{C_1b_2}{\nu}\Big)^{1/2}\sum_{k=1}^{t}\gamma_k^{5/2}w_{k+1:t}\\
    &\le \frac{\sqrt2\,C_1\|\Delta_0\|_2}{\nu}\,w_{1:t}^{1/2}\gamma_t
    + \frac{2^{a/2}C_{3/2}}{\nu}\Big(\frac{C_1b_2}{\nu}\Big)^{1/2}\gamma_t^{3/2}.
\end{split}
\end{equation}
Combining \eqref{eq:I2_orthogonality}--\eqref{eq:Delta1_weighted}, and using $\|I_{2,t}\|_1\le\|I_{2,t}\|_2$ and $\sqrt{x+y}\le\sqrt x+\sqrt y$,
\begin{equation} \label{eq:I2_poly}
    \big\|I_{2,t}\big\|_1 \le 2^{5/4}H_{2,R}\sqrt{\frac{C_1\|\Delta_0\|_2}{\nu}}\;w_{1:t}^{1/4}\,\gamma_t^{1/2}
    + \frac{2^{1+a/4}H_{2,R}}{\sqrt\nu}\,C_{3/2}^{1/2}\Big(\frac{C_1b_2}{\nu}\Big)^{1/4}\gamma_t^{3/4} .
\end{equation}

\paragraph{Taylor remainder $I_{1,t}$.} By Taylor expansion around $\theta^*$ and $\nabla G(\theta^*)=0$,
\begin{equation}
    R_k = A\Delta_{k-1}-\big(\nabla G(\theta_{k-1})-\nabla G(\theta^*)\big)
    = -\int_0^1\big[\nabla^2G\big(\theta^*+r(\theta_{k-1}-\theta^*)\big)-\nabla^2G(\theta^*)\big](\theta_{k-1}-\theta^*)\,\mathrm{d}r .
\end{equation}
By Lemma~\ref{lemma:hessian_smoothness}, $|R_k|_2\le L_R^{(\mathrm H)}|\Delta_{k-1}|_2^2$ when $|\Delta_{k-1}|_2\le R$; when $|\Delta_{k-1}|_2>R$, Proposition~\ref{prop:strong_convex} and $|A|_2\le L_R$ give $|R_k|_2\le2L_R|\Delta_{k-1}|_2\le2L_R R^{-1}|\Delta_{k-1}|_2^2$. Hence $|R_k|_2\le C_0|\Delta_{k-1}|_2^2$, and by \eqref{eq:moment_refined}, $w_{k+1:t}w_{1:k-1}\le2w_{1:t}$ and Lemma~\ref{lemma:stepsums}(i) with $s=1$,
\begin{equation} \label{eq:I1_poly}
\begin{split}
    \big\|I_{1,t}\big\|_1 &\le C_0\sum_{k=1}^{t}\gamma_kw_{k+1:t}\big\|\Delta_{k-1}\big\|_2^2
    \le 2C_0\|\Delta_0\|_2^2\Big(\sum_{k=1}^{t}\gamma_k\Big)w_{1:t} + \frac{2^{a}C_0C_1b_2}{\nu}\sum_{k=1}^{t}\gamma_k^2w_{k+1:t}\\
    &\le 2C_0\|\Delta_0\|_2^2\Big(\sum_{k=1}^{t}\gamma_k\Big)w_{1:t} + \frac{2^{a}C_0C_1^2b_2}{\nu^2}\,\gamma_t .
\end{split}
\end{equation}

\paragraph{Combining.} The transient term satisfies $\|\Phi_{1:t}\Delta_0\|_1\le w_{1:t}\|\Delta_0\|_1$ by \eqref{eq:matrix_product_contraction}. Adding it to \eqref{eq:I1_poly} and \eqref{eq:I2_poly} through $\Delta_t-L_t-J_t=\Phi_{1:t}\Delta_0+I_{1,t}+I_{2,t}$ and the triangle inequality yields \eqref{eq:linear_approx_poly}. Since $\gamma_t\le\gamma_0$, the two stationary terms of orders $\gamma_t$ and $\gamma_t^{3/4}$ can be collected into a single $C_\star\gamma_t^{3/4}$ using $\gamma_t\le\gamma_0^{1/4}\gamma_t^{3/4}$, with
\[
    C_\star = \frac{2^{a}C_0C_1^2b_2}{\nu^2}\,\gamma_0^{1/4} + \frac{2^{1+a/4}H_{2,R}}{\sqrt\nu}\,C_{3/2}^{1/2}\Big(\frac{C_1b_2}{\nu}\Big)^{1/4} .
\]
Finally, $w_{1:t}\le c_1e^{-c_2t^{1-a}}$ by Lemma~\ref{lemma:stepsums}, so the first two terms of \eqref{eq:linear_approx_poly} are $o(\gamma_t^{3/4})$, which gives \eqref{eq:current_step_approximation}; the statement about $J_t$ is \eqref{eq:Jt_negligible}.

\end{proof}

\subsection{Covariance limit of the linear term} \label{appendix:cov}
Since the $\zeta_k$ are i.i.d.\ with mean zero and covariance $S$, and the matrix factors are deterministic, the linear term $L_t$ of \eqref{eq:decomposition_terms} has covariance
\begin{equation} \label{eq:Sigma_t}
    \Sigma_t := \operatorname{Cov}(L_t) = \sum_{k=1}^{t}\gamma_k^2\,\Phi_{k+1:t}\,S\,\Phi_{k+1:t}^{\top} .
\end{equation}
\begin{lemma}[Covariance limit of the linear term] \label{lemma:covariance_limit}
    Under the conditions of Theorem~\ref{thm:qclt}, $\gamma_t^{-1}\Sigma_t\to\Sigma$, where $\Sigma$ is the unique solution of \eqref{eq:lyap}.  This is the standard last-iterate covariance limit for stochastic approximation; see \citet{Fabian1968}, \citet{BenvenisteEtAl1990}, and \citet{KushnerYin2003}.
\end{lemma}
\begin{proof}
\emph{Existence and uniqueness.} Since $A\succ0$, the linear map $\Sigma\mapsto A\Sigma+\Sigma A$ has eigenvalues equal to the pairwise sums of eigenvalues of $A$, all positive; hence it is invertible and \eqref{eq:lyap} has a unique solution. Differentiating $r\mapsto e^{-Ar}Se^{-Ar}$ and integrating over $[0,\infty)$ gives the integral representation.

\emph{Convergence.} From $L_t=(\mathbf{I}_{\widetilde d}-\gamma_tA)L_{t-1}-\gamma_t\zeta_t$ and independence,
\begin{equation} \label{eq:covrec}
    \Sigma_t = \big(\mathbf{I}_{\widetilde d}-\gamma_tA\big)\Sigma_{t-1}\big(\mathbf{I}_{\widetilde d}-\gamma_tA\big) + \gamma_t^2S .
\end{equation}
Set $E_t:=\Sigma_t-\gamma_t\Sigma$. Expanding $(\mathbf{I}_{\widetilde d}-\gamma_tA)\Sigma(\mathbf{I}_{\widetilde d}-\gamma_tA)=\Sigma-\gamma_tS+\gamma_t^2A\Sigma A$ via \eqref{eq:lyap} and substituting $\Sigma_{t-1}=\gamma_{t-1}\Sigma+E_{t-1}$ into \eqref{eq:covrec},
\begin{equation}
    E_t = \big(\mathbf{I}_{\widetilde d}-\gamma_tA\big)E_{t-1}\big(\mathbf{I}_{\widetilde d}-\gamma_tA\big) + Q_t,
    \qquad
    Q_t := (\gamma_{t-1}-\gamma_t)\big(\Sigma-\gamma_tS\big) + \gamma_{t-1}\gamma_t^2\,A\Sigma A .
\end{equation}
By Lemma~\ref{lemma:stepsums}(iii), $\gamma_{t-1}-\gamma_t\lesssim\gamma_t/t$ and $\gamma_{t-1}\gamma_t^2\lesssim\gamma_t^3=o(\gamma_t/t)$ because $t\gamma_t^2\to0$; hence $|Q_t|_2\lesssim\gamma_t/t$. Using $\big|(\mathbf{I}_{\widetilde d}-\gamma_tA)E(\mathbf{I}_{\widetilde d}-\gamma_tA)\big|_2\le(1-\nu_*\gamma_t)^2|E|_2\le(1-\nu\gamma_t)|E|_2$ and iterating from a fixed $t_0$,
\begin{equation}
    |E_t|_2 \le w_{t_0+1:t}|E_{t_0}|_2 + \sum_{k=t_0+1}^{t}\frac{|Q_k|_2}{\gamma_k}\,\gamma_k\,w_{k+1:t}
    \lesssim e^{-c\,t^{1-a}} + \sum_{k=t_0+1}^{t}\frac{\gamma_k}{k}\,w_{k+1:t} .
\end{equation}
The first term is $o(\gamma_t)$, and so is the second by Lemma~\ref{lemma:stepsums}(iv). Hence $|E_t|_2=o(\gamma_t)$, which is the claim.
\end{proof}

\subsection{Proof of the central limit theorem (Theorem~\ref{thm:qclt})} \label{appendix:clt_main}
\paragraph{Outline.} Recall the exact decomposition \eqref{eq:projected_linear_decomposition},
\begin{equation} \label{eq:decomp_recall}
    \Delta_t = \underbrace{\Phi_{1:t}\Delta_0}_{\text{transient}} \;+\; \underbrace{L_t}_{\text{linear term}} \;+\; \underbrace{I_{1,t}+I_{2,t}}_{\text{remainders}} \;+\; \underbrace{J_t}_{\text{projection}} ,
\end{equation}
so that the linear approximation error is
\begin{equation} \label{eq:err_recall}
    \Delta_t - L_t - J_t = \Phi_{1:t}\Delta_0 + I_{1,t} + I_{2,t} .
\end{equation}
The transient remembers the starting point; the linear term $L_t=-\sum_{k\le t}\gamma_k\Phi_{k+1:t}\zeta_k$ is a weighted sum of the i.i.d., mean-zero gradient noises and carries the whole Gaussian fluctuation; the remainders are of smaller order. The proof has three steps: Step~1 shows the right-hand side of \eqref{eq:err_recall} vanishes after scaling by $\sqrt{\gamma_t}$; Step~2 shows $\gamma_t^{-1/2}L_t$ is asymptotically Gaussian, using the covariance limit of Lemma~\ref{lemma:covariance_limit}; Step~3 combines them by Slutsky's theorem.

We write $a_t\lesssim b_t$ if $a_t\le Cb_t$ for a constant $C$ independent of $t$ (it may depend on the fixed quantities $\nu,\nu_*,\nu^*,C_0,H_{2,R},b_2,|\theta^*|_2,|\Delta_0|_2,a,\gamma_0$ and the law of $X$).

\paragraph{Step 0: reduction to the unprojected recursion.} By Proposition~\ref{prop:projection_inactive}, the strict-interior assumption $|\theta^*|_2\le R-\delta$ from Proposition~\ref{prop:interior} makes the projection inactive for all large $t$ almost surely, and by \eqref{eq:Jt_negligible} its accumulated contribution satisfies $\gamma_t^{-1/2}|J_t|_2\to0$ almost surely.

\paragraph{Step 1: the transient and remainders vanish at scale $\sqrt{\gamma_t}$.} This is Proposition~\ref{prop:linear_approximation}. Dividing \eqref{eq:linear_approx_poly} by $\sqrt{\gamma_t}$, the transient term is $\lesssim t^{1-a/2}w_{1:t}$, the martingale term is $\lesssim w_{1:t}^{1/4}$, and the stationary term is $\lesssim\gamma_t^{1/4}$; since $w_{1:t}\le c_1e^{-c_2t^{1-a}}$ decays faster than any power of $t$ while $\gamma_t^{-1/2}\asymp t^{a/2}$, all three vanish and
\begin{equation} \label{eq:step1_conclusion}
    \gamma_t^{-1/2}\big\|\Delta_t-L_t-J_t\big\|_1 = O\big(\gamma_t^{1/4}\big) \to 0 .
\end{equation}
By Markov's inequality and Step~0, $\gamma_t^{-1/2}(\Delta_t-L_t)\xrightarrow{\mathbb{P}}0$.

\paragraph{Step 2: the linear term is asymptotically Gaussian.} The $\zeta_k$ are i.i.d.\ with mean $0$ and covariance $S$, and lie in $L^2$ because $|\zeta_k|_2\le|X_k|_F+R|X_k|_F^3+2\lambda_{\max}R$ with $X\in\mathcal{L}^6$. Consider the triangular array
\begin{equation}
    Y_{t,k} := -\frac{\gamma_k}{\sqrt{\gamma_t}}\,\Phi_{k+1:t}\,\zeta_k, \qquad k=1,\ldots,t,
\end{equation}
whose rows are independent and mean zero with $\sum_{k=1}^{t}Y_{t,k}=\gamma_t^{-1/2}L_t$ and total covariance $\gamma_t^{-1}\Sigma_t$. By Lemma~\ref{lemma:covariance_limit} and $S\succ0$, $\gamma_t^{-1}\Sigma_t\to\Sigma\succ0$; hence for large $t$ we have $\gamma_t^{-1}\Sigma_t\succeq\tfrac12\nu_{\min}(\Sigma)\mathbf{I}_{\widetilde d}\succ0$, the inverse square root $(\gamma_t^{-1}\Sigma_t)^{-1/2}$ exists and is bounded, and the standardized array has total covariance $\mathbf{I}_{\widetilde d}$.

By \eqref{eq:matrix_product_contraction} and Lemma~\ref{lemma:stepsums}(ii), the largest row coefficient satisfies
\begin{equation}
    m_t := \max_{1\le k\le t}\big|(\gamma_t^{-1}\Sigma_t)^{-1/2}\big|_2\,\frac{\gamma_k}{\sqrt{\gamma_t}}\,w_{k+1:t}
    \lesssim \frac{\gamma_t}{\sqrt{\gamma_t}} = \sqrt{\gamma_t} \to 0 .
\end{equation}
Since $\big|(\gamma_t^{-1}\Sigma_t)^{-1/2}Y_{t,k}\big|_2\le m_t|\zeta_k|_2$, for any $\varepsilon>0$,
\begin{equation}
    \sum_{k=1}^{t}\mathbb{E}\Big[\big|(\gamma_t^{-1}\Sigma_t)^{-1/2}Y_{t,k}\big|_2^2\,\mathbf{1}\big\{\big|(\gamma_t^{-1}\Sigma_t)^{-1/2}Y_{t,k}\big|_2>\varepsilon\big\}\Big]
    \lesssim \Big(\frac{1}{\gamma_t}\sum_{k=1}^{t}\gamma_k^2w_{k+1:t}^2\Big)\,\mathbb{E}\big[|\zeta|_2^2\,\mathbf{1}\{|\zeta|_2>\varepsilon/m_t\}\big] ,
\end{equation}
where $\zeta\stackrel{d}{=}\zeta_1$ and the bracket is at most $\gamma_t^{-1}\sum_k\gamma_k^2w_{k+1:t}\le C_1/\nu$ by Lemma~\ref{lemma:stepsums}(i) with $s=1$. Because $m_t\to0$, the threshold $\varepsilon/m_t\to\infty$, and dominated convergence ($\zeta\in L^2$) forces the last expectation to $0$. The Lindeberg condition holds, so by the multivariate Lindeberg--Feller theorem $(\gamma_t^{-1}\Sigma_t)^{-1/2}\gamma_t^{-1/2}L_t\xrightarrow{d}\mathcal{N}(0,\mathbf{I}_{\widetilde d})$, and since $(\gamma_t^{-1}\Sigma_t)^{1/2}\to\Sigma^{1/2}$, Slutsky's theorem gives $\gamma_t^{-1/2}L_t\xrightarrow{d}\mathcal{N}(0,\Sigma)$.

\paragraph{Step 3: conclusion.} By Step~1, $\gamma_t^{-1/2}\Delta_t=\gamma_t^{-1/2}L_t+o_{\mathbb{P}}(1)$, and by Step~2 $\gamma_t^{-1/2}L_t\xrightarrow{d}\mathcal{N}(0,\Sigma)$. Slutsky's theorem yields
\begin{equation}
    \frac{\theta_t-\theta^*}{\sqrt{\gamma_t}} = \gamma_t^{-1/2}\Delta_t \;\xrightarrow{\ d\ }\; \mathcal{N}(0,\Sigma),
\end{equation}
with $\Sigma$ the unique solution of \eqref{eq:lyap}. Since $\theta_0\in\mathcal{B}_R$ entered only through the transient term $\Phi_{1:t}\Delta_0$ of Step~1, the limit is the same for every initialization.

\subsection{Proof of the local central limit theorem} \label{appendix:local_clt}

The Gaussian limit also admits a local formulation, separating convergence to a target from the curvature needed for asymptotic normality.

\begin{proposition}[Local central limit theorem]
    \label{prop:local_clt}
    Suppose Assumptions~\ref{asmp:density} and \ref{asmp:density_lipschitz} hold and $X \in \mathcal L^{10}$. Fix $\lambda_1,\lambda_2>0$ and take $\gamma_t=\gamma_0t^{-a}$ with any $\gamma_0>0$ and $a\in(1/2,1)$. Assume the iterates in \eqref{eq:penalized_SGD_proj} converge almost surely to a deterministic $\theta^\dagger\in\operatorname{int}(\mathcal B_R)$ satisfying
    \begin{equation*}
        \nabla G(\theta^\dagger)=0,
        \qquad A_\dagger:=\nabla^2G(\theta^\dagger)\succ0.
    \end{equation*}
    Let $\zeta_\dagger=\nabla g(\theta^\dagger;\xi,\lambda_1,\lambda_2)$ and assume $S_\dagger:=\mathbb E[\zeta_\dagger\zeta_\dagger^\top]\succ0$. Then projection is inactive for all sufficiently large $t$ almost surely, and
    \begin{equation} \label{eq:local_clt}
        \frac{\theta_t-\theta^\dagger}{\sqrt{\gamma_t}}
        \xrightarrow{d}\mathcal N(0,\Sigma_\dagger),
    \end{equation}
    where $\Sigma_\dagger$ is the unique solution of
    \begin{equation*}
        A_\dagger\Sigma_\dagger+\Sigma_\dagger A_\dagger=S_\dagger.
    \end{equation*}
\end{proposition}
This result does not require the global sufficient conditions \eqref{eq:penalty_condition}, \eqref{eq:radius_condition}, or \eqref{eq:step_bound}. It assumes convergence to the specified interior local minimum, rather than proving convergence from arbitrary initializations; $\theta^\dagger$ need not be a global minimizer.

\begin{proof}
We suppress the fixed penalty arguments and write $h(\theta,\xi)=\nabla g(\theta;\xi)$ and $\lambda_{\max}=\max(\lambda_1,\lambda_2)$. The proof uses an auxiliary recursion confined to a small neighborhood of $\theta^\dagger$. This supplies a local moment bound without assuming global strong convexity or a moment rate for the original iterates.

\paragraph{Local bounds and eventual inactivity of the original projection.}
The proof of Lemma~\ref{lemma:hessian_smoothness} applies about any point in $\mathcal B_R$. Thus continuity of the Hessian and $A_\dagger\succ0$ give $r,c>0$ such that
\begin{equation*}
    K:=\{\theta:|\theta-\theta^\dagger|_2\le r\}
    \subset\operatorname{int}(\mathcal B_R),
    \qquad \nabla^2G(\theta)\succeq c\mathbf I \quad (\theta\in K).
\end{equation*}
Consequently, $\langle\theta-\theta^\dagger,\nabla G(\theta)\rangle\ge c|\theta-\theta^\dagger|_2^2$ on $K$. The gradient envelope used in Appendix~\ref{appendix:proof_projection_inactive} holds on all of $\mathcal B_R$:
\begin{equation*}
    |h(\theta,\xi_t)|_2\le B_t:=|X_t|_F+R|X_t|_F^3+2\lambda_{\max}R,
    \qquad \mathbb E B_t^2=K_R^2<\infty.
\end{equation*}
For every $\varepsilon>0$, $\sum_t\mathbb P(\gamma_tB_t>\varepsilon)\le\varepsilon^{-2}K_R^2\sum_t\gamma_t^2<\infty$, so $\gamma_tB_t\to0$ almost surely by Borel--Cantelli. Together with the assumed convergence $\theta_t\to\theta^\dagger$ and interiority, this shows that the original projection is eventually inactive.

\paragraph{An auxiliary recursion and its moment bound.}
For a fixed sufficiently large deterministic $m$, start at $\bar\theta_m=\Pi_K\theta_m$ and, using the same future observations, define
\begin{equation*}
    \bar\theta_t=\Pi_K\big[\bar\theta_{t-1}-\gamma_t h(\bar\theta_{t-1},\xi_t)\big],
    \qquad t>m.
\end{equation*}
Write $e_t=\bar\theta_t-\theta^\dagger$; the dependence on $m$ is suppressed. Non-expansiveness, conditional unbiasedness, and the local curvature bound yield
\begin{equation} \label{eq:local_moment_recursion}
    \mathbb E\big[|e_t|_2^2\mid\mathcal F_{t-1}\big]
    \le (1-2c\gamma_t)|e_{t-1}|_2^2+K_R^2\gamma_t^2.
\end{equation}
Choose $m$ large enough that $2c\gamma_t\le1/2$ for $t>m$. Iteration and the proof of Lemma~\ref{lemma:stepsums}(i), starting at $m+1$, give
\begin{equation} \label{eq:local_moment_rate}
    \mathbb E|e_t|_2^2
    \le r^2\prod_{j=m+1}^{t}(1-2c\gamma_j)
    +K_R^2\sum_{k=m+1}^{t}\gamma_k^2\prod_{j=k+1}^{t}(1-2c\gamma_j)
    =O(\gamma_t)
\end{equation}
for each fixed $m$. Moreover, $|e_t|_2^2+K_R^2\sum_{k=t+1}^\infty\gamma_k^2$ is a nonnegative supermartingale. Its expectation tends to zero by \eqref{eq:local_moment_rate}, so its almost sure limit is zero. Hence $\bar\theta_t\to\theta^\dagger$ almost surely, and the bound $\gamma_tB_t\to0$ also makes the auxiliary projection onto $K$ eventually inactive.

\paragraph{Linearization of the auxiliary recursion.}
Put $\zeta_{\dagger,k}=h(\theta^\dagger,\xi_k)$ and $\Phi^\dagger_{s:t}=\prod_{j=s}^{t}(\mathbf I-\gamma_jA_\dagger)$, with empty products equal to $\mathbf I$. For $t>m$, define
\begin{align*}
    R_t^\dagger&=A_\dagger e_{t-1}-\nabla G(\bar\theta_{t-1}),\\
    D_t^\dagger&=\nabla G(\bar\theta_{t-1})-h(\bar\theta_{t-1},\xi_t)+\zeta_{\dagger,t},\\
    P_t^\dagger&=\bar\theta_t-\big[\bar\theta_{t-1}-\gamma_t h(\bar\theta_{t-1},\xi_t)\big].
\end{align*}
As in \eqref{eq:projected_linear_decomposition},
\begin{equation*}
    e_t=\Phi^\dagger_{m+1:t}e_m+L_t^\dagger+I_{1,t}^\dagger+I_{2,t}^\dagger+J_t^\dagger,
\end{equation*}
where the four sums are those in \eqref{eq:decomposition_terms}, with indices $k=m+1,\ldots,t$ and the corresponding daggered quantities. The Hessian and stochastic H\"older bounds in Lemmas~\ref{lemma:hessian_smoothness} and \ref{lemma:holder_continuity}, together with \eqref{eq:local_moment_rate}, imply
\begin{equation*}
    \mathbb E|R_k^\dagger|_2=O(\gamma_{k-1}),
    \qquad
    \mathbb E|D_k^\dagger|_2^2
    \le4H_{2,R}^2\mathbb E|e_{k-1}|_2=O(\gamma_{k-1}^{1/2}).
\end{equation*}
Here $D_k^\dagger$ is a martingale difference. Increase $m$ if needed so that $\gamma_t\nu_{\max}(A_\dagger)\le1$ and $\gamma_t\nu_{\min}(A_\dagger)\le1/2$ for all $t>m$. Matrix contraction and the same step-sum estimates then give
\begin{equation*}
    \|I_{1,t}^\dagger\|_1=O(\gamma_t),
    \qquad
    \|I_{2,t}^\dagger\|_2^2=O(\gamma_t^{3/2}).
\end{equation*}
The transient is exponentially small in $t^{1-a}$. Since only finitely many $P_k^\dagger$ are nonzero almost surely, the proof of \eqref{eq:Jt_negligible} gives $J_t^\dagger/\sqrt{\gamma_t}\to0$ almost surely. Thus $(e_t-L_t^\dagger)/\sqrt{\gamma_t}\to0$ in probability.

The noises $\zeta_{\dagger,k}$ are i.i.d., centered, and square integrable. The covariance recursion and Lindeberg argument in Appendix~\ref{appendix:cov} and Step~2 of Appendix~\ref{appendix:clt_main} use only these properties, positive definiteness of $A_\dagger$ and $S_\dagger$, and sufficiently small polynomial steps. They therefore apply to $L_t^\dagger$ starting at $m+1$, and show that $L_t^\dagger/\sqrt{\gamma_t}\xrightarrow{d}\mathcal N(0,\Sigma_\dagger)$. Slutsky's theorem gives the same limit for $e_t/\sqrt{\gamma_t}$ for every fixed sufficiently large $m$.

\paragraph{Transfer to the original iterates.}
Let $E_m$ be the event that $\theta_t\in K$ for all $t\ge m$ and that the original projection is inactive at every step $t>m$. Almost sure convergence and eventual inactivity imply $\mathbb P(E_m)\to1$. On $E_m$, the original and auxiliary iterates agree at every $t\ge m$, by induction. For any bounded continuous function $\varphi$ and $Z\sim\mathcal N(0,\Sigma_\dagger)$, the auxiliary CLT consequently gives
\begin{equation*}
    \limsup_{t\to\infty}
    \left|\mathbb E\varphi\!\left(\frac{\theta_t-\theta^\dagger}{\sqrt{\gamma_t}}\right)-\mathbb E\varphi(Z)\right|
    \le2\|\varphi\|_\infty\mathbb P(E_m^c).
\end{equation*}
Letting $m\to\infty$ proves \eqref{eq:local_clt}. In particular, no restriction on the initial step size is needed: all contraction estimates are applied after a sufficiently large deterministic time.
\end{proof}

\section{Additional Experiments} \label{appendix:additional_experiments}

We first describe the evaluation used in Section~\ref{sec:experiment}, then extend the design to larger parameter dimensions, nonmedian quantiles, and heteroskedastic responses. Unless stated otherwise, all experiments use $\gamma_t=t^{-0.55}$, equal penalties $\lambda_1=\lambda_2=\lambda$, and Gaussian noise with $\sigma=0.15$. Within each replication, horizons from $T=50$ to $10000$ are checkpoints of a single SGD trajectory. The training stream and initialization are shared across penalties; replications are independent. Entries of $U_0$ and $v_0$ are initialized independently from $\operatorname{Unif}[-d^{-1/2},d^{-1/2}]$ and $\operatorname{Unif}[-(d+1)^{-1/2},(d+1)^{-1/2}]$, respectively.

\paragraph{Targets and evaluation.}
Write $\theta^*_\lambda$ for the population target and $\widehat\theta^*_\lambda$ for its numerical approximation. For $\lambda>0$, we minimize an empirical penalized quantile objective over $\mathcal B_R$ using full-batch Adam with a decreasing learning rate, retaining the smallest objective value across the specified starts. These computations approximate the target but do not certify global optimality. In the correctly specified designs, we use the known parameter $\theta^{\mathrm{true}}$ as the reference at $\lambda=0$; the heteroskedastic design uses a numerical fitted target as described below. In the main experiment, the numerical targets use $100000$ prompts, $2000$ optimization steps per start, and five starts; the covariance calculation uses $50000$ prompts.

Let $\theta_{T,\lambda}^{(r)}$ be the last iterate in replication $r$, and let $\{(X_i,Y_i)\}_{i=1}^{m}$ be a fixed test set of $m=5000$ prompt--response pairs, shared across replications and penalties. With $M$ replications, we use the mean prediction loss to the penalized target, evaluated on the fixed test prompts:
\begin{equation}
    \widehat L_{\tau,\lambda}(T)
    =\frac{1}{Mm}\sum_{r=1}^{M}\sum_{i=1}^{m}
       \rho_\tau\!\left\{f_{\widehat\theta^*_\lambda}(X_i)
                         -f_{\theta_{T,\lambda}^{(r)}}(X_i)\right\}.
    \label{eq:simulation_target_loss}
\end{equation}
Coverage is the proportion of replication--prompt pairs for which $f_{\widehat\theta^*_\lambda}(X_i)$ belongs to
\begin{equation}
    f_{\theta_{T,\lambda}^{(r)}}(X_i)
    \;\pm\;1.96\left\{\gamma_T\,\nabla f_{\widehat\theta^*_\lambda}(X_i)^\top
    \widehat\Sigma_\lambda\,\nabla f_{\widehat\theta^*_\lambda}(X_i)\right\}^{1/2}.
    \label{eq:simulation_ci}
\end{equation}
Here $\widehat\Sigma_\lambda$ solves \eqref{eq:lyap}, with $A$ and $S$ evaluated by Monte Carlo at the numerical target using the known Gaussian response law. These are pointwise confidence intervals for the penalized prediction function, rather than intervals for a future response or simultaneous bands. They diagnose the Gaussian approximation with target-based covariance estimates; numerical target and covariance errors are not included in their widths. All reported results include every replication, without filtering by convergence. Standard errors for prediction loss to the penalized target are the sample standard deviation of the replication-level mean prediction losses divided by $\sqrt M$, conditional on the fixed test set and numerical target.

\paragraph{Connection to the theory.} Under the assumptions of Theorem~\ref{thm:consistency}, smoothness, the bound $0\le\rho_\tau(u)\le|u|$, and Cauchy--Schwarz transfer the parameter error bound to expected prediction loss to the population target at each fixed test prompt. The resulting bound combines a decaying initialization term with a stochastic term of order $\sqrt{\gamma_T}=T^{-0.275}$. This is an upper bound, not a claim that every finite-horizon curve must have exactly this slope. Numerical target error may introduce an additional offset. Under Theorem~\ref{thm:qclt}, the delta method gives the variance in \eqref{eq:simulation_ci}. Accurate Gaussian coverage requires the remaining initialization error to be small relative to $\sqrt{\gamma_T}$. The simulated penalties do not satisfy the global sufficient condition \eqref{eq:penalty_condition}. The results therefore assess behavior beyond that conservative condition and do not verify all theorem assumptions. Proposition~\ref{prop:local_clt} gives the same delta-method variance around a local target under its convergence and positive-curvature assumptions, without the global penalty bound.

\paragraph{Reproducibility.} All data are synthetic and generated by our code from fixed seeds using Python/PyTorch. There are no data splits: each replication trains on a fresh stream of prompts and is evaluated on the fixed test set. All hyperparameters are stated in Section~\ref{sec:experiment} and this appendix and are shared across experiments unless stated otherwise: the exponent $a=0.55$ lies in the range $(1/2,1)$ required by Theorem~\ref{thm:qclt}, the radius $R=1.75|\theta^{\mathrm{true}}|_2$ ($R=3$ for $d=2$) keeps the true parameter well inside $\mathcal B_R$, and the penalty grids range from no to strong regularization. Replication $r$ uses random seed $2026+r$ for its training stream and initialization, identical across penalties and quantile levels, so that comparisons are paired; the test set, the numerical targets and the covariance estimates use seed $0$. The reported measures are defined in \eqref{eq:simulation_target_loss} and \eqref{eq:simulation_ci}, and Monte Carlo bands and standard errors are computed across these independent replications. All simulations were run on a single Apple-silicon Mac (CPU only, no GPU) with six parallel processes; the complete set takes about 12--14 hours of wall-clock time.

\subsection{High-Dimensional Settings} \label{appendix:highdim}

\begin{figure}[!t]
    \centering
    \includegraphics[width=0.98\textwidth]{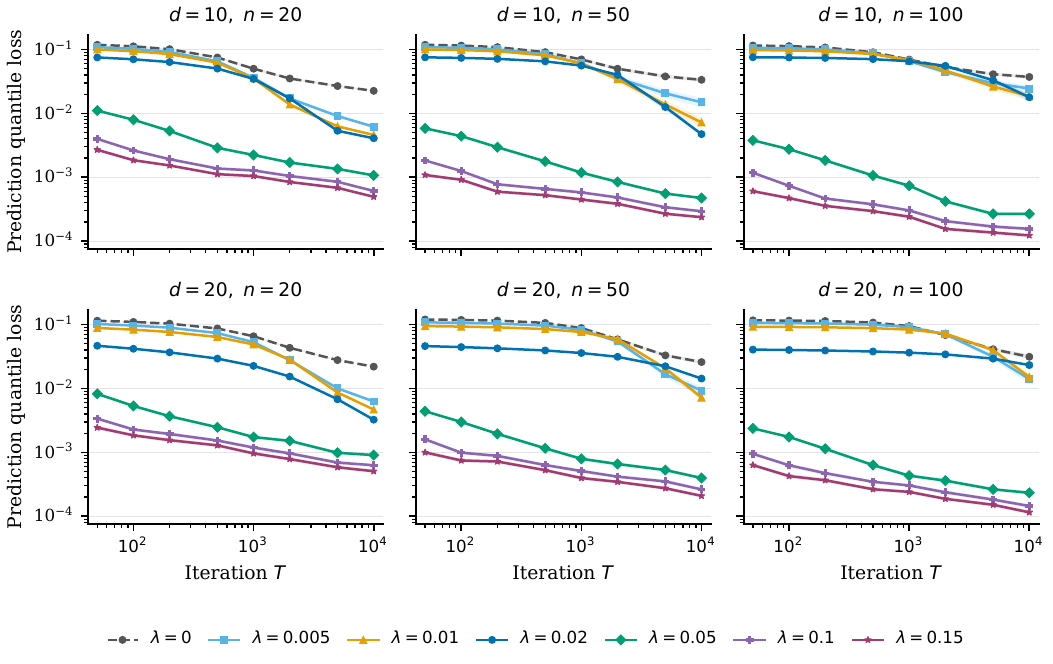}
    \caption{Mean prediction loss to the numerical penalized target, using all 100 replications. Rows vary $d\in\{10,20\}$ and columns vary $n$. Shading shows $\pm1$ Monte Carlo standard error. Both axes are logarithmic. For $d=100$, only the final parameter checkpoint was saved; its loss is reported in Table~\ref{tab:highdim}.}
    \label{fig:highdim_loss}
\end{figure}

We consider all nine combinations of $d\in\{10,20,100\}$ and $n\in\{20,50,100\}$, with $\tau=0.5$. The parameter dimension is $\widetilde d=(d+1)^2\in\{121,441,10201\}$. We use
\[
    U^{\mathrm{true}}=\begin{pmatrix}0.8\,\mathbf I_d\\0.5\,\mathbf 1_d^\top\end{pmatrix},
    \qquad v^{\mathrm{true}}=(0.3\,\mathbf 1_d^\top,1)^\top,
\]
where $\mathbf 1_d$ is the vector of ones. Covariates follow $\operatorname{Unif}[-\sqrt{2/d},\sqrt{2/d}]^d$, giving $\mathbb E|\widetilde x_{i,t}|_2^2=2/3$ for every $d$ and limiting changes in input scale as dimension increases. All other DGP components follow Section~\ref{sec:experiment}. The radius $R=1.75|\theta^{\mathrm{true}}|_2$ is approximately $5.75$, $7.94$, and $17.41$, respectively. No projections occur in the recorded runs.

Each configuration uses $M=100$ replications and its own fixed test set. Numerical targets use $30000$ prompts and two starts for $d\le20$, and $20000$ prompts and one start for $d=100$, with $1000$ optimization steps per start. Covariance calculations use $20000$ prompts. Because the full Hessian and Lyapunov solve are computationally demanding at $d=100$, coverage is evaluated only for $d\le20$. The saved parameter checkpoints permit reconstruction of prediction losses at every recorded horizon for $d\le20$, but only at $T=10000$ for $d=100$. We therefore report all nine settings in the final-horizon table and show trajectories for $d\le20$.

\begin{table}[!htbp]
    \caption{Mean prediction loss to the numerical penalized target ($\times 10^3$) and coverage of nominal 95\% pointwise confidence intervals for that target at $T=10000$, using all 100 replications. Coverage is not computed for $d=100$.}
    \label{tab:highdim}
    \centering
    \small
    \setlength{\tabcolsep}{3.5pt}
    \begin{tabular}{@{}lrrrrrrrrr@{}}
        \toprule
        & \multicolumn{3}{c}{$d=10$} & \multicolumn{3}{c}{$d=20$} & \multicolumn{3}{c}{$d=100$} \\
        \cmidrule(lr){2-4}\cmidrule(lr){5-7}\cmidrule(l){8-10}
        $\lambda$ & $n=20$ & $50$ & $100$ & $20$ & $50$ & $100$ & $20$ & $50$ & $100$ \\
        \midrule
        \multicolumn{10}{@{}l}{\textit{Prediction loss to the penalized target} ($\times 10^3$)} \\
            0 & $22.565$ & $33.553$ & $37.215$ & $21.959$ & $25.936$ & $31.365$ & $60.469$ & $55.623$ & $62.606$ \\
            0.005 & $6.186$ & $14.934$ & $24.496$ & $6.254$ & $9.263$ & $14.050$ & $20.100$ & $41.315$ & $60.953$ \\
            0.01 & $4.601$ & $7.211$ & $18.609$ & $4.690$ & $7.210$ & $15.099$ & $4.554$ & $12.281$ & $15.185$ \\
            0.02 & $4.081$ & $4.736$ & $17.903$ & $3.249$ & $14.306$ & $23.261$ & $1.360$ & $0.615$ & $0.365$ \\
            0.05 & $1.071$ & $0.474$ & $0.267$ & $0.907$ & $0.397$ & $0.233$ & $0.878$ & $0.339$ & $0.226$ \\
            0.1 & $0.611$ & $0.294$ & $0.156$ & $0.629$ & $0.263$ & $0.145$ & $0.625$ & $0.255$ & $0.157$ \\
            0.15 & $0.495$ & $0.237$ & $0.123$ & $0.507$ & $0.209$ & $0.115$ & $0.516$ & $0.222$ & $0.127$ \\
        \midrule
        \multicolumn{10}{@{}l}{\textit{CI coverage}} \\
            0 & $0.282$ & $0.229$ & $0.207$ & $0.288$ & $0.279$ & $0.268$ & -- & -- & -- \\
            0.005 & $0.805$ & $0.724$ & $0.621$ & $0.810$ & $0.821$ & $0.766$ & -- & -- & -- \\
            0.01 & $0.925$ & $0.888$ & $0.744$ & $0.914$ & $0.850$ & $0.728$ & -- & -- & -- \\
            0.02 & $0.932$ & $0.905$ & $0.667$ & $0.893$ & $0.260$ & $0.159$ & -- & -- & -- \\
            0.05 & $0.938$ & $0.938$ & $0.905$ & $0.950$ & $0.953$ & $0.910$ & -- & -- & -- \\
            0.1 & $0.959$ & $0.939$ & $0.919$ & $0.959$ & $0.947$ & $0.948$ & -- & -- & -- \\
            0.15 & $0.961$ & $0.948$ & $0.922$ & $0.958$ & $0.945$ & $0.949$ & -- & -- & -- \\
        \bottomrule
    \end{tabular}
\end{table}

\begin{figure}[!b]
    \centering
    \includegraphics[width=0.98\textwidth]{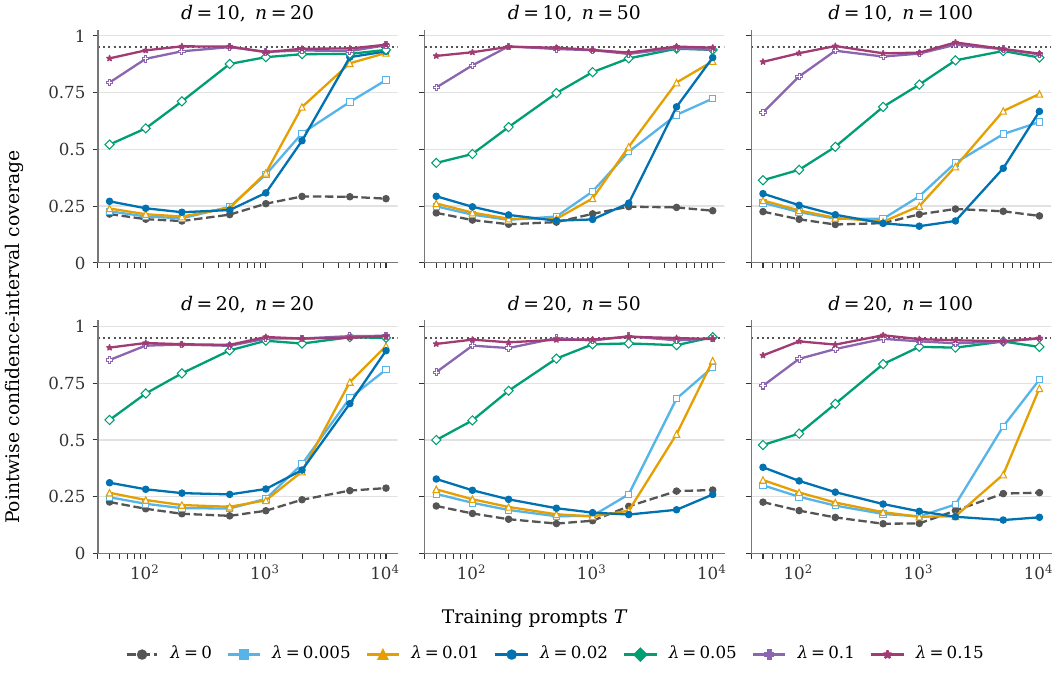}
    \caption{Coverage of nominal 95\% pointwise confidence intervals for the penalized prediction target, using all 100 replications. Coverage is evaluated only for $d\in\{10,20\}$. The dotted line marks 0.95.}
    \label{fig:highdim_coverage}
\end{figure}

Table~\ref{tab:highdim} and Figure~\ref{fig:highdim_loss} show small prediction losses to the penalized target at larger penalties in all nine configurations, including $\widetilde d=10201$. At $T=10000$, the loss for $\lambda=0.15$ ranges from $0.000115$ to $0.000516$, compared with $0.02196$--$0.06261$ without regularization. For $d\le20$, coverage with $\lambda\in\{0.1,0.15\}$ ranges from $0.919$ to $0.961$ (Figure~\ref{fig:highdim_coverage}). These are empirical results at the dimensions studied. The fixed-dimension theory does not establish uniform validity as $d$ grows with $T$.

Small penalties often produce persistent target discrepancies and poor coverage, consistent with remaining initialization effects. The behavior is not uniformly monotone in $\lambda$: for example, at $d=20$, $n=100$, and $T=10000$, coverage falls from $0.728$ at $\lambda=0.01$ to $0.159$ at $\lambda=0.02$, before improving to $0.910$ at $\lambda=0.05$. Thus an intermediate penalty need not produce an accurate Gaussian approximation within the simulated horizon. At a fixed parameter, ridge regularization adds $2\lambda I$ to the Hessian; changing $\lambda$ also changes the target, so its net effect on local curvature need not be monotone. Remaining departures from nominal coverage may reflect finite-horizon effects and numerical target or covariance error.

\subsection{Different Quantile Levels} \label{appendix:quantile}

We consider $\tau\in\{0.05,0.25,0.45,0.95\}$ with $d=2$, $n=10$, $R=3$, and $M=200$ replications. Training data are shared across quantile levels, and evaluation uses the main experiment's test set. Numerical targets and covariance estimates use the same sample sizes and optimization settings as in the main experiment.

The true conditional quantile is $q_\tau(X)=f_{\theta^{\mathrm{true}}}(X)+\sigma\Phi^{-1}(\tau)$, where $\Phi$ is the standard normal distribution function. The intercept-free attention predictor satisfies $f_\theta(-X)=-f_\theta(X)$ and cannot represent this nonzero constant shift on the symmetric design. We therefore fit $\widetilde f_\eta(X)=f_\theta(X)+b$, where $\eta=(\theta^\top,b)^\top$, add the penalty $\lambda b^2$, and project the full vector $\eta$ onto the radius-$3$ ball. The intercept is initialized at zero. Under the corresponding assumptions for this augmented model, the error bound and CLT retain their form, with a target and Lyapunov covariance defined for $\eta$. Equations~\eqref{eq:simulation_target_loss} and \eqref{eq:simulation_ci} use $\widetilde f_\eta$ and $\eta$ in this subsection. The unpenalized reference is $(\theta^{\mathrm{true}\top},\sigma\Phi^{-1}(\tau))^\top$.

\begin{table}[!t]
    \caption{Mean prediction loss to the numerical penalized target ($\times 10^3$) and nominal 95\% pointwise confidence-interval coverage at $T=10000$, using all 200 replications. Loss values are multiplied by $10^3$.}
    \label{tab:quantile}
    \centering
    \small
    \setlength{\tabcolsep}{4pt}
    \begin{tabular}{@{}lrrrrrrrr@{}}
        \toprule
        & \multicolumn{2}{c}{$\tau=0.05$} & \multicolumn{2}{c}{$\tau=0.25$} & \multicolumn{2}{c}{$\tau=0.45$} & \multicolumn{2}{c}{$\tau=0.95$} \\
        \cmidrule(lr){2-3}\cmidrule(lr){4-5}\cmidrule(lr){6-7}\cmidrule(l){8-9}
        $\lambda$ & Loss ($\times 10^3$) & Coverage & Loss ($\times 10^3$) & Coverage & Loss ($\times 10^3$) & Coverage & Loss ($\times 10^3$) & Coverage \\
        \midrule
        0 & $27.745$ & $0.326$ & $26.125$ & $0.763$ & $27.638$ & $0.793$ & $26.996$ & $0.305$ \\
        0.01 & $12.763$ & $0.763$ & $17.308$ & $0.889$ & $15.987$ & $0.897$ & $12.510$ & $0.727$ \\
        0.02 & $8.561$ & $0.885$ & $9.685$ & $0.951$ & $9.256$ & $0.948$ & $7.776$ & $0.853$ \\
        0.03 & $8.674$ & $0.904$ & $10.150$ & $0.939$ & $9.863$ & $0.948$ & $7.657$ & $0.907$ \\
        0.04 & $9.457$ & $0.938$ & $11.002$ & $0.929$ & $10.315$ & $0.942$ & $8.349$ & $0.928$ \\
        0.05 & $10.171$ & $0.947$ & $10.291$ & $0.946$ & $10.897$ & $0.936$ & $8.541$ & $0.939$ \\
        0.15 & $9.808$ & $0.954$ & $9.450$ & $0.942$ & $10.029$ & $0.923$ & $8.514$ & $0.941$ \\
        \bottomrule
    \end{tabular}
\end{table}

\begin{figure}[!b]
    \centering
    \includegraphics[width=0.98\textwidth]{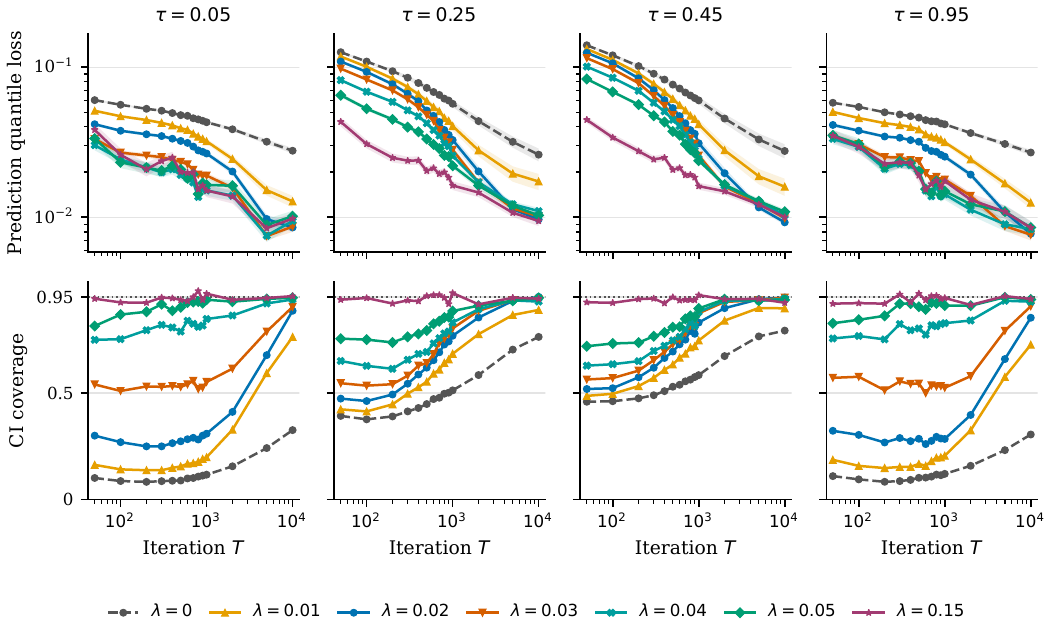}
    \caption{Mean prediction loss to the numerical penalized target (top) and pointwise confidence-interval coverage (bottom), using all 200 replications. Loss shading shows $\pm1$ Monte Carlo standard error. Both axes of the loss panels are logarithmic; dotted horizontal lines in the coverage panels mark the nominal level of 0.95.}
    \label{fig:quantile}
\end{figure}

Table~\ref{tab:quantile} and Figure~\ref{fig:quantile} show smaller prediction losses to the penalized target and improved coverage with moderate or large penalties compared with no regularization at all four quantile levels. At $T=10000$, $\lambda=0.02$ gives coverage of $0.951$ and $0.948$ at $\tau=0.25$ and $0.45$, respectively, but only $0.885$ at $\tau=0.05$; increasing the penalty to $0.05$ raises lower-tail coverage to $0.947$. At $\tau=0.95$, coverage rises from $0.853$ to $0.939$, while prediction loss to the penalized target changes from $0.00778$ to $0.00854$. Thus improved Gaussian coverage need not coincide with a smaller target discrepancy. The largest penalty gives coverage near 0.95 even at short horizons, although finite-horizon deviations remain.

The slower progress of SGD in the tails is consistent with weaker curvature. At the correctly specified unpenalized target,
\[
    A_\tau=\frac{\phi\{\Phi^{-1}(\tau)\}}{\sigma}
    \mathbb E\!\left[\nabla\widetilde f_{\eta^{\mathrm{true}}_\tau}(X)
    \nabla\widetilde f_{\eta^{\mathrm{true}}_\tau}(X)^\top\right],
\]
where $\phi$ is the standard normal density. The gradient does not depend on the intercept value, so the density factor accounts for the curvature difference across quantiles. The estimated smallest eigenvalues are $0.00705$, $0.02172$, and $0.02705$ for $\tau=0.05$, $0.25$, and $0.45$, respectively. At $\tau=0.95$, the smallest eigenvalue is also $0.00705$, consistent with the symmetry of $\phi\{\Phi^{-1}(\tau)\}$. Ridge regularization can therefore be especially helpful in the tail, where initialization effects persist longer.

\subsection{Heteroskedastic Responses} \label{appendix:hetero}

The preceding design has constant conditional variance, so its quantiles differ only by an intercept. We now let the query-response noise scale depend on the first query covariate $x_{q,1}:=\widetilde x_{n+1,1}$:
\begin{equation} \label{eq:hetero_dgp}
    Y=m(X)+s(X)Z,\qquad
    m(X)=f_{\theta^{\mathrm{true}}}(X),\qquad
    s(X)=0.15(1+0.5x_{q,1}),\qquad Z\sim\mathcal N(0,1),
\end{equation}
where $Z$ is independent of $X$. The prompt distribution and true attention parameters are unchanged from Section~\ref{sec:experiment}; only the query-response noise is rescaled. Since $x_{q,1}\in[-1,1]$, the conditional standard deviation ranges from $0.075$ to $0.225$, and
\begin{equation} \label{eq:hetero_quantile}
    q_\tau(X)=m(X)+s(X)\Phi^{-1}(\tau).
\end{equation}
Thus the mean and median remain $m(X)$, while the distance between the lower and upper quantiles varies with the input.

\begin{table}[!t]
    \centering
    \caption{Heteroskedastic results at $T=10000$, using all 100 replications. Prediction loss to the numerical penalized target is multiplied by $10^3$. CI coverage concerns that target (nominal 0.95).}
    \label{tab:hetero_performance}
    \small
    \begin{tabular}{@{}rrrr@{}}
        \toprule
        $\tau$ & $\lambda$ & Loss ($\times 10^3$) & CI coverage \\
        \midrule
        0.05 & 0 & $27.285$ & $0.336$ \\
        0.05 & 0.01 & $12.484$ & $0.821$ \\
        0.05 & 0.02 & $8.295$ & $0.885$ \\
        0.05 & 0.05 & $8.233$ & $0.952$ \\
        \addlinespace
        0.5 & 0 & $19.723$ & $0.794$ \\
        0.5 & 0.01 & $11.953$ & $0.896$ \\
        0.5 & 0.02 & $5.232$ & $0.936$ \\
        0.5 & 0.05 & $4.890$ & $0.934$ \\
        \addlinespace
        0.95 & 0 & $27.071$ & $0.307$ \\
        0.95 & 0.01 & $13.131$ & $0.717$ \\
        0.95 & 0.02 & $8.582$ & $0.828$ \\
        0.95 & 0.05 & $9.946$ & $0.918$ \\
        \bottomrule
    \end{tabular}
\end{table}

We fit $\tau\in\{0.05,0.5,0.95\}$ with $d=2$, $n=10$, $R=3$, $\gamma_t=t^{-0.55}$, and $\lambda\in\{0,0.01,0.02,0.05\}$. Each setting uses 100 replications and checkpoints $T\in\{50,100,200,500,1000,2000,5000,10000\}$. The fixed test set contains 5000 prompt--response pairs. Training streams are shared across quantile levels and penalties, with replications paired by seed. The tail fits include the penalized intercept from Appendix~\ref{appendix:quantile}; the median fit uses the original predictor. An intercept alone cannot absorb the input-dependent shift in \eqref{eq:hetero_quantile}, so correct specification at the nonmedian quantiles is not ensured by this augmentation. We therefore distinguish the true quantile $q_\tau$ from the fitted population target and compute a numerical target at every penalty, including $\lambda=0$. Target optimization uses 100000 prompts, 2000 steps per start, and five starts; covariance estimation uses 50000 prompts and the known conditional scale $s(X)$.

\begin{figure}[!ht]
    \centering
    \includegraphics[width=0.98\textwidth]{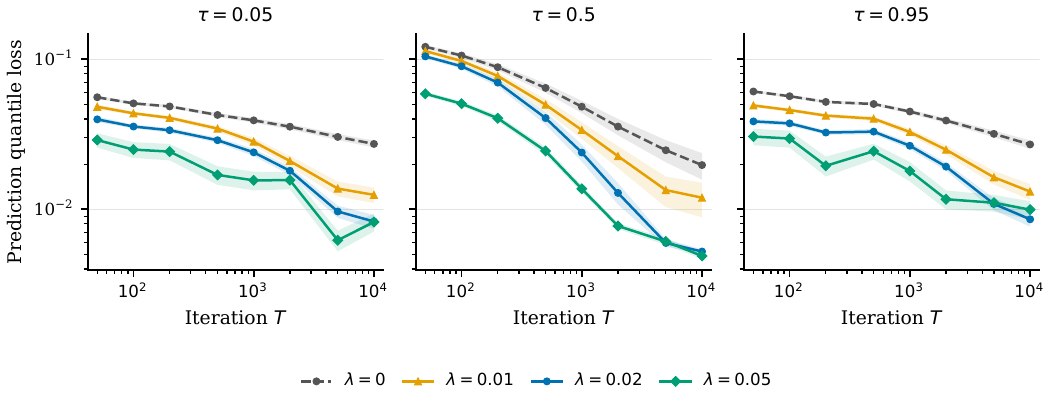}
    \caption{Mean prediction loss to the numerical penalized target under heteroskedastic noise. Curves use all 100 replications, with shading for $\pm1$ Monte Carlo standard error. Both axes are logarithmic, with common vertical scales across panels.}
    \label{fig:hetero_loss}
\end{figure}

Write $\widehat q^*_{\tau,\lambda}$ for the numerical target. We report mean prediction loss to this penalized target as in \eqref{eq:simulation_target_loss}, together with confidence-interval coverage for the same target as in \eqref{eq:simulation_ci}, with nominal level 0.95. All reported metrics use every replication, without convergence filtering.

\paragraph{Convergence and target approximation.}
Table~\ref{tab:hetero_performance} and Figure~\ref{fig:hetero_loss} show that moderate penalties reduce discrepancies from the numerical fitted targets. At $T=10000$ and $\lambda=0.02$, prediction losses are $0.00830$, $0.00523$, and $0.00858$ at $\tau=0.05$, $0.5$, and $0.95$, respectively, compared with $0.02729$, $0.01972$, and $0.02707$ without regularization. Increasing the penalty to $0.05$ gives $0.00823$, $0.00489$, and $0.00995$; hence the improvement is not monotone in the penalty. These results concern approximation of each penalty's own prediction target.

The estimated minimum Hessian eigenvalues are positive in all twelve settings, ranging from $0.0066$ to $0.0778$, and all numerical target norms are below $1.805<R=3$. No projection occurs in the recorded runs. These diagnostics support the local geometric conditions discussed in Proposition~\ref{prop:local_clt}. In particular, target confidence coverage remains below 0.95 in several tail settings even at $T=10000$.

\subsection{Parameter Results for the Main Simulation} \label{appendix:main_parameters}

We measure parameter error to the numerical penalized target using mean squared error (MSE): squared Frobenius error for $U$ and squared Euclidean error for $v$, averaged over replications. Nominal 95\% coordinatewise CIs are centered at the last iterate, with half-widths of 1.96 times the target-based CLT standard deviations. Reported coverage is marginal and averaged over replications and coordinates within each block.

\begin{table}[!b]
    \centering
    \caption{Parameter MSE and nominal 95\% coordinatewise CI coverage for the numerical penalized target at $T=10000$, using all 200 replications. MSE values are multiplied by $10^3$; coverage is averaged within each block.}
    \label{tab:main_parameters}
    \small
    \setlength{\tabcolsep}{5pt}
    \begin{tabular}{@{}lrrrr@{}}
        \toprule
        & \multicolumn{2}{c}{MSE to penalized target ($\times10^3$)} & \multicolumn{2}{c}{CI coverage} \\
        \cmidrule(lr){2-3}\cmidrule(l){4-5}
        $\lambda$ & $U$ & $v$ & $U$ & $v$ \\
        \midrule
        0 & $1557.087$ & $290.835$ & $0.713$ & $0.775$ \\
        0.01 & $145.906$ & $76.904$ & $0.888$ & $0.898$ \\
        0.02 & $1.628$ & $0.847$ & $0.928$ & $0.940$ \\
        0.03 & $1.577$ & $0.950$ & $0.938$ & $0.943$ \\
        0.04 & $1.483$ & $1.078$ & $0.940$ & $0.950$ \\
        0.05 & $1.324$ & $1.173$ & $0.936$ & $0.932$ \\
        0.15 & $0.044$ & $0.322$ & $0.938$ & $0.922$ \\
        \bottomrule
    \end{tabular}
\end{table}

\begin{figure}[!htbp]
    \centering
    \includegraphics[width=0.98\textwidth]{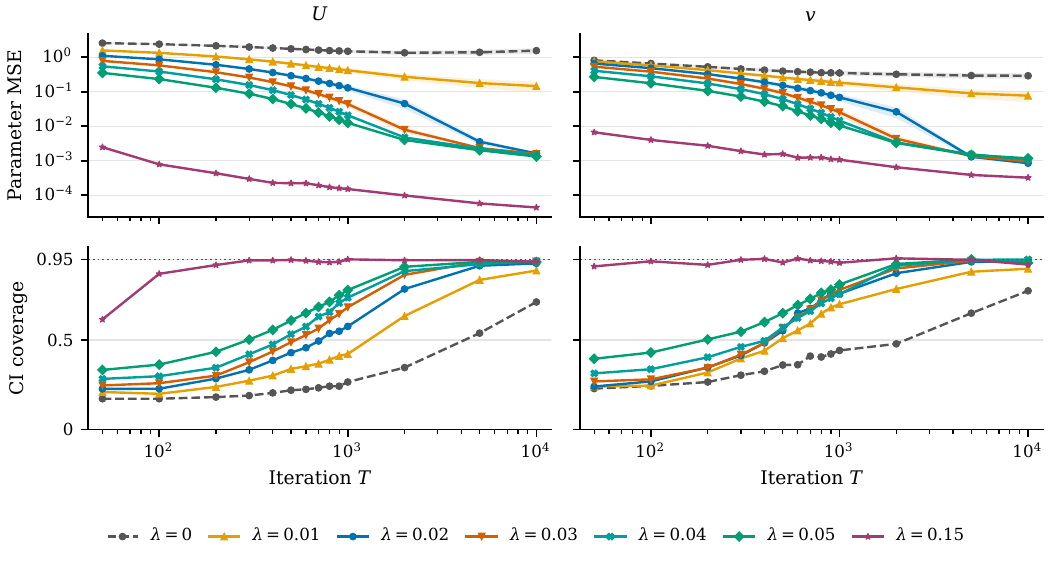}
    \caption{Parameter MSE to the numerical penalized target (top) and average coordinatewise CI coverage (bottom) for the main simulation, using all 200 replications. Columns correspond to $U$ and $v$. MSE shading shows $\pm1$ Monte Carlo standard error. Both axes of the MSE panels are logarithmic; dotted lines in the coverage panels mark the nominal level of 0.95.}
    \label{fig:main_parameter_errors}
\end{figure}

\begin{figure}[!htbp]
    \centering
    \includegraphics[width=0.98\textwidth]{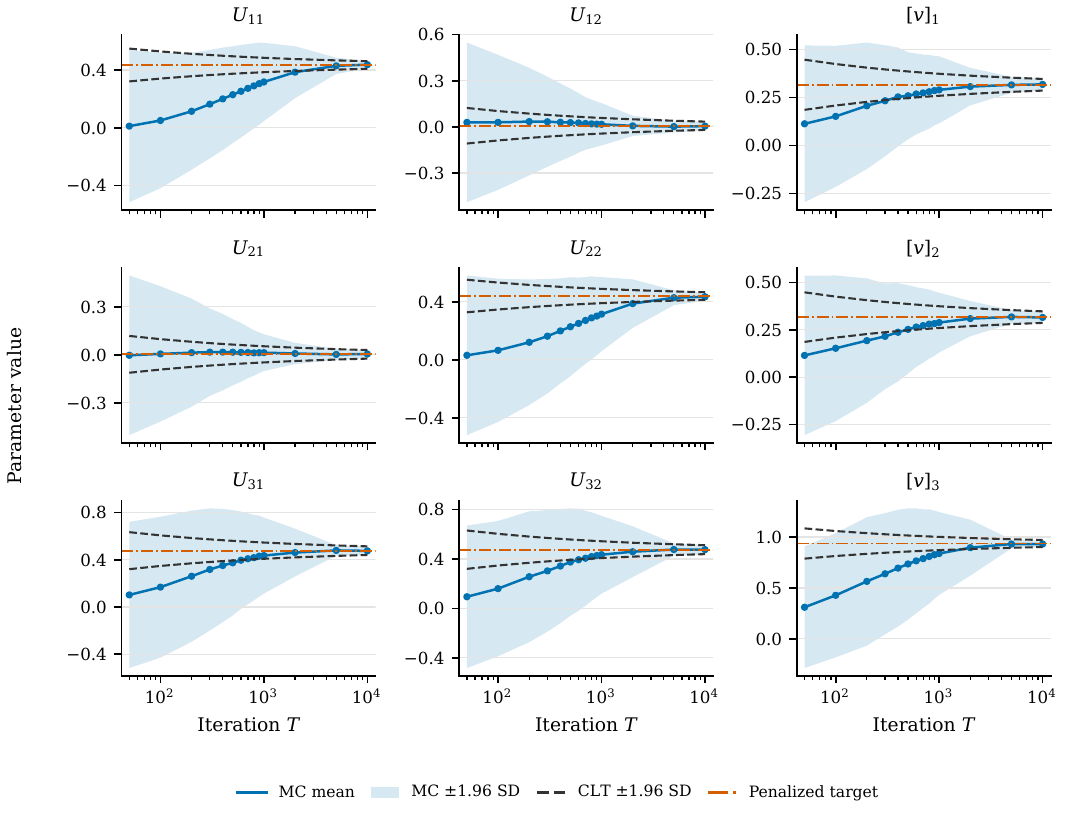}
    \caption{Parameter trajectories at $\lambda=0.02$, using all 200 replications. Blue curves and shading show Monte Carlo means and $\pm1.96$ Monte Carlo SD; black dashed curves show the penalized target $\pm1.96$ CLT SD. Orange lines mark the penalized target. The first two columns retain the layout of $U$; $[v]_j$ is the $j$th entry of $v$. Vertical scales differ across panels.}
    \label{fig:main_parameter_bands}
\end{figure}

Table~\ref{tab:main_parameters} and Figure~\ref{fig:main_parameter_errors} show smaller parameter errors under regularization. At $T=10000$, increasing $\lambda$ from zero to $0.02$ raises average coordinatewise coverage from $0.713$ to $0.928$ for $U$ and from $0.775$ to $0.940$ for $v$. Figure~\ref{fig:main_parameter_bands} shows the Monte Carlo means approaching the penalized target at $\lambda=0.02$; final Monte Carlo-to-CLT SD ratios range from $0.96$ to $1.11$, with coordinatewise coverage between $0.910$ and $0.955$. These finite-horizon diagnostics are subject to the convergence qualifications stated at the start of Appendix~\ref{appendix:additional_experiments}.

\end{document}